\documentclass[]{lab}

\usepackage[utf8]{inputenc}
\usepackage[T1]{fontenc}
\usepackage{charter}
\usepackage{amsmath,amssymb}
\usepackage{graphicx}
\usepackage{tabularx}
\usepackage{enumitem}
\usepackage{multirow}
\usepackage{booktabs}
\usepackage{placeins}
\usepackage{float}
\usepackage{xurl}
\usepackage{adjustbox}
\usepackage{fvextra}

\usepackage{needspace}

\newcommand{\ReportShortTitle}{Joi C1 Technical Report}
\makeatletter
\newcommand{\symbolfootnotetext}[1]{%
  \begingroup
  \renewcommand{\thefootnote}{}%
  \footnotetext{\normalfont\upshape #1}%
  \addtocounter{footnote}{-1}%
  \endgroup
}
\makeatother
\title{\fontsize{15.2}{18}\selectfont Joi C1: Real-Time Causal Streaming Avatar Generation and Full-Duplex Interactive Intelligence}

\author[*]{Zhengjia Li}
\author[*]{Mingjun Zhao}
\author[*]{Xiaopeng Sun}
\author[*]{Siqi Chen}
\author[*]{Jie Yang}
\author[*\dagger]{Haolan Chen}
\author{Yanyifan Wang}
\author{Zhehao Fan}
\author{Jia He}
\author{Xiangheng He}
\author{Junjie Zhang}
\author{Wenbin Liu}
\author{Jinbo Huang}
\author{Wenqi Wang}
\author{Peng Cao}
\author{Jian Tang}
\author{Jiang Bian}
\author{Zang Li}
\author[\ddagger]{Yu Xu}

\affiliation{Tencent}
\contribution{\protect\href{https://joi.qq.com/}{\raisebox{-0.2em}{\protect\includegraphics[height=1.0em]{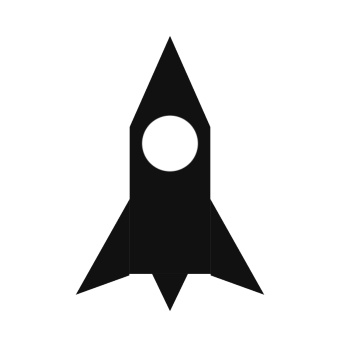}}\,Project Page}\qquad\protect\href{https://github.com/Tencent/Joi-C1-Avatar}{\raisebox{-0.2em}{\protect\includegraphics[height=1.0em]{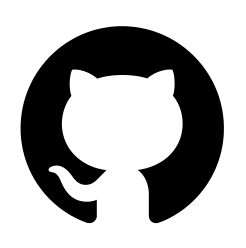}}\,GitHub}\qquad\protect\href{https://huggingface.co/tencent/Joi-C1-Avatar}{\raisebox{-0.2em}{\protect\includegraphics[height=1.0em]{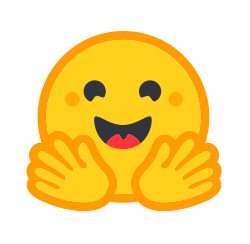}}\,Hugging Face}}

\abstract{Interactive avatars must generate video continuously while accepting speech and action instructions during an ongoing session. \textbf{Joi C1} is a real-time audiovisual interaction system built around \textbf{Joi C1-Avatar} and \textbf{Joi C1-Interaction}. Joi C1-Avatar converts a bidirectional video generator into a causal streaming model that responds to newly arrived instructions. It combines Rolling Prompt Anchoring (RPA) for improved temporal instruction following with Audio Lookahead Attention (ALA) for speech synchronization. Its optimized distillation, quantization, and \textbf{Joi C1-Refiner} semantic super-resolution pipeline reaches 28 FPS at 1080p on two H800 GPUs; \textbf{Joi C1-Avatar-turbo}, a separate ultra-accelerated deployment profile with additional layer skipping and KV-cache refresh, also achieves 25 FPS at 540p on a single RTX 4090. Joi C1-Interaction continuously listens, manages full-duplex turn-taking, and coordinates spoken responses with visual actions as a conversation unfolds. We will release the inference code and weights for running Joi C1-Avatar-turbo on a single consumer-grade GPU, along with the Joi C1-Interaction model.}

\hypersetup{pdftitle={Joi C1: Real-Time Causal Streaming Avatar Generation and Full-Duplex Interactive Intelligence},
  pdfauthor={Joi C1 Team, Tencent}, pdfsubject={Technical report}}

\begin{document}
\maketitle
\symbolfootnotetext{%
  \mbox{\textsuperscript{*}Equal contribution.}%
  \hspace{0.3em}\mbox{\textsuperscript{$\dagger$}Corresponding author: Haolan Chen (haolanchen@tencent.com).}%
  \hspace{0.3em}\mbox{\textsuperscript{$\ddagger$}Advisor: Yu Xu (henrysxu@tencent.com).}%
}

\vspace*{-4mm}
\begin{figure}[H]
\centering
\includegraphics[width=\linewidth,height=0.55\textheight,keepaspectratio]{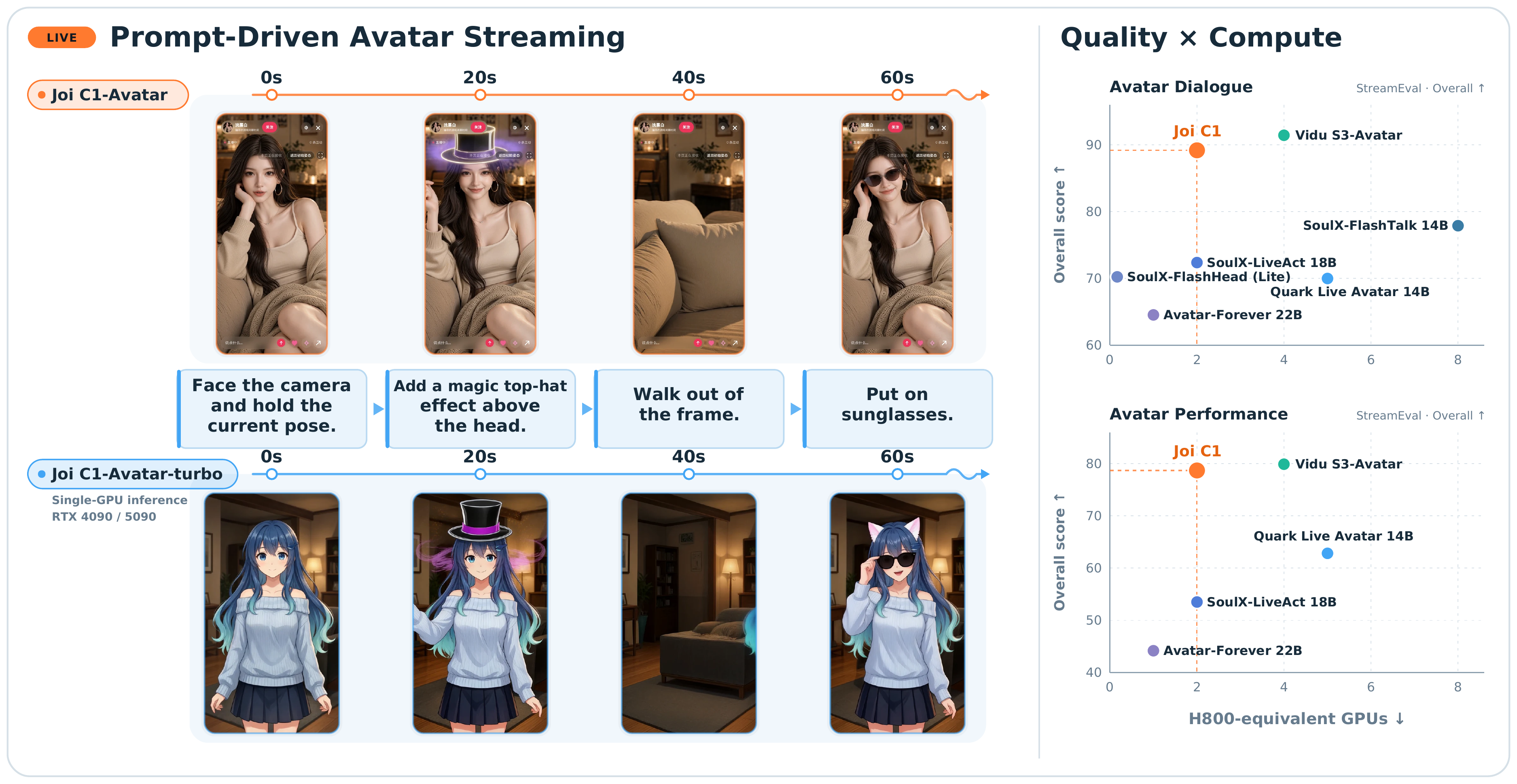}
\caption[Joi C1 follows online instructions in a continuous 60-second stream and matches the best overall quality among public avatar systems with fewer H800-equivalent GPUs.]{Joi C1 follows online instructions in a continuous 60-second stream and matches the best overall quality among public avatar systems with fewer H800-equivalent GPUs.}\label{fig:1}
\end{figure}

\clearpage

\Needspace{6\baselineskip}
\begin{figure}[t]
\centering
\includegraphics[width=\linewidth,height=0.45\textheight,keepaspectratio]{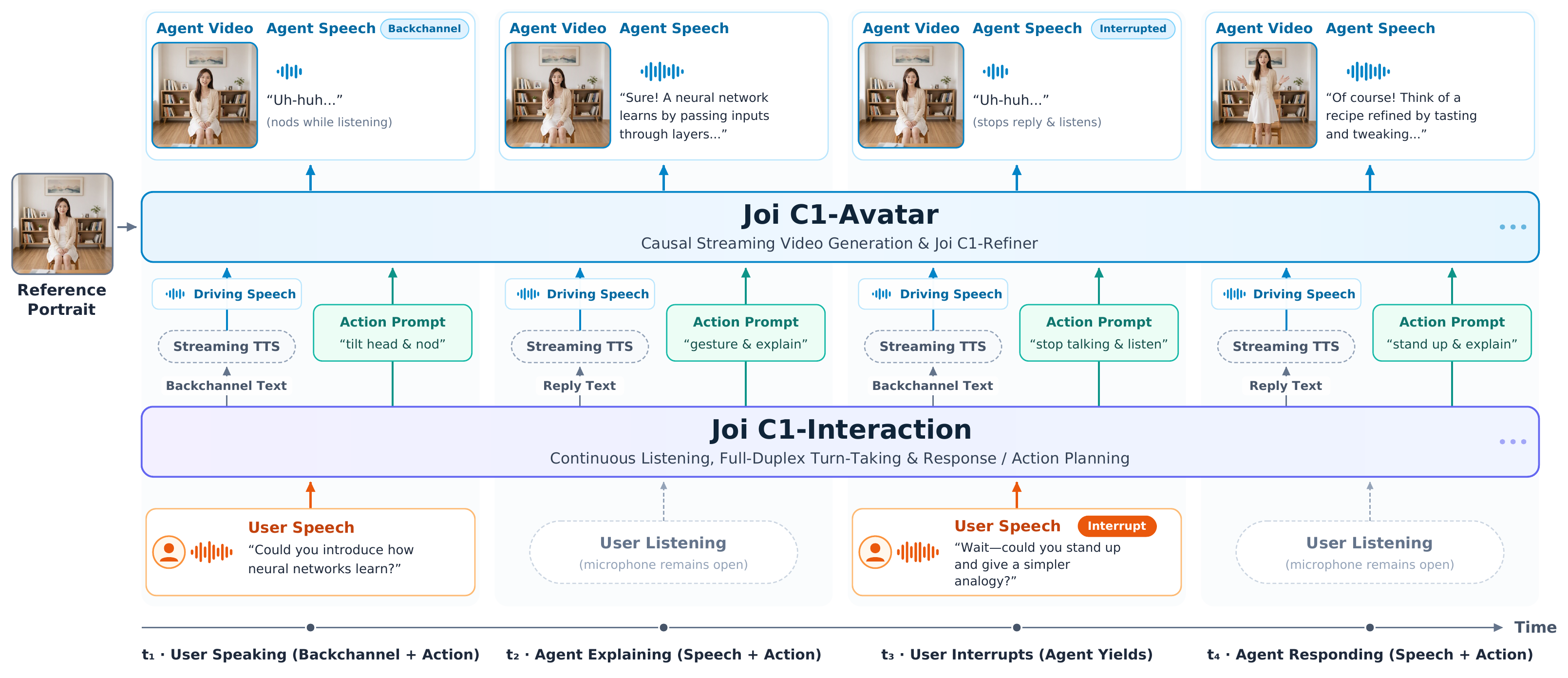}
\caption[Overview of the Joi C1 real-time interactive avatar system.]{\textbf{Overview of Joi C1.} Joi C1-Interaction continuously listens to user audio and outputs reply or backchannel text (synthesized into driving speech via streaming TTS) together with online action prompts, while Joi C1-Avatar renders continuous high-resolution video from a reference portrait and these speech and action streams across listening with backchanneling, explaining, mid-speech interruption, and adapted replies.}\label{fig:overview}
\end{figure}

\FloatBarrier
\section{Introduction}\label{sec:chap1}
Advances in dialogue models and streaming speech synthesis are expanding the use of digital avatars from scripted presentations to real-time conversations such as online tutoring. In full-duplex dialogue, the system must continue to receive user input while delivering a response \cite{faceplex}. For example, a student can ask a follow-up question at any point during an explanation, and a virtual tutor can nod in response before the student finishes speaking. The tutor can then answer the question and accompany its spoken reply with appropriate gestures and facial expressions. In this setting, we present Joi C1, a real-time interactive avatar system built around two core components (Figure~\ref{fig:overview}): Joi C1-Interaction generates reply text and action instructions, and Joi C1-Avatar renders continuous video from the resulting action prompts and speech synthesized via streaming text-to-speech (TTS).

Joint text-to-video-audio (T2VA) models such as MiniMax H3 generate speech and video together from text \cite{minimaxh3}. In chunkwise streaming generation, however, maintaining correspondence between the generated speech and the intended script remains challenging; StreamChar identifies omissions, repetitions, and transcript misalignment as potential failure modes \cite{streamchar}. We adopt text-and-audio-to-video generation (TA2V) to separate speech synthesis from avatar animation, using a supplied speech track to guide articulation and text prompts to specify actions. AptAvatar demonstrates fine-grained action control through text alongside driving audio \cite{aptavatar}, while Vidu S3-Avatar uses segment-level action prompts and externally synthesized speech for streaming generation \cite{vidus3}. In an ongoing conversation, these two control streams must also be coordinated in time: the avatar must track progress through the active action instruction and prepare its lips for upcoming speech. Joi C1-Avatar addresses these temporal requirements by adapting a bidirectional video generator into a chunk-causal TA2V model that accepts new action prompts as the video stream continues.

The first temporal requirement is to track progress through an action instruction as the video stream continues. Offline methods can generate an entire video from a complete prompt without explicitly tracking action progress during generation. Models that receive text incrementally must continually determine which part of the action sequence described in the prompt they are performing. Existing methods use temporal position encodings to maintain consistency across the video stream and update cached states to respond to prompt changes. LongLive computes rotary position embeddings (RoPE) for video from global frame indices and recomputes the key--value cache using recent frames and the new prompt at each switch \cite{longlive}. Vidu S1 and \(\infty\)-RoPE reposition video frames along the time axis as the window slides, keeping visible positions within the temporal range seen during training \cite{vidus1,infinityrope}. These coordinates capture temporal relationships between video frames but do not explicitly anchor them to the activation time of the current instruction. We therefore introduce Rolling Prompt Anchoring (RPA). At each prompt switch, RPA shifts the temporal coordinates of the text and reference inputs together, placing the prompt anchor immediately before the first video chunk governed by the new instruction, while updating only the conditioning prefix and preserving the cached audiovisual history. Local time advances from the start of that chunk and resets to zero at the next switch. Even after the start of the action leaves the window, the model can infer elapsed time from relative positions and combine it with the prompt and the avatar's pose to decide when to transition to the next action.

The second temporal requirement concerns speech: speakers often adjust their lips before the first phoneme of an utterance. We use the term ``pre-opening'' when the lips begin to part before speech onset. At inference time, StreamAvatar and AURA can render the current video chunk as soon as the corresponding audio arrives, without waiting for subsequent speech \cite{streamavatar,aura}. DyStream incorporates approximately 60 ms of lookahead into its audio encoder to capture early cues for articulation \cite{dystream}. When speech onset falls beyond the available audio, an extended pause and an imminent utterance can yield identical silent inputs, making it difficult to decide when to adjust the lips. We introduce Audio Lookahead Attention (ALA) to teach the avatar to prepare for speech. In our system, TTS synthesis typically runs ahead of video generation. ALA takes advantage of this lead by reading up to two subsequent audio chunks from the playback buffer with their original timestamps while keeping video generation causal across chunks. This lets the avatar distinguish a continuing pause from the silence just before speech, maintaining a natural resting mouth posture during the former and adjusting its lips as the first phoneme approaches during the latter.

To make these temporal mechanisms practical for real-time deployment, we combine few-step generation, model compression, and streaming refinement in an efficient real-time inference pipeline. Clean-Audio distribution matching distillation (DMD) \cite{yin2024dmd,yin2024dmd2} keeps driving audio noise-free during scoring and randomly drops student text conditioning, reducing generation to three steps while limiting reliance on textual speech cues. Mouth-aware pruning and W4A8 quantization-aware training, using four-bit weights and eight-bit activations, further reduce computation and memory use. Joi C1-Refiner, a one-step bidirectional semantic super-resolution model, restores facial detail and refines local motion errors such as asynchronous blinking \cite{zhuang2026flashvsr,yao2026flashvsrplus}. Together, these components support real-time 1080p output on two H800 GPUs, while a consumer-GPU deployment variant, Joi C1-Avatar-turbo, further enables real-time streaming on consumer hardware.

On the conversational side, a real-time avatar must continue listening while it speaks and moves, distinguishing held pauses, short backchannels, talking-to-others (side talk), background speech, and genuine interruptions. Within Joi C1, Joi C1-Interaction supplies the speech and action streams for this video pipeline through three specialized branches over a shared backbone: Manager tracks interaction states, Control arbitrates the conversational floor, and Thinker generates replies and visual actions \cite{lychee_fd_2026,xu_2025_qwen3_omni}. Event-driven multi-rate decoding allocates extra generation steps only when semantic decisions or content generation are required. Reply text and action instructions are routed to streaming TTS and Joi C1-Avatar, respectively, yielding a full-duplex real-time digital human that continuously listens, responds, and coordinates speech with visible behavior.

\paragraph{Contributions.}\par

\begin{enumerate}
\item \textbf{Rolling Prompt Anchoring (RPA).} To solve action-progress loss once an instruction's onset leaves the history window, RPA anchors each active prompt to a local elapsed-time timeline while isolating the conditioning prefix. This prevents premature pose drops and action repetition over long streams and enables online prompt switches without recomputing cached audiovisual history.
\item \textbf{Audio Lookahead Attention (ALA).} By letting each causal video chunk attend to buffered upcoming TTS speech with original timestamps, ALA helps the avatar distinguish sustained pauses from imminent speech and prepare lip articulation ahead of the first phoneme.
\item \textbf{Few-step distillation and model compression for real-time avatars.} We combine Clean-Audio DMD with mouth-aware pruning and progressive W4A8 quantization-aware training to enable efficient three-step streaming generation while preserving the model's responsiveness to speech.
\item \textbf{Joi C1-Refiner and real-time streaming inference.} Our one-step bidirectional semantic super-resolution model, Joi C1-Refiner, restores high-resolution details and refines local motion errors such as asynchronous blinking. On two H800 GPUs, Joi C1-Avatar reaches 28 FPS end-to-end throughput at 1080p; for consumer hardware, Joi C1-Avatar-turbo, a consumer-GPU deployment variant, runs at 25 FPS at 540p on a single RTX 4090.
\item \textbf{Full-duplex integration of speech and avatar behavior.} Over a shared backbone, Joi C1-Interaction separates state tracking (Manager), semantic floor arbitration (Control), and verbal--visual generation (Thinker). This prevents benign overlaps from interrupting speech or avatar motion, while keeping spoken replies aligned with visible actions. In addition, event-driven multi-rate decoding saves compute during passive listening, bursting on demand to drive streaming TTS and Joi C1-Avatar with low latency.
\item \textbf{Evaluation on benchmarks.} On our Joi-LiveBench benchmark, Joi C1 ranks first among the compared systems on the overall score, and in particular on action persistence. On the public StreamEval benchmark, it attains performance comparable to that of the leading system. In addition, Joi C1 achieves the best results on the full-duplex spoken interaction benchmarks Full-Duplex-Bench 1.0 and 1.5.
\end{enumerate}

\Needspace{6\baselineskip}
\FloatBarrier
\section{Related Work}\label{sec:chap2}
\subsection{Streaming Video \& Avatar Generation}\label{sec:02_streaming_avatar_and_video_gen}

\noindent\textbf{Audio-Driven and Interactive Avatars.} Early work on audio-driven avatars focused on generating natural lip movements and facial expressions from speech. VASA-1 \cite{vasa} learns a mapping from speech to facial dynamics to generate talking faces in real time from a single portrait and an audio track. As avatar generation expanded from faces to upper-body and full-body motion, controlling gestures became increasingly important. The same utterance can accompany many different gestures, so methods such as AptAvatar \cite{aptavatar} introduce text prompts to give users explicit control over movement and interaction. In real-time conversations, avatars must also respond as the dialogue unfolds. StreamAvatar \cite{streamavatar} models speaking and listening jointly. FacePlex \cite{faceplex} and Omni-LiveAvatar \cite{omniliveavatar} generate speech and video together, while Vidu S3-Avatar \cite{vidus3} uses externally supplied speech and segment-level action instructions to drive a streaming performance. Moving from offline to streaming generation limits the audio context available to the model. Some articulatory movements begin before the corresponding sound \cite{speechgestures}, making it difficult for models that rely solely on current and past audio \cite{streamavatar,aura} to anticipate how the lips should move. DyStream \cite{dystream} incorporates about 60 ms of lookahead into its audio encoder, while Hallo-Live \cite{hallolive} predicts upcoming speech to guide the generation of current frames. In Joi C1-Avatar, speech synthesis typically runs ahead of video generation. Audio Lookahead Attention (ALA) uses this lead to access upcoming speech that has already been synthesized, allowing the model to anticipate both the next sound and its timing.

\noindent\textbf{Streaming and Long Video Generation.} Video diffusion models such as Wan 2.1 \cite{wan2025wan} and HunyuanVideo \cite{hunyuanoriginal} use bidirectional attention to model dependencies among frames across an entire clip. To support real-time interaction, recent work has explored autoregressive video generation with causal attention. Diffusion Forcing \cite{diffusionforcing} samples noise levels independently at different temporal positions, enabling a diffusion model to predict future content from the available history. Errors in that history can accumulate as generation proceeds. To narrow the gap between training and inference, Self Forcing \cite{selfforcing} trains on the model's own generated history, while Resampling Forcing \cite{resamplingforcing} uses history reconstructed by the model. Longer sequences also increase the cost of processing past frames and can push temporal positions beyond the training range. Live Avatar \cite{liveavatar} caches noisy history and SoulX-LiveAct \cite{soulxliveact} compresses historical keys and values to support long video generation. Vidu S1 \cite{vidus1} and \(\infty\)-RoPE \cite{infinityrope} address positional extrapolation by dynamically remapping positions within a sliding window. When text instructions change during generation, the model must also track progress through the active instruction while maintaining visual continuity. LongLive \cite{longlive} re-encodes recent frames under the new prompt at each switch to improve responsiveness. StreamChar \cite{streamchar} estimates the alignment between speech and text to track progress through a script. For gestures with a specified duration, however, recent frames alone may reveal little about elapsed time once the start of the gesture leaves the history window. Joi C1-Avatar uses Rolling Prompt Anchoring (RPA) to establish a local timeline for each action instruction and isolates the conditioning prefix so that the model can reuse audiovisual history across prompt switches.

\subsection{Few-Step Distillation for Video Diffusion Models}\label{sec:02_few_step_distillation}

The cost of iterative denoising is a major obstacle to real-time video diffusion. Distribution Matching Distillation (DMD) \cite{yin2024dmd,yin2024dmd2} reduces inference cost by training a few-step student to match the target distribution of a multistep diffusion model. A frozen teacher (Teacher) and a trainable score estimator (Fake) estimate the scores of the target and student distributions, respectively. The difference between these scores guides the student update. CausVid \cite{causvid} extends this approach to autoregressive video generation by distilling a bidirectional teacher into a causal student, combining causal adaptation and few-step distillation. Self Forcing \cite{selfforcing} incorporates autoregressive generation into distribution matching so that the student learns from its own generated history. For avatars, AptAvatar \cite{aptavatar} uses few-step distillation to generate 720p video in two denoising steps. In interactive streaming, a further question is how much context the student and the score estimators should receive. Context-Matched Distillation \cite{cmdvideo} restricts Teacher and Fake to the context available to the student when generating the current chunk, keeping future information out of the supervision for that chunk. In Code World Model 2.0 \cite{codeworld2}, the student generates each chunk from local action annotations, while bidirectional score estimators assess the result using descriptions and motion information spanning the entire generation window. For interactive avatars, a full description helps assess the order of actions and the transitions between them, but articulation timing also depends on the actual speech track. Joi C1-Avatar therefore uses heterogeneous DMD. The student follows the active Segment Prompt chunk by chunk, while Teacher and Fake score the complete clip using the Full Prompt and the same audio that drives the student.

\subsection{Video Super-Resolution \& Efficient Inference}\label{sec:02_efficient_inference_and_vsr}

\noindent\textbf{Streaming Video Super-Resolution and Semantic Refiners.} Real-time avatar pipelines commonly generate video with a low-resolution backbone and then restore high-frequency detail in a super-resolution stage. Lightweight pixel-level methods such as Real-ESRGAN, BasicVSR++, and the \textasciitilde{}2.8 MB NanoVSR are cheap enough for per-chunk inference and improve sharpness with 4$\times$ SSAA, but the absence of semantic priors caps their ability to repair eye, tooth, and finger detail under severely degraded input \cite{zhang2018lpips,huang2022rife,deng2019arcface,kim2022adaface}. To bring generative priors into this stage, FlashVSR and FlashVSR++ use local sparse attention and a lightweight conditional decoder for one-step streaming diffusion super-resolution \cite{zhuang2026flashvsr,yao2026flashvsrplus}, while Ultra Flash and LTX-2-style latent upsamplers rely on causal one-step refiners. Distribution Matching Distillation (DMD/DMD2) compresses a multistep diffusion model into a few-step generator using the score difference between a frozen teacher and a trainable critic \cite{yin2024dmd,yin2024dmd2}, and Flow Matching schedules with DiT/Wan-style backbones underpin most video diffusion refiners \cite{lipman2023flow,peebles2023dit,wan2025wan}. Most of these approaches target whole-clip or causal offline upsampling. A short-window bidirectional refiner that must keep streaming instead re-encodes identity repeatedly, breaks motion history across windows, and decodes overlapping regions more than once. Joi C1-Avatar therefore pairs with Joi C1-Refiner, a semantic-level streaming refiner that unifies semantic blink restoration and continuous cross-window output within one short-window backbone.

\noindent\textbf{Low-Bit Quantization, Pruning, and Long-Horizon Execution for DiT.} Deploying a tens-of-billions-parameter audiovisual DiT on a consumer GPU requires compressing weights, activations, and history caches while preserving generation quality over long streams. SmoothQuant and QuaRot/ConvRot smooth activation outliers through channel rescaling and orthogonal rotation \cite{xiao_2023_smoothquant,ashkboos2024quarot}, straight-through estimators make fake-quantization grids trainable end to end \cite{bengio2013ste}, and low-rank adapters such as LoRA support low-cost adaptation \cite{hu2022lora}. SVDQuant absorbs quantization error with a high-precision low-rank residual branch alongside frozen W4 weights \cite{li2025svdquant}, but the extra matrix multiplies and memory at inference introduce additional inference overhead. Likewise, structured pruning ranked by whole-frame relative \(L_2\) error can remove the few intermediate layers that carry audio features and mouth articulation in an audiovisual DiT. On the streaming side, efficient attention and history management rely on the FlashAttention family, attention sinks, and sliding-window positional encoding \cite{shah2024flashattention3,xiao2024streamingllm,su2021roformer}, together with kernel fusion and related system-level techniques. These lines of work usually treat quantization, pruning, and long-horizon execution as independent optimization targets. Joi C1-Avatar therefore co-designs folded QAT-STE and mouth-aware pruning with the long-stream protocol alignment of few-step distillation, so that the compressed model maintains generation quality over long streams on a single consumer GPU.

\subsection{From Full-Duplex Speech to Continuous Audiovisual Interaction}\label{sec:02_full_duplex_speech_and_cot}

Streaming generation delivers a response incrementally. Full-duplex interaction also lets new input change what the system does while that response is underway. For digital humans, this extends beyond speech: visible behavior can respond to the evolving conversation even when the agent does not speak.

\textbf{Full-duplex speech.} dGSLM jointly models both sides of spoken dialogue, while Moshi brings concurrent user and agent audio streams into real-time interaction \cite{nguyen_2022_dgslm,defossez_2024_moshi}. Freeze-Omni uses voice activity to detect speech onset and learns whether to interrupt an ongoing reply \cite{wang_2024_freeze_omni}, VITA-1.5 enables real-time vision and speech interaction \cite{fu_2025_vita15}, and FLM-Audio leverages dual training with natural monologues to improve native full-duplex chatbots \cite{yao_2025_flm_audio}. StepAudio 3 Realtime and Qwen-Audio-3.1-Realtime further address when to continue speaking or yield in response to user input \cite{lin_2026_stepaudio3_realtime,bao_2026_qwen_audio_realtime}. Our earlier work, Lychee-FD, separated acoustic and semantic modeling in deeper layers to preserve semantic coherence in full-duplex speech \cite{lychee_fd_2026}, yet explicitly noted that open-mic multi-speaker interference---such as talking-to-others (side talk) and background speech---remained an open challenge due to limited intent supervision. More broadly, resolving ambiguous overlaps---such as distinguishing user backchannels, mid-turn pauses, side talk, and background speech from genuine interruptions---highlights a persistent gap between fast acoustic triggers and explicit lexical reasoning.

\textbf{Audiovisual interaction.} FacePlex selects visible reactions from dialogue context during both listening and speaking \cite{faceplex}. Wan-Streamer extends visible listening in v0.1 to joint generation of speech and free-form actions on a shared event stream in v0.3 \cite{huang_2026_wan_streamer,huang_2026_world_event_stream}. Tavus's Griffin-Lite research preview describes a continuous dialogue model that drives streaming speech and video with verbal and nonverbal controls \cite{raza_2026_griffin}.

\textbf{From Lychee-FD to Joi C1.} Existing full-duplex systems still face a tension between fixed-rate audio monitoring and bursty semantic generation, as well as between acoustic responsiveness and semantic floor arbitration in open-mic environments. Relative to Lychee-FD, Joi C1 extends continuous spoken interaction to avatar behavior and explicitly targets open-mic robustness against talking-to-others (side talk) and background speech: it keeps processing user audio during output via event-driven multi-rate decoding, unifies transcript-first chain-of-thought reasoning (\textbf{ASR-CoT}) and low-latency direct label prediction (\textbf{Shortcut}) within the same Control weights trained on multi-speaker side-talk and background-speech data, can generate action descriptions while listening or waiting without starting a spoken reply, and cancels pending output from a superseded reply while synchronizing the heard history. These mechanisms are detailed in Section~\ref{sec:chap6}.

\Needspace{6\baselineskip}
\FloatBarrier
\section{Data Preparation}\label{sec:chap3}
\subsection{Video Collection \& Target Speaker Extraction}\label{sec:04_video_collection_and_target_speaker_extraction}

We use two sources of video to learn how motion and speech are timed relative to each other. Livestreams and other talking-head recordings \cite{speakervid5m} capture natural variations in prosody, facial microexpressions, lip movements, and co-speech gestures. To cover a wider range of action--dialogue combinations, we use MiniMax H3 \cite{minimaxh3} to generate continuous shots in which we schedule motion and speech independently. After screening clips from both sources, we annotate events as they occur in the finished videos.

\begin{figure}[t]
\centering
\includegraphics[width=\linewidth]{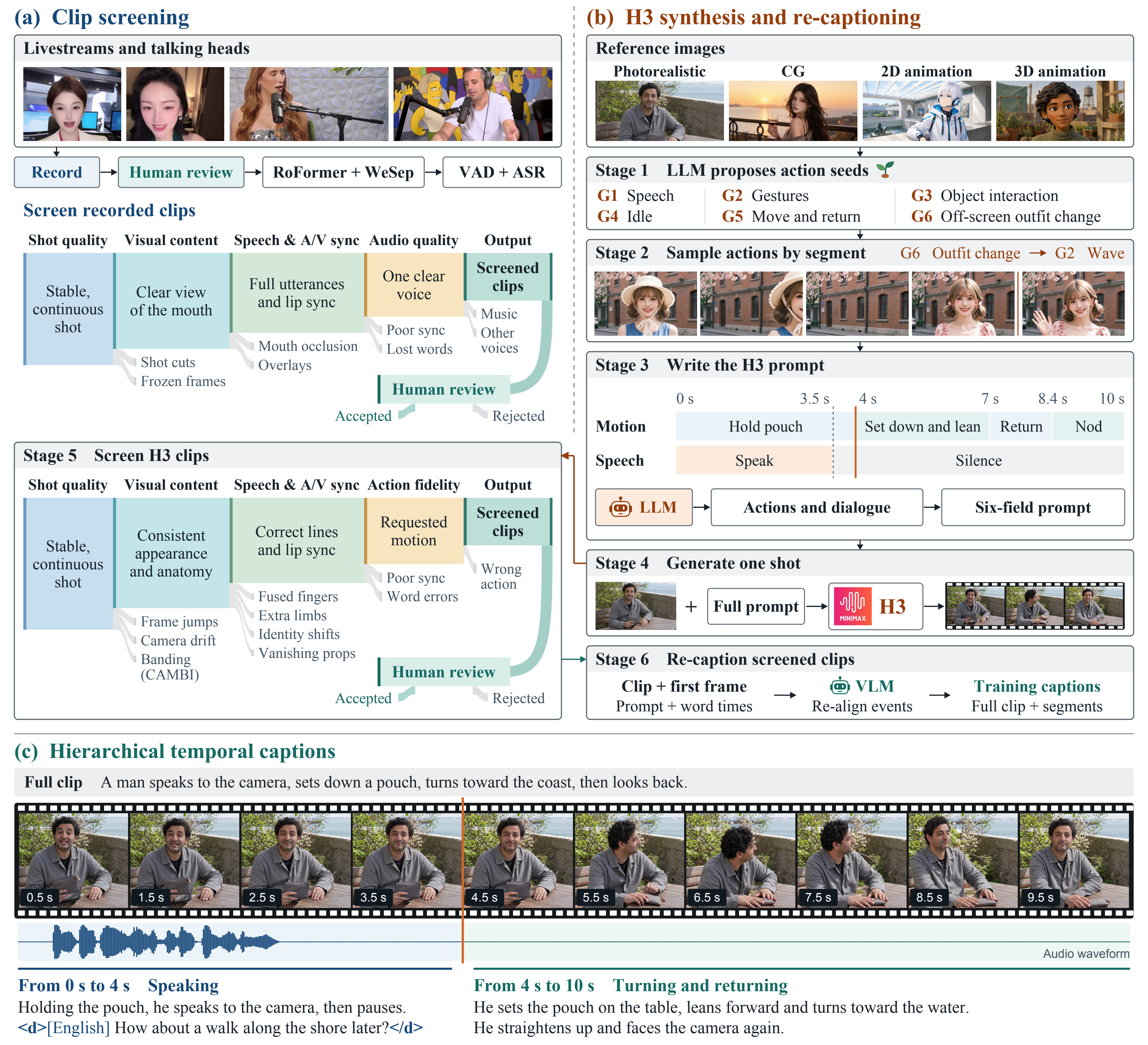}
\caption[Video data preparation for Joi C1-Avatar.  Screening record]{Video data preparation for Joi C1-Avatar. \textbf{(a)} Screening recorded and synthetic clips. Gray branches show reasons for rejection and green branches indicate human spot checks. \textbf{(b)} The six steps in H3 data synthesis cover action planning, segment sampling, dialogue and prompt writing, single-shot generation, screening, and re-captioning. \textbf{(c)} Clip and segment annotations for the seaside example. Speech ends before the action boundary at 4 seconds, marked in orange.}\label{fig:3_1}
\end{figure}

\textbf{Selecting recordings.} Reliable lip alignment and gesture annotation require a clear view of the mouth and hands. We briefly preview each candidate livestream and use Qwen3-VL-32B-Instruct \cite{qwen3vl} to assess framing, the number of people in view, mouth and hand visibility, camera stability, and occlusion. Reviewers then spot-check the full recordings and discard unsuitable footage.

\textbf{Isolating the host's voice.} Livestream audio often mixes speech with music, ambient noise, and other voices. Pairing the original mix with the host's lip movements can incorrectly attribute an off-screen speaker's words to the host. We separate vocals from accompaniment with Mel-Band RoFormer \cite{melbandroformer} and lightly denoise the vocal track. We extract speaker embeddings from several voiced intervals and select a reference supported by enough speech and consistent with the host's voice across intervals. WeSep \cite{wesep} uses this reference to isolate the host. We blend overlapping windows and restore the original sample count to keep the extracted speech on the video timeline.

\textbf{Cutting complete utterances.} We locate pauses with Silero VAD \cite{silerovad}, transcribe speech with Qwen3-ASR-1.7B, and obtain word timestamps with Qwen3-ForcedAligner-0.6B \cite{qwen3asr}. For complex mixtures with overlapping voices, we also prompt SAM Audio Large \cite{samaudio} with a text description of the host to extract an additional track from the original mix for clip selection. A language model identifies complete utterances using the transcript and pause locations. We cut audio and video together into nonoverlapping clips at 24 fps, adjusting boundaries between words to meet the training frame count without truncating speech.

\subsection{Action Planning \& H3 Video Synthesis}\label{sec:04_action_planning_and_h3_video_synthesis}

\textbf{Choosing feasible actions from the first frame.} Our reference images span photorealistic imagery, CG, 2D animation, and 3D animation in landscape, portrait, and square formats. A vision-language model proposes actions based on the character's initial pose, which hands are free, contact surfaces, the positions of nearby objects, and the space available for movement. For each action, it specifies the starting pose, trajectory, final pose, and prerequisites. To pick up an object from a table, for example, the character needs a free hand, and the object must be visible and within reach. We group actions into speech (G1), body and hand gestures (G2), object interactions (G3), quiet idle poses (G4), short movements followed by a return to the starting position (G5), and off-screen outfit changes (G6).

\textbf{Linking actions and scheduling speech.} We sample actions one segment at a time, using the final pose of each segment as the starting point for the next. In Figure~\ref{fig:3_1}(b), for example, the character steps out of frame to change outfits, returns, and waves. At the end of each action, the character can hold the pose or move directly into the next action. Once the actions are set, we sample speech windows independently. The character can speak only in the first segment, only in the second, once in each, or in neither. The same gesture can thus accompany speech or begin after the utterance ends.

\textbf{Generating a continuous shot.} Given the first frame, selected actions, and timing windows, a vision-language model describes the trajectory, contact points, and final pose for each window. It writes dialogue only within the designated speech windows. The six fields of the prompt cover the subject, shot summary, features to preserve, detailed timeline, soundscape, and musical score. H3 takes the first frame and the complete prompt and generates all segments as one continuous shot.

\subsection{Clip Screening \& Audiovisual Checks}\label{sec:04_clip_screening_and_audiovisual_checks}

\textbf{Recorded clips.} We detect frozen video from frame timestamps and repeated frames. A multimodal model then reviews each clip alongside the isolated speech. We discard clips with jump cuts, sustained mouth occlusion by stickers or microphones, poor lip sync, residual music, or interfering voices. We transcribe the final track again to check for missing words and retain complete utterances from one clearly audible host.

\textbf{Synthetic clips.} For H3 clips intended for distillation, we first check for missing words, dialogue that crosses segment boundaries, and unplanned speech during silent intervals. For clips with dialogue, we isolate speech with Inworld Voice Isolator \cite{inworldvoice} and estimate how far the mouth opens using facial landmarks detected by InsightFace \cite{insightface}. We flag clips in which the mouth stays open for an extended period without speech or remains closed while speech continues.

We check both motion continuity and whether the character completes the requested action. We estimate optical flow with SEA-RAFT \cite{searaft} and inspect the residuals after motion compensation for abrupt changes. A vision-language model checks each clip against the reference frame and action instructions. We discard clips with identity shifts, fused fingers, extra limbs, unexplained prop disappearances, or unfinished actions. We also use multiscale analysis inspired by CAMBI \cite{cambi} to filter out banding artifacts. Reviewers spot-check both sources. Table~\ref{tab:3_1} groups the retained clips by source.

\begin{table}[t]
\centering
\small
\caption{Video duration and cumulative clip retention at each screening stage}\label{tab:3_1}
\begin{tabular}{lrr}
\toprule
Screening stage & Recorded (h) & H3 (h) \\
\midrule
Input & $\approx$33.69 (100.00\%) & $\approx$401.92 (100.00\%) \\
Shot quality & $\approx$29.04 (86.20\%) & $\approx$336.75 (83.78\%) \\
Visual content & $\approx$28.89 (85.76\%) & $\approx$255.78 (63.64\%) \\
Speech \& A/V sync & $\approx$27.55 (81.77\%) & $\approx$155.67 (38.73\%) \\
\textbf{Final screening} & \textbf{24.10 (71.53\%)} & \textbf{125.75 (31.29\%)} \\
\bottomrule
\end{tabular}
\end{table}

\subsection{Hierarchical Temporal Annotations \& Training Conditions}\label{sec:04_hierarchical_temporal_annotations_and_training_conditions}

\textbf{Locating speech in the finished clip.} A vision-language model re-captions each H3 clip based on the finished video, the reference frame, the original generation prompt, and word-level timestamps. We transcribe each utterance as spoken, mark its onset and offset in the audio, and enclose the dialogue in \texttt{<d>} and \texttt{</d>} tags.

\textbf{One action on two timelines.} We annotate each clip at two levels. The Full Prompt describes the character, the setting, and the sequence of actions and dialogue. Each segment annotation carries over the final pose of the preceding segment and measures time from the start of the current segment. For example, the instruction to set down the pouch and lean forward begins with ``From 4.000s to 7.000s'' in the Full Prompt and ``From 0.000s to 3.000s'' in the second segment.

\textbf{From annotations to model inputs.} We keep dialogue in the annotations to check audiovisual timing. For streaming generation, we extract the active Segment Prompt \(P_k\) and omit the dialogue and speech descriptions. The audio track supplies the timing of articulation. During training, we align instruction onset to the nearest chunk start (Section~\ref{sec:4_1_2}). At 24 fps and 17 frames per full chunk, the closest start to \(4\) seconds is chunk 7 at \(6\times17/24=4.25\) seconds. The new prompt takes effect there, while the audio retains its original timestamps. During distillation, the student follows \(P_k\) chunk by chunk. Teacher and Fake share the paired Full Prompt \(P_{\mathrm{full}}\) and the same driving track (Section~\ref{sec:4_2_3}).

\subsection{Full-Duplex Interaction Data Construction}\label{sec:04_duplex_dialogue_and_cot_data}

\begin{figure}[t]
\centering
\includegraphics[width=\linewidth]{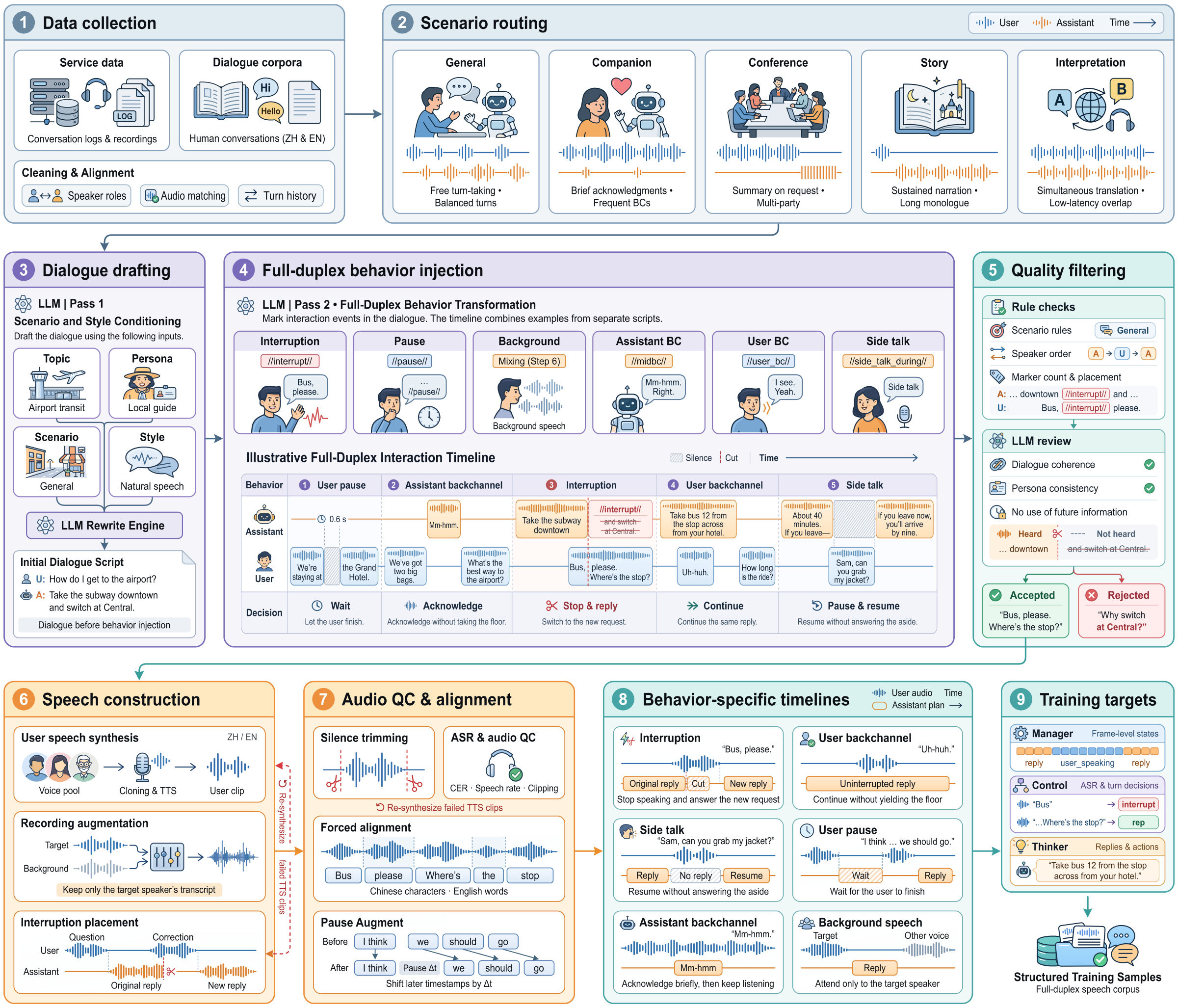}
\caption[Full-duplex interaction data construction Stages 1--9. Stage]{Full-duplex interaction data construction (Stages 1--9). Stages 1--2 source real and synthetic dialogues and route them by interaction protocol. Stages 3--5 draft scripts, inject full-duplex event markers, and filter invalid or leaking turns. Stages 6--8 construct speech, perform quality checks and word-level alignment, and assemble behavior-specific timelines. Stage 9 derives causally truncated training targets for Manager, Control, and Thinker. The central timeline illustrates five behaviors drawn from separate scripts (blue: user speech; orange: planned assistant replies; red dashed line: interruption cutoff).}\label{fig:3_5_1}
\end{figure}

Real-world spoken interaction is fundamentally continuous, overlapping, and context-dependent. To equip \textbf{Joi C1-Interaction} with the ability to perceive ongoing conversational dynamics, arbitrate turn-taking semantically, and coordinate both verbal and nonverbal responses in real time, we construct a bilingual full-duplex interaction corpus spanning recorded service dialogues and controlled synthesis. Rather than treating full-duplex data as isolated interruption clips, our nine-stage pipeline (\textbf{Figure~\ref{fig:3_5_1}}) converts raw conversations into causally aligned supervision for all three model branches---\textbf{Manager}, \textbf{Control}, and \textbf{Thinker}---covering natural turn-taking, user pauses, assistant and user backchannels, interruptions, side talk, and background speech.

\textbf{Data Collection and Scenario Routing (Stages 1--2).} To combine authentic user behavior with broad topical and stylistic coverage, \textbf{Stage 1} draws from two complementary sources: service logs paired with recorded user audio (matching each recording to its utterance, restoring speaker roles, and retaining preceding turn history) and public multi-turn dialogue corpora---NaturalConv \cite{wang_2021_naturalconv}, DuplexConv, and SmoothConv \cite{wang_2026_smoothconv_duplexconv} in Chinese, and Topical-Chat \cite{gopalakrishnan_2019_topical_chat}, PersonaChat \cite{zhang_2018_personachat}, and Multi-Session Chat (MSC) \cite{xu_2022_msc} in English. \textbf{Stage 2} routes every conversation under explicit scenario-level turn-taking protocols: \emph{general} dialogue allows free turn-taking; \emph{companion} conversations emphasize listening with brief acknowledgments; \emph{meetings} remain silent until explicitly asked to summarize; \emph{storytelling} sustains long-form narration; and \emph{simultaneous interpretation} permits translation to overlap ongoing source speech.

\textbf{Two-Pass Script Generation and Quality Filtering (Stages 3--5).} Natural recordings alone under-represent rare but critical full-duplex behaviors. For general dialogue, we use two LLM passes followed by structural and semantic checks. \textbf{Stage 3} (\emph{dialogue drafting}) conditions on topic, persona, scenario, and speaking style to produce a natural multi-turn script. \textbf{Stage 4} (\emph{full-duplex behavior injection}) edits the final exchange to mark an interruption (\texttt{//interrupt//}), a user backchannel (\texttt{//user\_bc//}), or side talk (\texttt{//side\_talk\_during//}). Ordinary turns remain unmarked. For interruptions, we mark both the cutoff point inside the assistant's planned reply and the first user word revealing the intent to interrupt. \textbf{Stage 5} (\emph{quality filtering}) enforces rule-based checks on scenario compliance, speaker ordering, marker counts, and marker placement, followed by an independent LLM review of coherence, persona consistency, and causal integrity. Any script in which a speaker references information not yet uttered is discarded---for example, rejecting ``Why switch at Central?'' when the user interrupted before the assistant mentioned Central. Appendix~\ref{sec:appendix_duplex_prompts} summarizes the five scenario protocols and provides excerpts from the generation and quality review prompts.

\textbf{Speech Construction, Alignment, and Behavior Timelines (Stages 6--8).} Turning filtered scripts into realistic full-duplex audio requires tight acoustic quality control and temporal precision. \textbf{Stage 6} (\emph{speech construction}) synthesizes user utterances via speaker-conditioned TTS and augments recordings for challenging overlap cases: side talk is rewritten as an aside to a bystander and resynthesized in the user's voice when available, while background speech mixes in another speaker's recording while retaining only the target user's transcript. \textbf{Stage 7} (\emph{audio QC and alignment}) trims excess silence, cross-checks ASR transcripts against source scripts, screens speaking rate and clipping (resynthesizing failing clips), and runs forced alignment to obtain character-level Chinese and word-level English timestamps. The marker inventory in Figure~\ref{fig:3_5_1} also covers user pauses (\texttt{//pause//}) and assistant backchannels (\texttt{//midbc//}). In the general-dialogue pipeline, we optionally add these behaviors after alignment and shift subsequent timestamps by the duration of the inserted silence. \textbf{Stage 8} (\emph{behavior-specific timelines}) places user waveforms, event markers, and planned assistant replies onto a unified timeline covering all core behaviors---waiting during pauses, inserting brief acknowledgments without seizing the floor, continuing through user backchannels, pausing and resuming around side talk, ignoring non-target background voices, and cutting off superseded replies on interruptions. Crucially, \emph{yielding the floor} and \emph{subsequently responding} are labeled as distinct decisions: in the Figure~\ref{fig:3_5_1} example, the assistant stops when it hears ``Bus'' and begins answering only after the user finishes asking ``Where's the stop?''

\textbf{Causal Training Targets (Stage 9).} From each aligned timeline, \textbf{Stage 9} exports structured, leakage-free supervision aligned to the shared sequence for all three branches (Sections~\ref{sec:07_three_branch_architecture}--\ref{sec:07_semantic_control}). At every decision point, Control receives only the user speech heard up to that tick. Whenever an assistant reply is interrupted, we estimate how much audio was actually played to the user and retain only that heard prefix in the dialogue history (excluding the crossed-out suffix in Figure~\ref{fig:3_5_1}). The resulting corpus provides frame-level interaction states for \textbf{Manager}, semantic turn-taking decisions (with optional causal transcripts) for \textbf{Control}, and spoken replies, backchannels, and optional visual action descriptions for \textbf{Thinker}. Finally, we verify that audio segments and supervision targets remain strictly aligned after tokenization and batching. Appendix~\ref{sec:appendix_interaction_schemas} illustrates the system prompt and the three branches' supervision targets.

\begin{figure}[t]
\centering
\includegraphics[width=\linewidth,height=0.55\textheight,keepaspectratio]{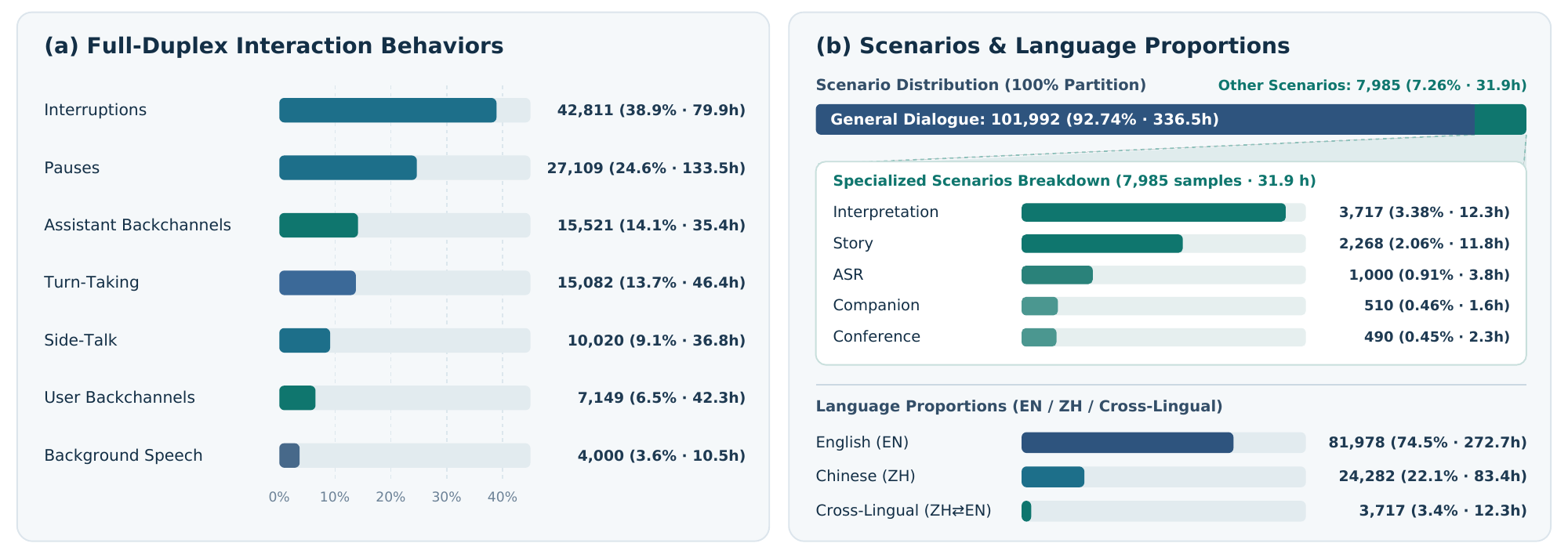}
\caption[Full-duplex training corpus composition across 109,977 sampl]{Full-duplex training corpus composition across 109,977 samples (368.34 hours). (a) Coverage of the seven core full-duplex interaction behaviors (\texttt{Interruptions}, \texttt{Pauses}, \texttt{Assistant Backchannels}, \texttt{Turn-Taking}, \texttt{Side-Talk}, \texttt{User Backchannels}, and \texttt{Background Speech}, which may co-occur within a clip). (b) Mutually exclusive breakdown across dialogue scenarios (\texttt{General Dialogue}, \texttt{Interpretation}, \texttt{Story}, \texttt{ASR}, \texttt{Companion}, and \texttt{Conference}, corresponding to the Stage 2 protocols plus ASR alignment) and language proportions (\texttt{EN}, \texttt{ZH}, and \texttt{ZH<->EN}, comprising 2,605 \texttt{zh->en} and 1,112 \texttt{en->zh}).}\label{fig:3_5_2}
\end{figure}

{\looseness=-1 \textbf{Corpus Scale and Composition.} Following the nine-stage pipeline above, the resulting bilingual training corpus totals \textbf{109,977 samples} (\textbf{368.34 hours}; mean 12.06 s, median 10.35 s per window). As summarized in \textbf{Figure~\ref{fig:3_5_2}}, it spans seven core full-duplex interaction behaviors---interruptions, pauses, assistant and user backchannels, turn-taking, side-talk, and background speech---across general dialogue and specialized scenarios (\emph{Interpretation}, \emph{Story}, \emph{ASR}, \emph{Companion}, and \emph{Conference}) in English (\textbf{74.5\%}), Chinese (\textbf{22.1\%}), and bidirectional \texttt{zh<->en} interpretation (\textbf{3.4\%}).\par}

\Needspace{6\baselineskip}
\FloatBarrier
\section{Joi C1-Avatar: Causal World Model Distillation}\label{sec:chap4}
\subsection{Model Architecture}\label{sec:05_model_architecture}

\textbf{Overview.} Joi C1-Avatar generates video one chunk at a time from a reference portrait, a stream of action instructions, and a speech track. For each chunk, the model reads the pose from previous frames and locates the active instruction and upcoming speech on a shared timeline. Rolling Prompt Anchoring (RPA) encodes time since instruction onset. Audio Lookahead Attention (ALA) lets upcoming speech guide current lip movements (Section~\ref{sec:05_model_architecture}).

We train two LoRA adapters in sequence on a frozen MiniMax H3 backbone. The first adapts the bidirectional model to a supplied audio track, and the second enables chunkwise autoregressive generation. Heterogeneous DMD then reduces denoising to four steps per chunk (Section~\ref{sec:05_three_stage_training}).

H3's single-stream Transformer processes text, reference inputs, and target audio and video in one token sequence. We group audio and video by time and control which instructions, past frames, and speech samples each chunk can access.

\subsubsection{Chunkwise Autoregressive Generation with TA2V}\label{sec:4_1_1}

Joi C1-Avatar builds on MiniMax H3-Base \cite{minimaxh3}, which jointly generates video and audio from text (T2VA) or reference inputs (Ref2VA). In a real-time dialogue system, however, an upstream text-to-speech (TTS) module typically synthesizes the reply first, determining its wording, pace, and pauses. The video generator must then synchronize the avatar's performance with that specific recording. We therefore treat the driving audio \(A\) as a known condition and model only the video \(V\). Given a text prompt \(P\) and a reference image \(I\), the transition from Ref2VA to text-and-audio-to-video generation (TA2V) takes the form

\[
p_\theta(V,A\mid P,I)\quad\longrightarrow\quad p_\theta(V\mid P,I,A).
\]

We retain both audio pathways in H3 and supply the same driving track \(A\) as reference and target audio. The reference conveys the rhythm of the entire utterance. In the target sequence, we place clean audio latents \(a=E_{\mathrm{audio}}(A)\) at their corresponding timestamps to provide fine-grained articulation cues. Throughout denoising, we hold the audio latents fixed and update only the video latents.

Conditioning on speech gives us control over the audio track, but H3 still uses bidirectional attention to model all video frames jointly across the clip. This dependence on future frames limits its use in streaming dialogue. We therefore convert H3 into a chunkwise autoregressive model. We divide the video latents into \(K\) temporal chunks \(x_1,\ldots,x_K\). Each full chunk contains five latent frames that span \(1,4,4,4,4\) source frames, respectively, for a total of 17 frames. Within each chunk, bidirectional attention captures local spatiotemporal relationships. Across chunks, causal attention restricts access to previously generated video. At time \(\tau_k\), when generation of chunk \(k\) begins, the model retrieves representations of the video history \(x_{<k}\) from the key--value (KV) cache and combines them with the conditions \(c_{\leq\tau_k}\) available at that time. The conditional video distribution factorizes as

\begin{equation}
p_\theta(x_{1:K}\mid c)=\prod_{k=1}^{K}
 p_\theta(x_k\mid x_{<k},c_{\leq\tau_k}).
\label{eq:1}
\end{equation}

To support chunkwise generation, we also change how we pack audiovisual tokens. The bidirectional model groups target tokens by modality, placing all left-channel audio first, followed by all right-channel audio and then all video. This layout separates tokens that correspond to the same time interval. We retain the text and reference prefix \(B\) and group the left- and right-channel audio tokens \(A_k^{\mathrm L},A_k^{\mathrm R}\) with the video tokens \(V_k\) from the same interval to form \(C_k=[A_k^{\mathrm L},A_k^{\mathrm R},V_k]\). For three consecutive chunks, the original and autoregressive layouts are

\[
\begin{aligned}
 X_{\mathrm{bi}} &= [B \mid A_1^{\mathrm L} A_2^{\mathrm L} A_3^{\mathrm L}
                     \mid A_1^{\mathrm R} A_2^{\mathrm R} A_3^{\mathrm R}
                     \mid V_1 V_2 V_3],\\
 X_{\mathrm{AR}} &= [B \mid C_1 \mid C_2 \mid C_3].
\end{aligned}
\]

Each token carries its three-dimensional positional encoding with it when reordered. Preserving the original temporal and spatial coordinates keeps audio and video aligned during chunkwise generation.

\subsubsection{Rolling Prompt Anchoring (RPA)}\label{sec:4_1_2}

\begin{figure}[t]
\centering
\includegraphics[width=\linewidth,height=0.55\textheight,keepaspectratio]{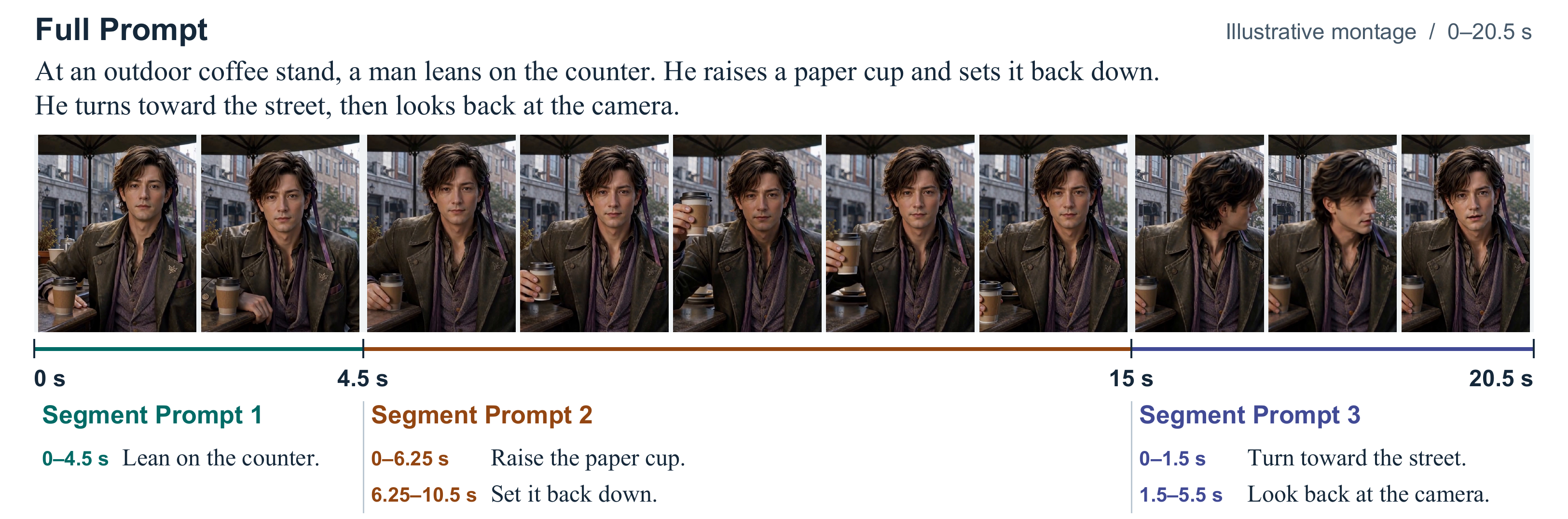}
\caption[ Video time runs continuously, while each Segment Prompt sta]{\textbf{Full Prompt and Segment Prompts for a single clip.} Video time runs continuously, while each Segment Prompt starts at local time zero. We added the prompts and the illustrative 20.5-second timeline.}\label{fig:4_1}
\end{figure}

\textbf{Full Prompt and Segment Prompt.} Chunkwise autoregressive generation lets the avatar produce video as speech arrives. In full-duplex dialogue, however, users can make new requests at any time, and the avatar must adapt its actions as the instructions change. Since the full action sequence is unavailable in advance, we describe each performance at two time scales. The Full Prompt \(P_{\mathrm{full}}\) describes the subject, setting, sequence of actions, and speaking style for the Stage 1 bidirectional model and the Stage 3 Teacher and Fake. The Stage 2 causal model and the Stage 3 student receive only the Segment Prompt \(P_k\) for the current segment. All chunks in a segment share this prompt, which specifies actions and their timing relative to the segment onset. The driving audio determines the timing and rhythm of speech. Figure~\ref{fig:4_1} illustrates these two time scales. The Full Prompt describes a man leaning on a coffee counter, raising and setting down a paper cup, and turning toward the street before looking back at the camera. Each Segment Prompt specifies the actions for its own segment. The second segment begins at \(4.5\) s on the montage timeline. Its instruction to set the cup back down begins at local time \(6.25\) s, corresponding to \(10.75\) s on the montage timeline.

\textbf{Rolling prompt anchoring on a local timeline.} Segment Prompts let the avatar respond to new instructions, but a single prompt can span many chunks. The model must therefore track how far it has progressed through the requested action. Existing streaming methods adjust temporal position encodings to maintain consistency over long videos. LongLive \cite{longlive} computes rotary position embeddings (RoPE) from global frame indices, which can eventually exceed the range seen during training. Vidu S1 \cite{vidus1} and \(\infty\)-RoPE \cite{infinityrope} remap positions within a sliding window to keep visible frames within a bounded range. These coordinates capture temporal relationships among frames but provide no explicit reference to when the current instruction took effect. Once the start of an action leaves the history window, the model may struggle to infer how long it has been active. Consider the instruction ``Hold your right hand up for six seconds, then lower it over two seconds.'' At 24 fps, seven full history chunks cover only \(4.96\) s. After five and six seconds, the prompt is identical and the visible poses are nearly indistinguishable. At five seconds the avatar should hold for another second, whereas at six it should begin to lower its hand.

We introduce Rolling Prompt Anchoring (RPA) to give each Segment Prompt its own local timeline. The relative positions of text and video tokens encode how long the current instruction has been active. When a new instruction takes effect, we shift the temporal coordinates of the text and reference inputs together so that the conditioning prefix is placed at a fixed distance before the first video chunk governed by that instruction. The prefix coordinates then stay fixed as video time advances. During training, we align the annotated onset of segment \(s\) to the nearest chunk boundary (Section~\ref{sec:04_hierarchical_temporal_annotations_and_training_conditions}). At inference, a new instruction takes effect at the next chunk to be generated. Let \(S_s\) denote the global start coordinate of that chunk, and let \(D\) denote a fixed rollback distance between the conditioning prefix and the first video chunk; Section~\ref{sec:05_clean_audio_dmd_and_streaming_alignment} specifies how it is chosen. The prefix \(B_s\) contains a text region of length \(L_s\), including reference tags and placeholders, and a reference region spanning \(D_s\) time units. For a zero-based text token index \(j\) and a reference token at offset \(u\) from the start of the reference region, RPA assigns the temporal coordinates

\[
t_s^{\mathrm{text}}(j)=S_s-D-D_s-L_s+j,\qquad
 t_s^{\mathrm{ref}}(u)=S_s-D-D_s+u .
\]

The temporal distance between a video token at time \(t\) and the last text token of the active instruction is

\begin{equation}
t-t_s^{\mathrm{text}}(L_s-1)
 =\underbrace{D+D_s+1}_{\text{prefix offset}}+\underbrace{(t-S_s)}_{\text{elapsed time since activation}}.
\label{eq:2}
\end{equation}

\begin{figure}[t]
\centering
\includegraphics[width=\linewidth,height=0.55\textheight,keepaspectratio]{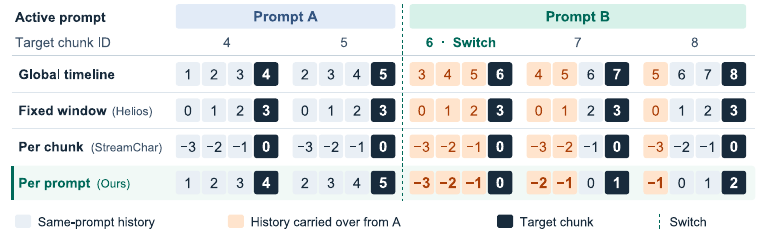}
\caption[ We illustrate each rule with the same three history chunks ]{\textbf{Temporal indexing across a prompt switch.} We illustrate each rule with the same three history chunks and one target, abstracting away cache policies \cite{helios,streamchar}. A starts at chunk 0. When B starts at chunk 6, chunks 3--5 take local indices \(-3,-2,-1\). Both per-chunk and per-prompt indexing place the target at 0 here. Only the latter advances to 1 and 2 on the next two steps.}\label{fig:4_2}
\end{figure}

In Equation~\ref{eq:2}, the text length \(L_s\) cancels and the prefix offset \(D+D_s+1\) remains constant throughout the segment. Only \(t-S_s\) changes, so the model can track progress even after the start of the action leaves the history window. Figure~\ref{fig:4_2} draws the same relation with local indices centered on prompt onset: the identity \(R(a)^{\top}R(b)=R(b-a)\) makes shifting the conditioning prefix along the shared timeline equivalent to renumbering queries and history keys. Prompt A starts at chunk 0, and B takes over at chunk 6. The history chunks 3--5 carried over from A become \(-3,-2,-1\), the target is \(0\), and the next two targets advance to \(1\) and \(2\) while the prefix stays fixed. Per-chunk indexing gives the same numbers at the switch, but resets the target to \(0\) at every subsequent step, so the query-to-prefix offset no longer changes with elapsed time. Global and fixed-window indexing likewise lack a reference tied to the active prompt. Each step of the local index supplies one more chunk of elapsed-time evidence. At the next switch, RPA updates only the conditioning prefix while the global audiovisual timeline continues uninterrupted.

\textbf{Prefix isolation and history reuse.} RPA gives each instruction a local time reference, but frequent prompt switches can also increase computation. At each switch, LongLive \cite{longlive} re-encodes recent video frames with the new text to refresh the key--value cache. The authors report that a single switch in a 10-second clip adds approximately \(6\%\) to the total processing time. To reduce this overhead, we maintain separate key--value caches for the conditioning prefix and the audiovisual history. During autoregressive flow matching, a segment-wise attention mask controls which inputs each segment can access. During distillation and online inference, the model jointly encodes the text and reference inputs with bidirectional attention only when a new instruction takes effect. It then replaces the old prefix and retains the cached audiovisual history. This lets RPA reset the instruction timeline while the avatar continues the new action from the pose at the end of the preceding segment.

\subsubsection{Audio Lookahead Attention (ALA)}\label{sec:4_1_3}

\begin{figure}[t]
\centering
\includegraphics[width=\linewidth,height=0.55\textheight,keepaspectratio]{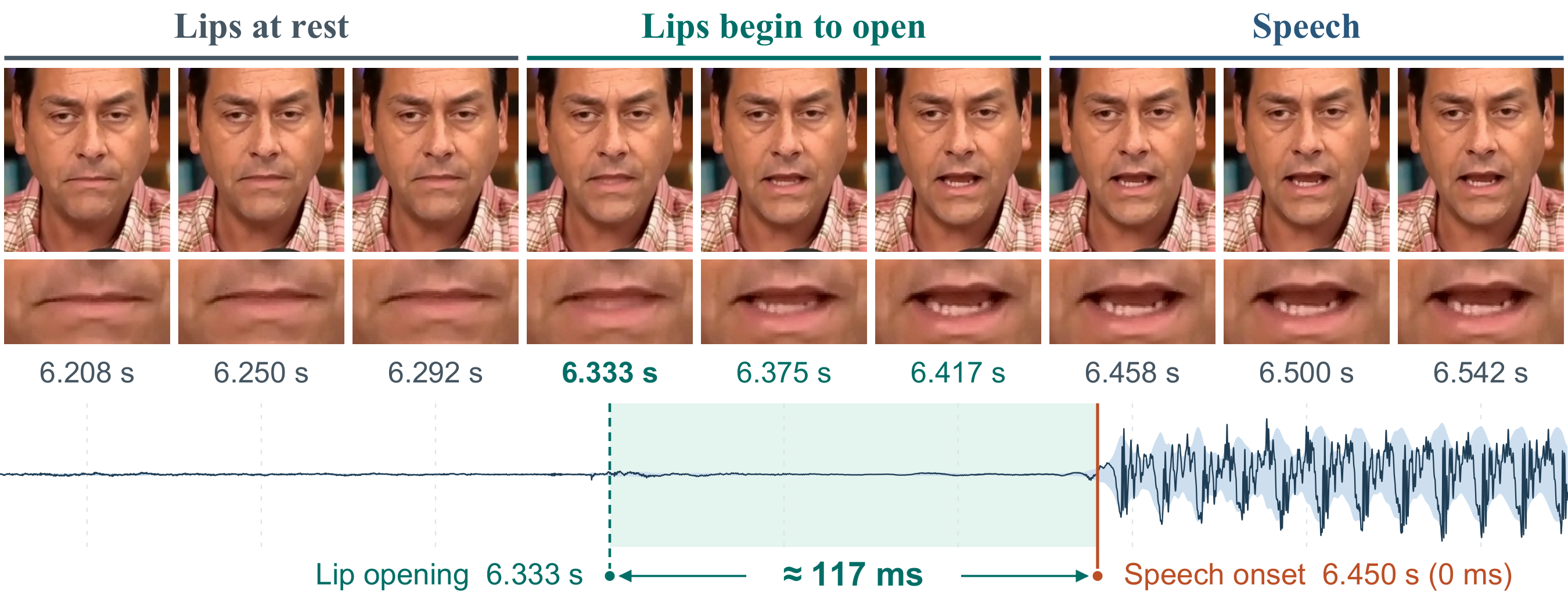}
\caption[ Nine frames and lip crops align with the waveform below amp]{\textbf{Preparatory lip movements before speech onset.} Nine frames and lip crops align with the waveform below (amplitude envelope in light blue). The lips part at \(6.333\) s, about \(117\) ms before speech begins at \(6.450\) s (green interval).}\label{fig:4_3}
\end{figure}

Rolling Prompt Anchoring controls the timing of actions specified in text. Lip movements require finer timing. As speakers plan an utterance, they often prepare their lips for the first sound before it becomes audible. In Figure~\ref{fig:4_3}, the speaker's lips begin to part about 117 ms before speech onset. We call this movement \emph{pre-opening}. Bilabial sounds such as /p/ also require preparation, with the lips closing before the acoustic burst \cite{speechgestures}. Streaming avatar models such as StreamAvatar \cite{streamavatar} and AURA \cite{aura} rely on current and past audio at inference, limiting their access to cues about upcoming sounds. When an instruction such as ``start answering'' arrives during silence, the model has little information about when speech will begin or which lip shape to prepare. In our experiments without audio lookahead, the avatar often opened and closed its mouth repeatedly before speaking. We attribute this behavior to a possible conflict between the instruction to speak and the silence that favors a resting mouth position.

\textbf{Audio Lookahead Attention.} To model these preparatory movements, we introduce Audio Lookahead Attention (ALA). ALA uses upcoming sounds and their timing to guide lip motion in the current video chunk. Attention is asymmetric across modalities. Video attention remains causal across chunks, while the current chunk can also attend to as many as \(H\) future audio chunks. Because attention within each chunk is bidirectional, the hidden states of future audio tokens may already encode visual information from the same interval. Attending directly to those states during training would give the model access to future video. We therefore copy clean audio latents before any audiovisual interaction and append the copies to the current chunk as additional audio conditions. Let \(A_j=[A_j^{\mathrm L},A_j^{\mathrm R}]\) denote the stereo audio tokens of chunk \(j\) and \(\widetilde A_{j\to k}\) their lookahead copy for chunk \(k\). For a sequence of \(K\) video chunks, ALA gives chunk \(k\) the following input.

\begin{equation}
\widetilde C_k=[A_k^{\mathrm{L}},A_k^{\mathrm{R}},V_k\mid\widetilde A_{k+1\to k},\ldots,\widetilde A_{m_k\to k}],
 \qquad m_k=\min(k+H,K).
\label{eq:3}
\end{equation}

To preserve the time interval between the current frame and upcoming speech, we retain each audio token's original three-dimensional position and change only its chunk index in the attention mask. For a source token \(a\in A_j\), the position \(\mathbf p\) and mask index \(g\) of its lookahead copy \(\tilde a_{j\to k}\) satisfy

\[
\mathbf p(\tilde a_{j\to k})=\mathbf p(a),\qquad g(\tilde a_{j\to k})=k,\qquad k<j\le m_k.
\]

The mask makes upcoming speech accessible to the current chunk, while the relative positions tell the model how much time remains until speech onset. For example, if speech begins at the start of chunk 5, the avatar can part or close its lips near the end of chunk 4 according to the first phoneme. If the upcoming audio remains silent, the lips can stay at rest. At inference, each layer caches only the keys and values of the current chunk's own audio and video tokens. We discard the copies after attention and advance the window by one chunk, keeping the history cache free of duplicates.

\textbf{Lookahead window and real-time inference.} Based on our dialogue experiments, we set \(H=2\). At 24 fps, each full video chunk spans 17 frames, giving the model access to up to \(2\times17/24\approx1.42\) s of upcoming speech. Within this window, the model learns when to move the lips from the speech content and timing. In our full-duplex system, the large language model (LLM) generates a reply and the text-to-speech (TTS) module streams synthesized speech into a playback buffer. Both run asynchronously with video generation. TTS typically runs ahead, so ALA can read the buffered audio without waiting. When the buffer falls short of a full window, the delay depends on how long TTS takes to synthesize the missing audio.

\subsection{Three-Stage Training}\label{sec:05_three_stage_training}

\begin{figure}[t]
\centering
\includegraphics[width=\linewidth,height=0.55\textheight,keepaspectratio]{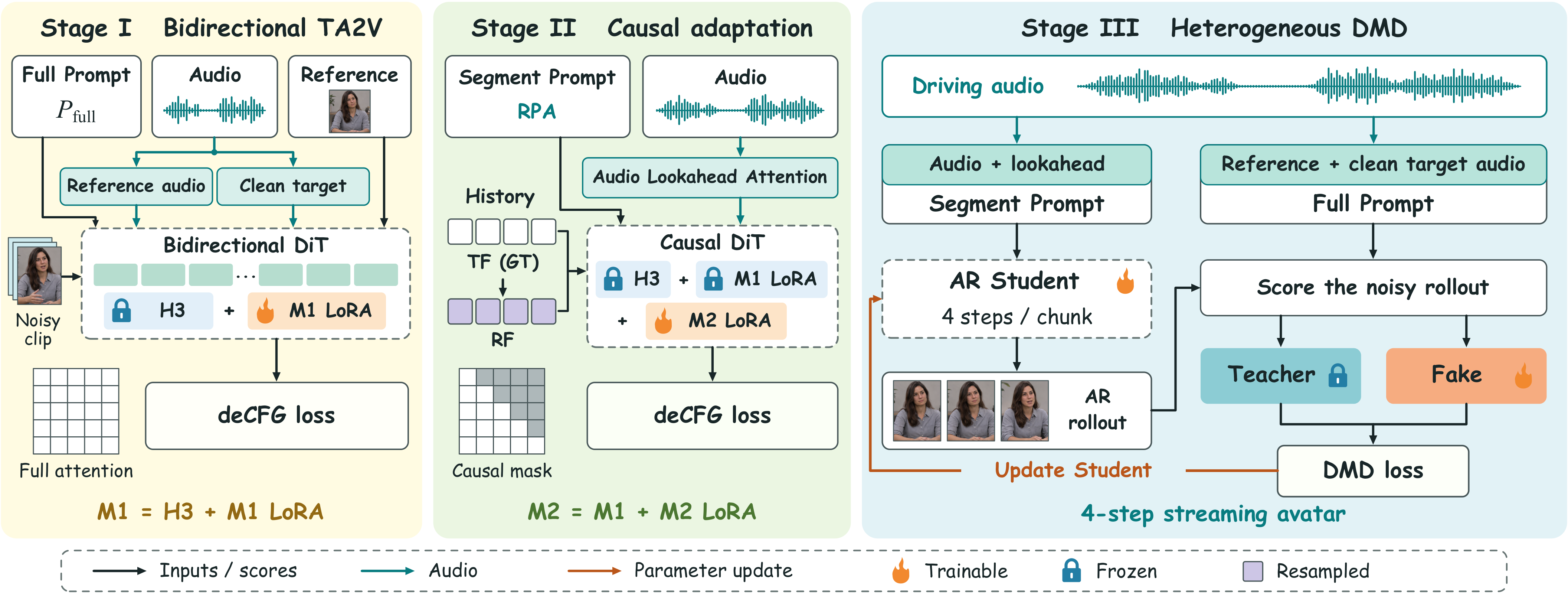}
\caption[ Stages 1 and 2 train M1 LoRA and M2 LoRA, respectively, wit]{\textbf{Three-stage training of Joi C1-Avatar.} Stages 1 and 2 train M1 LoRA and M2 LoRA, respectively, with deCFG. Stage 1 uses a Full Prompt and the same speech as reference and fixed clean target audio. Stage 2 uses Segment Prompts with Teacher Forcing (TF) followed by Resampling Forcing (RF). In Stage 3 the student generates chunks from Segment Prompts. Teacher and Fake score the same noisy clip with a shared Full Prompt and driving audio.}\label{fig:4_4}
\end{figure}

We adapt MiniMax H3-Base into an autoregressive model with four denoising steps per chunk (Figure~\ref{fig:4_4}). Stage 1 fine-tunes the bidirectional model on avatar videos to follow a supplied audio track. Stage 2 introduces chunk-causal attention and ALA, training first on recorded history and then on reconstructed history. In Stage 3, the student generates its own history as we distill it to four steps with heterogeneous DMD.

\subsubsection{Stage 1: LoRA Adaptation for Bidirectional TA2V}\label{sec:4_2_1}

We retain bidirectional attention, freeze the MiniMax H3-Base weights \(W_{\mathrm{H3}}\), and train only the low-rank adapter M1 LoRA on avatar videos. Its weight update \(\Delta_1\) gives the bidirectional TA2V model \(M_1=W_{\mathrm{H3}}+\Delta_1\).

\textbf{Dual audio anchoring.} The reference image \(I\) and Full Prompt \(P_{\mathrm{full}}\) specify the subject, setting, and action sequence. With reference audio alone, H3 sometimes generated a different utterance and moved the lips to match it. Fixing target audio alone still left lip-sync errors in some clips. We therefore supply the same track \(A\) to both pathways as in Section~\ref{sec:4_1_1}. We fix the target audio at diffusion timestep zero and apply noise and supervision only to video latents.

\textbf{Inverse guidance for flow matching (deCFG).} Let \(x\) denote the clean video latent, \(\epsilon\) standard Gaussian noise, and \(\sigma\) a noise level shared across the clip. The flow matching input and target velocity are

\[
x_\sigma=(1-\sigma)x+\sigma\epsilon,\qquad v^\star=\epsilon-x .
\]

The public H3 checkpoint has classifier-free guidance (CFG) baked in \cite{minimaxh3}. Its conditional branch predicts \(v_g=v_u+s(v_c-v_u)\), where \(v_c\) and \(v_u\) are the conditional and empty-text velocities. Fitting \(v_g\) directly to \(v^\star\) would pull the amplified difference back to its unguided scale. We use the Guidance-Free Training (GFT) reparameterization \cite{gft} to recover the conditional velocity inside the loss. Code World Model 2.0 also uses GFT to adapt the guidance-distilled H3 backbone \cite{codeworld2}. The two passes share \(x_\sigma\), \(\sigma\), the reference image, and both audio inputs. We denote the full conditions by \(c\), the same conditions with text removed by \(c_\varnothing\), and stop-gradient by \(\operatorname{sg}\).

\[
v_g=f_\theta(x_\sigma,\sigma,c),\qquad
 v_u=\operatorname{sg}\!\left[f_\theta(x_\sigma,\sigma,c_\varnothing)\right].
\]

In Stages 1 and 2, we set \(s=4.0\) and supervise the recovered velocity with \(v^\star\).

\begin{equation}
\widehat v_c=v_u+\frac{v_g-v_u}{s},\qquad
 \mathcal L_{\mathrm{deCFG}}=\mathbb E\!\left[\operatorname{MSE}(\widehat v_c,v^\star)\right].
\label{eq:4}
\end{equation}

With text, gradients flow only through \(v_g\). When we randomly drop text, we supervise the empty-text prediction directly with \(v^\star\). We use \(M_1\) to initialize the Stage 2 model and both Stage 3 score estimators.

\subsubsection{Stage 2: Progressive Causal Adaptation}\label{sec:4_2_2}

\textbf{Chunk-causal attention and token layout.} To adapt the bidirectional model \(M_1\) to autoregressive generation, we group audiovisual tokens by time chunk instead of modality. Each chunk \(C_k=[A_k^{\mathrm L},A_k^{\mathrm R},V_k]\) contains left-channel audio, right-channel audio, and video tokens from the same interval. Attention remains bidirectional within each chunk, while cross-chunk video attention is restricted to earlier chunks (Section~\ref{sec:4_1_1}). RPA anchors each Segment Prompt to its first active chunk, and ALA gives the current chunk access to audio from up to two subsequent chunks. To predict multiple chunks in parallel in a single forward pass, we pack history chunks and target chunks separately. For three chunks under one prompt, omitting the temporary audio lookahead tokens gives the training sequence

\[
X_{\mathrm{train}}=\bigl[B\mid
 \underbrace{C_1^{\mathrm{hist}}\mid C_2^{\mathrm{hist}}}_{\text{history chunks}}
 \mid\underbrace{C_1^{\mathrm{tgt}}\mid C_2^{\mathrm{tgt}}\mid C_3^{\mathrm{tgt}}}_{\text{target chunks}}\bigr].
\]

The history and target copies of each chunk share spatiotemporal coordinates. We add noise only to the video tokens in the target copies. The attention mask limits the history visible to target chunk \(k\) to the preceding \(k-1\) chunks, preventing it from accessing its own clean video.

\textbf{From Teacher Forcing to Resampling Forcing.} We begin with Teacher Forcing (TF), using ground-truth (GT) video as history to teach the model to predict the next chunk from preceding frames. At inference, however, the model feeds its own predictions back as inputs, so deviations from the ground truth can accumulate across chunks. To expose the model to these errors during training, we then switch to Resampling Forcing (RF) \cite{resamplingforcing}. We add noise to the ground-truth history, reconstruct it with the current model, and use the reconstruction as history. For target chunk \(k\), TF and RF supply the following histories.

\[
h_i^{\mathrm{TF}}=x_i,\qquad
 h_i^{\mathrm{RF}}=\operatorname{sg}\!\left[D_\theta\!\left((1-\rho_i)x_i+\rho_i\xi_i,\rho_i\mid h_{<i},c_i\right)\right],
 \qquad i<k .
\]

Here \(\rho_i\) is the resampling noise level, \(\xi_i\) is Gaussian noise, \(D_\theta\) is the denoising operator, and \(c_i\) contains the Segment Prompt, reference image, and audio for chunk \(i\). We stop gradients through the RF reconstruction. Both phases supervise the current chunk with ground-truth video \(x_k\) using the Stage 1 deCFG loss in Equation~\ref{eq:4}. We sample a noise level \(\sigma_k\) independently for each target chunk and average the per-chunk mean squared errors with equal weights. The empty-text branch drops only the active Segment Prompt and retains the audiovisual history, reference image, and driving audio. Throughout Stage 2, we freeze the H3 backbone and M1 LoRA and train only the new M2 LoRA adapter (\(\Delta_2\)). The resulting causal model \(M_2=M_1+\Delta_2\) initializes the Stage 3 student.

\subsubsection{Stage 3: Heterogeneous DMD}\label{sec:4_2_3}

\textbf{Segment-level generation and full-clip scoring.} In full-duplex dialogue, action instructions arrive as the conversation unfolds. Giving the student the Full Prompt during training would let it plan future actions that are still unknown at inference time, when only the current Segment Prompt is available. For the scoring models, however, the full action sequence provides the context needed to assess timing and transitions between actions. We therefore use different text conditions for generation and scoring in distribution matching distillation (DMD) \cite{yin2024dmd,yin2024dmd2}. The student generates each chunk from the active Segment Prompt. The bidirectional Teacher and Fake score the entire clip under the same Full Prompt. Both prompts come from hierarchical annotations of the same performance (Section~\ref{sec:04_hierarchical_temporal_annotations_and_training_conditions}). Both scoring models use the dual audio anchoring from Section~\ref{sec:4_2_1} with the same audio that drives the student.

\textbf{Distillation setup.} As shown in Table~\ref{tab:4_1}, we initialize the student from the causal model \(M_2\) and Teacher and Fake from separate copies of the bidirectional model \(M_1\). With Self Forcing \cite{selfforcing}, the student generates clips of approximately 10 seconds, conditioning each chunk on its own previous predictions. Teacher and Fake score the same noisy clip, and the difference between their scores guides the student update. We freeze Teacher and update Fake five times per student update. The distilled student takes four denoising steps per video chunk.

\begin{table}[t]
\centering
\small
\caption{Weights, context, and updates during distillation. The H3 backbone and both earlier LoRA adapters remain frozen.}\label{tab:4_1}
\begin{tabularx}{\linewidth}{ll>{\raggedright\arraybackslash}Xl}
\toprule
Role & Active weights & Temporal context and text & Updated \\
\midrule
Student & \(M_2+\Delta_S\) & Chunk-causal, Segment Prompt \(P_k\) & \(\Delta_S\) \\
Teacher & \(M_1\) & Bidirectional, Full Prompt \(P_{\mathrm{full}}\) & None \\
Fake & \(M_1+\Delta_F\) & Bidirectional, Full Prompt \(P_{\mathrm{full}}\) & \(\Delta_F\) \\
\bottomrule
\end{tabularx}
\end{table}

\subsection{Clean-Audio DMD Distillation and Long-Horizon Streaming Alignment}\label{sec:05_clean_audio_dmd_and_streaming_alignment}

\textbf{Three-step distillation and streaming alignment.} Building on the four-step heterogeneous-DMD student from Section~\ref{sec:4_2_3}, we further reduce denoising to three steps per video chunk and align the conditioning and cache protocols used by DMD training and long-horizon KV-cache inference. The three-step model retains the same student, Teacher, and Fake initialization: the student follows the active Segment Prompt chunk by chunk, while Teacher and Fake score the complete clip under the Full Prompt. This model serves as the backbone for quantization and pruning in Section~\ref{sec:chap5}.

\textbf{Failure modes of naive DMD and streaming inference.} Directly applying standard distribution matching distillation and conventional KV-cache streaming to autoregressive audio-visual generators exposes four main failure modes:

\noindent \textbf{Matched-noise audio scoring causes progressive mouth closure:} Standard implementations corrupt audio with the same noise level as video (\(\sigma_a = \sigma_v\)). At high video noise levels, the bidirectional teacher cannot resolve frame-accurate phoneme boundaries from heavily corrupted audio and defaults to a conservative closed-mouth velocity prior, causing lip articulation to weaken as training progresses.

\noindent \textbf{Text shortcuts in training data suppress audio-only speech:} Many voiced clips in standard audio-visual datasets carry explicit speech descriptors (e.g., "speaking", "explaining"). The student rapidly learns to gate mouth opening on text cues, refusing to speak when deployed under action-only prompts paired with driving audio.

\noindent \textbf{Train--inference streaming protocol mismatch induces persistent closed-mouth bias, pose regression, and multi-limb artifacts:} If training does not match the persistent KV sink used at inference, a brief initial silence or breath produces a closed-mouth sink chunk permanently anchored at the front of the attention window, biasing subsequent long streams toward closed lips. Furthermore, when switching action segments, placing a refreshed prefix containing the static reference portrait directly adjacent to the current chunk (zero rollback distance) grants excessive attention weight to the initial pose, causing pose regression or multi-limb artifacts.

\noindent \textbf{Few-step piecewise trajectory error and late-stage DMD overshoot:} Compressing denoising to 3 steps leaves an overly wide final interval on uniform schedules, amplifying minor velocity errors into distorted hands and oversharpened expressions. Moreover, the normalized reverse-KL gradient of DMD maintains \(O(1)\) magnitude near the optimum as its denominator shrinks; combined with coupled learning-rate decay that freezes the fake-score critic in low-noise regimes, training can overshoot past its quality peak and produce oversharpening, distorted lips, and asynchronous blinking.

\textbf{Core optimizations.} To address these four failure modes, we introduce four coordinated mechanisms spanning supervision signals, denoising trajectories, streaming protocols, and optimization stability:

\noindent \textbf{Clean-audio scoring and student-side stochastic text dropout:} Under audio-driven generation, video latents sample shifted noise levels \(\sigma_v\) as usual, while driving audio fed into both the teacher and critic is fixed to zero noise (\(\sigma_a = 0\)), preserving frame-accurate phoneme and lip-motion supervision across all noise scales. During student rollouts, text condition embeddings are stochastically zeroed out (while retaining positional encodings, reference portrait, and driving audio; the scoring networks still receive full text and clean audio), paired with balanced data separating action-only instructions from speech captions. This reduces reliance on the text-over-audio shortcut while preserving prompt-following accuracy.

\noindent \textbf{Final-step schedule compression and interior trajectory velocity consistency:} We refine the Flow Matching\cite{lipman2023flow} schedule with a final-step compression factor \(\gamma \in (0, 1]\) shared between training and inference:

\[
b_k = 1 - \frac{k}{(N - 1) + \gamma}, \qquad \sigma_k = \frac{s_{\mathrm{shift}} \, b_k}{1 + (s_{\mathrm{shift}} - 1) b_k}
\]

Here \(s_{\mathrm{shift}}\) controls how the baseline noise level \(b_k\) is mapped to \(\sigma_k\), with no change when \(s_{\mathrm{shift}}=1\).
Tightening the high-risk final step shifts denoising load into the earlier steps and suppresses terminal overshoot artifacts. To prevent piecewise kinks that induce long-stream drift, inspired by the distributional trajectory regression objective of AnyFlow 2.0\cite{gu2026anyflow2}, we sample interior points \((x_q, \sigma_q)\) along the student's exit segment and regularize the student velocity against the frozen bidirectional teacher's instantaneous clean-audio velocity \(v_{\mathrm{tea}}\):

\[
\mathcal{L}_{\mathrm{total}} = \mathcal{L}_{\mathrm{DMD}} + \lambda_{\mathrm{traj}}\,\mathbb{E}\left[\|v_{\mathrm{stu}} - \operatorname{sg}(v_{\mathrm{tea}})\|_2^2\right]
\]

\noindent \textbf{Train--inference aligned 3-segment KV cache and prefix RoPE rollback anchoring:} We use the same 3-segment KV-cache layout across training rollouts and online streaming inference. Specifically, \textbf{Segment 0 (Condition Prefix)} stores the current segment's text, reference portrait, and reference audio features without consuming history quota; upon segment switching, it is prefilled independently and replaced as a block to prevent new conditions from attending to stale visual noise. \textbf{Segment 1 (Persistent Sink)}\cite{xiao2024streamingllm} permanently retains the initial clean audio-visual chunk; once the sliding window advances beyond its span, its RoPE\cite{su2021roformer} positions are re-rotated in one shot directly from stored unrotated keys by the temporal offset \(\Delta t\) (leaving values untouched), with basis reset on segment switches to prevent low-precision rotation drift. \textbf{Segment 2 (Sliding History)} maintains the most recent clean audio-visual chunks with FIFO eviction of the oldest non-sink chunks, carrying both sink and sliding history seamlessly across segment transitions.

\begin{figure}[t]
\centering
\includegraphics[width=\linewidth,height=0.55\textheight,keepaspectratio]{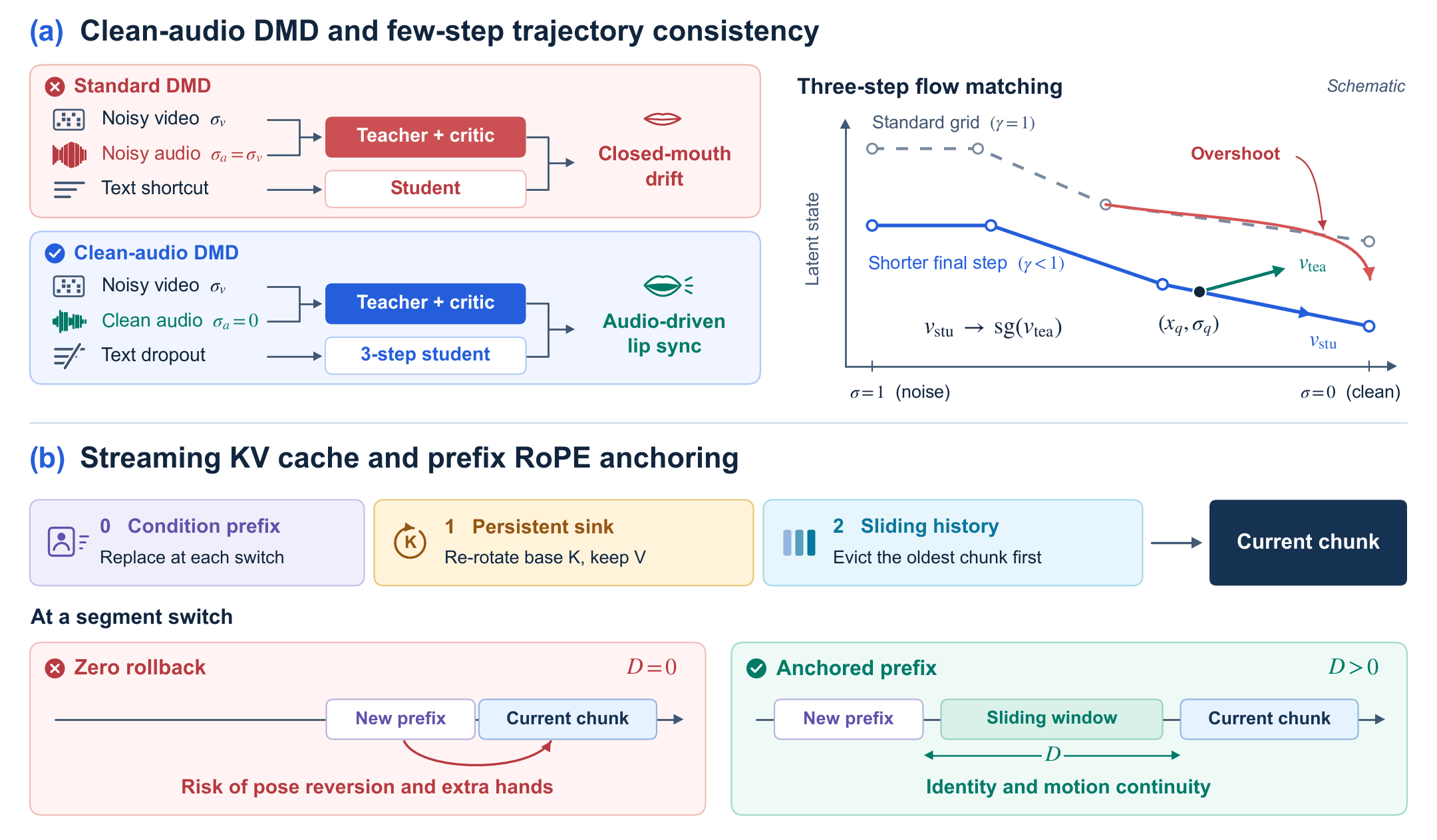}
\caption[a Clean-audio DMD distillation and 3-step final-step-compres]{(a) Clean-audio DMD distillation and 3-step final-step-compressed trajectory consistency; (b) 3-segment streaming KV-cache layout with one-shot unrotated-key sink re-rotation and segment-switch prefix RoPE rollback comparison.}\label{fig:4_5}
\end{figure}

On top of this layout, multi-segment switching applies \textbf{prefix RoPE rollback anchoring}: along the unified global timeline, the internal relative spacing between the refreshed text and reference portrait is preserved while the entire new prefix is shifted backward by the rollback distance \(D\) introduced in Section~\ref{sec:4_1_2} prior to the logical window start. This sets the fixed prefix offset of Equation~\ref{eq:2} to \(D+D_s+1\). Increasing the temporal separation between the static reference portrait and the active chunk preserves long-term identity without overriding recent motion inertia, reducing pose pull-back and multi-hand artifacts (Figure~\ref{fig:4_5}).

\noindent \textbf{Two-tier DMD stabilization and closed-loop online adaptive control:} To resolve non-vanishing normalized reverse-KL gradients and critic lag, we use a two-tier stabilization framework:

\begin{itemize}
\item \textbf{Static structural stabilization (Tier 1):} Decoupled two time-scale update rule (TTUR)\cite{heusel2017ttur} annealing decays the student learning rate along a cosine curve while keeping the critic at a higher baseline and independent floor, improving the critic-to-student tracking ratio in low-noise regimes. Unbiased whole-tensor RMS gradient clipping scales extreme spikes uniformly to preserve per-pixel directions and facial proportions. Raised denominator floors and minimum noise cutoffs truncate low-noise singular amplification, initialized from the EMA peak with critic warmup and frozen reference-anchor regularization.
\item \textbf{Online closed-loop adaptive control (Tier 2):} A lightweight three-signal controller combines a critic-lag gate (slowing the student and boosting the critic when low-noise critic error rises), a trajectory-efficiency brake (detecting basin oscillation via net parameter displacement over path length), and denominator-decay compensation (smoothly scaling down the student learning rate as the normalization denominator shrinks).
\end{itemize}

Relative to the four-step baseline in Section~\ref{sec:4_2_3}, the three-step BF16 model improves long-stream lip synchronization, speech responsiveness under action-only prompts, and multi-segment temporal stability while maintaining comparable perceptual quality.

\Needspace{6\baselineskip}
\FloatBarrier
\begin{figure}[t]
\centering
\includegraphics[width=\linewidth,height=0.55\textheight,keepaspectratio]{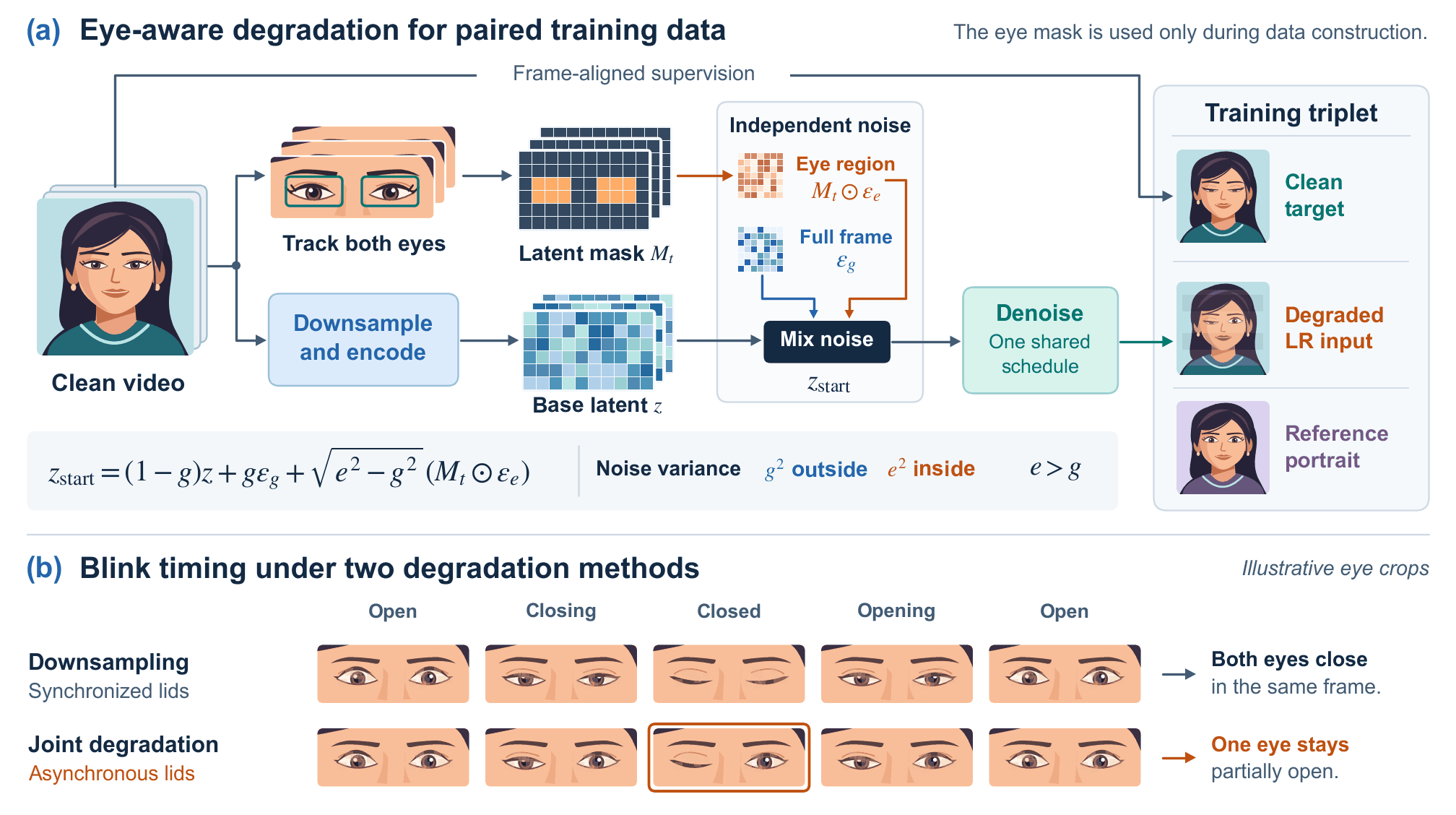}
\caption[The same clean video provides the supervision target, time-v]{The same clean video provides the supervision target, time-varying eye mask, and degraded low-resolution input. The eye mask is used solely during training-pair construction.}\label{fig:5_1}
\end{figure}

\section{Joi C1-Avatar: Efficient Inference \& Joi C1-Refiner}\label{sec:chap5}
\subsection{Joi C1-Refiner: Semantic Super-Resolution for Digital Human Videos}\label{sec:06_semantic_refiner_480p_to_1080p}

In real-time digital human video pipelines, low-resolution generated videos frequently exhibit two characteristic types of degradation during transient motions such as blinking: fine textures along eyelashes, eyelids, and facial skin become blurred, and the left and right eyes can lose synchronization or collapse into unnatural half-closed shapes. Single-frame sharpening enhances edges at the risk of amplifying structural errors, whereas conventional causal one-step models---unable to observe future frames---often face an inherent trade-off between correcting eyelid semantics and preserving facial sharpness. Restoring these frames reliably requires both high-frequency texture reconstruction and bidirectional temporal reasoning to determine the true state of the eyes from surrounding motion.

To address this, we introduce \textbf{Joi C1-Refiner}, a \textbf{short-window one-step bidirectional semantic super-resolution} model built upon a video diffusion transformer backbone\cite{peebles2023dit,wan2025wan}. Conditioned on the low-resolution video stream and an optional high-resolution reference portrait, the model applies bidirectional self-attention over a bounded temporal window to aggregate both past and future motion context. Combined with cross-window reusable identity conditioning and a lightweight stateful streaming decoder\cite{zhuang2026flashvsr}, it performs high-definition texture reconstruction and local semantic refinement in a single step, supporting continuous, low-latency, constant-memory video streaming.

\subsubsection{Decoupled Global and Eye-Region Degradation Data Construction}\label{sec:5_1_1}

Naive downsampling or standard video compression degrades high-frequency details while largely preserving the original synchronization between the left and right eyelids. Models trained exclusively on such pairs tend to copy the eyelid state from the low-resolution input rather than correcting semantic errors produced by upstream video generators. To overcome this, we construct paired training data through a \textbf{decoupled global and eye-region joint degradation} pipeline that faithfully reproduces semantic eye artifacts while remaining strictly frame-aligned with the clean supervision video.

Specifically, we track the left and right eyes of the target subject across each clean source video, interpolate brief detection dropouts, filter out ambiguous or unstable tracks, and project the eye trajectories into latent space to obtain a time-varying binary mask \(M\). The downsampled source clip is encoded into a base latent representation \(z\). For each clip, we sample a global noise level \(g\) and a strictly higher eye-region noise level \(e\) (\(e > g\)), and draw two independent standard Gaussian noise tensors \(\epsilon_g\) and \(\epsilon_e\) to form the initial noisy state:

\[
z_{\mathrm{start}} = (1 - g)\,z + g\,\epsilon_g + \sqrt{e^2 - g^2}\,(M \odot \epsilon_e)
\]

Because \(\epsilon_g\) and \(\epsilon_e\) are independent, the noise variance outside the eye mask is exactly \(g^2\), while the variance inside the eye region is exactly \(e^2\). The extra noise alters only the eye initialization while the full frame follows a shared denoising schedule to synthesize the degraded low-resolution input, which is then paired with the time-aligned clean target video and reference portrait. The eye mask is used solely during offline data construction and is never required at inference time. By jointly exposing the model to global blur and realistic eyelid/blink errors, this construction forces the super-resolution model to infer and repair facial structure from temporal context and identity priors rather than copying degraded input contours (Figure~\ref{fig:5_1}).

\subsubsection{Joint Training for Blinking Fidelity and Sharpness}\label{sec:5_1_2}

\textbf{Validate the teacher before distilling the student.} Training a one-step student directly with pixel-level adversarial losses (GANs) can increase single-frame sharpness, but tends to introduce high-frequency temporal flicker and fails to reliably fix asynchronous blinking. We therefore omit adversarial discriminators altogether and follow the three-stage progression---\textbf{multi-step teacher validation $\rightarrow$ bidirectional student flow-matching warmup $\rightarrow$ one-step distribution matching distillation (DMD)}\cite{zhuang2026flashvsr,yao2026flashvsrplus}. We first train a high-capacity multi-step teacher conditioned on low-resolution video and reference portraits and verify that it stably restores both textures and natural blinking; in parallel, we warm up a compact bidirectional student via flow matching\cite{lipman2023flow}. Once validated, we freeze the teacher and introduce an auxiliary denoiser sharing the teacher backbone to track the evolving student distribution via distribution matching distillation\cite{yin2024dmd,yin2024dmd2}. Given the student's one-step clean latent prediction \(\hat{z}\), we re-noise it to \(x_\sigma = (1 - \sigma)\hat{z} + \sigma\epsilon\) and feed \(x_\sigma\), the low-resolution condition \(c_{\mathrm{lq}}\), and the identity condition \(c_{\mathrm{id}}\) into both the frozen teacher \(\mu_{\mathrm{real}}\) and auxiliary denoiser \(\mu_{\mathrm{fake}}\), updating the student along the normalized distribution discrepancy:

\[
\nabla_{\hat{z}}\,\mathcal{L}_{\mathrm{DMD}} = \frac{\mu_{\mathrm{fake}}(x_\sigma, \sigma, c_{\mathrm{lq}}, c_{\mathrm{id}}) - \mu_{\mathrm{real}}(x_\sigma, \sigma, c_{\mathrm{lq}}, c_{\mathrm{id}})}{s}, \qquad s = \operatorname{sg}\!\left(\operatorname{mean}\!\left|\hat{z} - \mu_{\mathrm{real}}\right|\right)
\]

where \(\operatorname{sg}(\cdot)\) denotes the stop-gradient operator.

\textbf{Bimodal stratified noise sampling.} Uniformly sampling the re-noising level \(\sigma\) corrects ordinary blur but often preserves erroneous eyelid shapes. At low noise levels, fine local texture discrepancies such as eyelashes, hair strands, and skin micro-structure stand out clearly between the teacher and student; at high noise levels, erroneous eye shapes in the student output are heavily attenuated, compelling the distribution comparison to rely on surrounding temporal motion to reconstruct whether the eyes are closing or reopening. We therefore concentrate sampling probability into a low-noise band and a high-noise band:

\[
p(\sigma) = \lambda_{\mathrm{low}}\, p_{\mathrm{low}}(\sigma) + (1 - \lambda_{\mathrm{low}})\, p_{\mathrm{high}}(\sigma)
\]

where \(\lambda_{\mathrm{low}}\) is the probability of sampling from the low-noise band, controlling the balance between texture refinement and semantic correction. This sampling distribution shapes only where the distributions are compared during distillation and adds zero inference steps, enabling both high sharpness and reliable blink restoration in a single-step student.

\textbf{Self-generated prefix conditioning and cross-window seam alignment.} Compared with causal one-step models, short-window bidirectional attention allows the student to view both the onset and recovery of a blink, breaking the sharpness-versus-semantics trade-off. To eliminate the distribution mismatch between full-clip training and sliding-window streaming inference, we simulate inference rollouts during training: the student first generates preceding history latents, whose trailing latents are detached, assigned a zero-noise timestep, and fed as a clean prefix into the next window (with mild prefix perturbation to strengthen long-horizon drift resistance), across varied window lengths and initial-window transitions. Across latent space and decoded pixel space (backpropagating directly through the lightweight streaming decoder), we jointly apply optical-flow-compensated temporal boundary consistency\cite{huang2022rife}, cross-window low-frequency color continuity, latent boundary smoothing, and perceptual\cite{zhang2018lpips} plus dual-target face identity supervision\cite{kim2022adaface} (anchored to both ground truth and the reference portrait). All seam constraints operate strictly during training at zero inference cost and eliminate both window-boundary flicker and train-test decoder mismatch.

\subsubsection{Continuous Streaming Inference with a Bidirectional Model}\label{sec:5_1_3}

\textbf{Dedicated roles for identity conditioning and cross-window history.} At session initialization, facial identity features\cite{deng2019arcface} and deep appearance representations are extracted once from a single high-resolution reference portrait, projected into compact identity tokens, fused into cross-attention context, and cached across all layers---incurring zero per-window re-encoding overhead. Conditional dropout during training ensures graceful fallback when no reference portrait is provided or under severe occlusion. Incoming low-resolution frames are encoded incrementally per latent step by a stateful causal projection module, reusing previously projected features over overlapping regions. Bidirectional self-attention operates strictly within the current bounded window, avoiding unbounded long-horizon attention caches.

\textbf{Dual-state latent sliding window and cosine blending.} Each streaming window maintains two compact cross-window states: the most recent \(K\) committed clean latents serve as a read-only prefix (paired with a zero-noise timestep alongside the noisy target latents, and pruned after the final self-attention layer) to preserve continuous motion history; in addition, the window looks ahead and predicts \(B\) extra latents beyond the current commit span, holding them un-decoded. Once subsequent low-resolution frames arrive, the next window re-predicts these \(B\) overlapping positions, and we apply cosine-weighted blending in latent space prior to decoding:

\[
\bar{z}_j = (1 - w_j)\,\hat{z}_j^{\mathrm{prev}} + w_j\,\hat{z}_j^{\mathrm{curr}}, \qquad w_j = \frac{1}{2}\left(1 - \cos\frac{\pi j}{B + 1}\right), \quad 1 \le j \le B
\]

\begin{figure}[t]
\centering
\includegraphics[width=\linewidth,height=0.55\textheight,keepaspectratio]{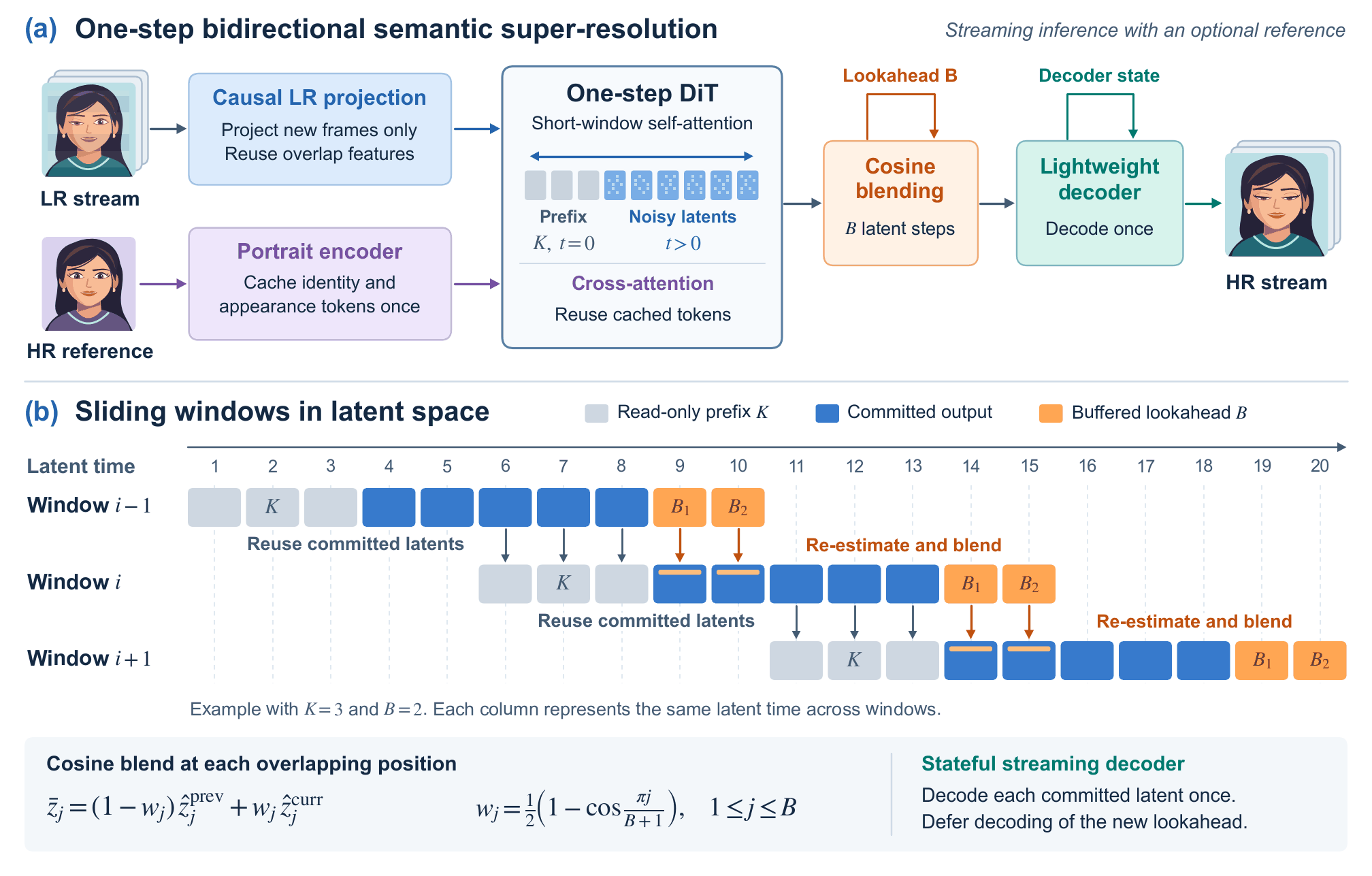}
\caption[Overall architecture and steady-state sliding-window streami]{Overall architecture and steady-state sliding-window streaming of the one-step bidirectional semantic super-resolution model. (a) Identity tokens are encoded once and reused across windows while LQ frames are projected incrementally. (b) Gray prefix latents are read-only and never re-decoded; orange overlapping latents are re-predicted, cosine-blended, and decoded exactly once.}\label{fig:5_2}
\end{figure}

The blended latents, together with the newly committed span of the current window, are passed once to the stateful lightweight streaming decoder, while expired buffers are released immediately and the final window flushes remaining latents with padding trimmed. This design requires only minimal lookahead buffering to gain bidirectional future context, maintains strictly constant memory and compute over arbitrary video lengths, and exposes \((K, B)\) as a flexible trade-off knob between throughput and cross-window smoothness (Figure~\ref{fig:5_2}).

\textbf{Real-time deployment optimizations.} At the execution level, we optimize the full super-resolution pipeline for low-latency deployment: short-horizon 3D convolutions in the causal low-resolution projector are reformulated into batched 2D convolutions to reduce frontend latency; within the bidirectional backbone, a layer-wise mixed-precision strategy applies FP8 linear projections and fast low-precision bidirectional attention\cite{shah2024flashattention3} to intermediate layers while retaining high-precision execution on numerically sensitive boundary layers to preserve visual fidelity; fused kernels consolidate normalization, dual-timestep modulation, rotary embeddings, and dynamic quantization; and static CUDA Graph capture is reused across low-resolution projection, bidirectional DiT execution, and stateful streaming decoding to eliminate host scheduling overhead and sustain real-time throughput.

\begin{figure}[t]
\centering
\includegraphics[width=\linewidth,height=0.55\textheight,keepaspectratio]{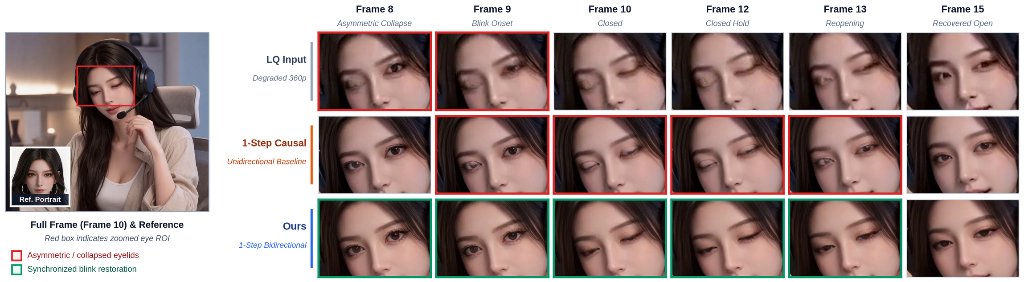}
\caption[Qualitative blink restoration comparison for Joi C1-Refiner.]{Qualitative comparison on a representative blinking sequence (Frames~8--15), zoomed to the eye ROI shown on the full frame (Frame~10) alongside the reference portrait. Compared with the degraded 360p input (\emph{LQ Input}) and a unidirectional baseline (\emph{1-Step Causal}), Joi C1-Refiner (\emph{Ours, 1-Step Bidirectional}) leverages both past and future frames within a short window to repair asymmetric/collapsed eyelids (red boxes) into synchronized blinks (green boxes) while reconstructing crisp eyelash and skin detail and preserving facial identity.}\label{fig:5_2_qual}
\end{figure}

\textbf{Qualitative comparison.} Figure~\ref{fig:5_2_qual} compares Joi C1-Refiner against the degraded 360p input and a one-step causal (unidirectional) baseline on a representative blink sequence (Frames~8--15). Unable to observe future recovery frames, the causal baseline retains asymmetric or half-closed eyelids through blink onset and reopening (red boxes), whereas Joi C1-Refiner uses short-window bidirectional context and the reference portrait to restore synchronized blinking, sharp eyelashes, and consistent identity (green boxes).

\subsection{Folded W4A8 QAT-STE and Mouth-Aware Layer Pruning}\label{sec:06_quantization_and_pruning}

\subsubsection{Failure Modes of Low-Bit Quantization and Layer Pruning}\label{sec:5_2_1}

Compressing the 3-step distilled backbone further via W4A8 weight--activation quantization, FP8 KV caching, and depth pruning for real-time throughput encounters three major barriers:

\noindent \textbf{Residual-compensated quantization incurs non-trivial inference overhead:} Methods such as SVDQuant\cite{li2025svdquant} freeze 4-bit base weights and attach per-layer high-precision (FP16/BF16) low-rank residual branches to absorb quantization error, adding hundreds of extra matrix multiplications, residual additions, and memory overhead at inference time.

\noindent \textbf{Direct quantization causes cold-start oscillation, feature mismatch, and long-stream lip degradation:} Dropping directly into a discrete W4A8 grid disrupts the distilled denoising trajectory. Quantizing only the DiT\cite{peebles2023dit} backbone while freezing audio-visual I/O projections---or allowing overly aggressive adaptive layer normalization (AdaLN) updates---leads to closed mouths at lower resolutions, spurious mouth opening during silence, and long-horizon quality drift.

\noindent \textbf{Full-frame error pruning damages audio-critical layers:} Audio feature ingestion and lip-motion control in audio-visual DiTs concentrate heavily in a small subset of intermediate layers. Ranking layers solely by full-frame latent relative \(L_2\) error can remove audio-critical layers and degrade lip synchronization.

\subsubsection{Folded QAT-STE and Mouth-Aware Pruning}\label{sec:5_2_2}

To avoid auxiliary high-precision residual branches while preserving lip responsiveness after compression, we introduce three coordinated optimizations:

\noindent \textbf{Folded QAT-STE quantization architecture:} Linear layers in the DiT adopt orthogonal-rotation\cite{ashkboos2024quarot} group-scaled W4 weight fake-quantization paired with per-token INT8 activation fake-quantization. Unlike SVDQuant\cite{li2025svdquant}, which freezes W4 weights and retains an extra high-precision residual bypass \((x A^\top) B^\top\) at inference, we apply the Straight-Through Estimator (STE, \(\tilde{w} = w + \operatorname{sg}(Q_{\mathrm{w4}}(w) - w)\))\cite{bengio2013ste} during training so forward passes evaluate exact discrete weights while gradients pass straight through the 4-bit grid to adapt backbone weights into quantization-friendly basins. At export, LoRA\cite{hu2022lora} updates and channel scales are merged into standard packed W4A8 linear weights, so deployment requires no auxiliary high-precision residual branch.

\noindent \textbf{Progressive audio-visual long-stream QAT recipe:}

\begin{itemize}
\item \textbf{Three-stage progressive quantization warmup:} Transitions smoothly from INT8 activation-only quantization to W8A8 and finally to full W4A8, reducing cold-start oscillation.
\item \textbf{Two-stage distillation handoff with teacher anchoring:} Stabilizes quantized representations via velocity regression plus boundary-chunk KV feature distillation, followed by critic warmup, clean-audio DMD, and continuous frozen BF16 teacher anchoring to prevent drift.
\item \textbf{Unfrozen A/V I/O projections and long-stream robustness:} Unfreezes high-precision audio-input, video-input, and video-output projections to realign with the low-bit backbone; enables per-head scaled FP8 KV caching (skipping initial reference-portrait prefill to preserve identity sharpness); injects controlled historical KV perturbation noise during QAT to harden long-horizon stability; and combines multi-resolution (288p/360p) rollouts with constrained AdaLN learning-rate multipliers to retain low-resolution lip sensitivity without false mouth opening during silence.
\end{itemize}

\noindent \textbf{Mouth- and audio-aware four-stage layer pruning:} Within the candidate middle region bounded by locked early feature-stem layers and late texture/audio output layers (subject to a maximum consecutive-pruning cap), we execute a four-stage pruning pipeline (per-layer residual probing $\rightarrow$ end-to-end leave-one-out ranking $\rightarrow$ constrained greedy pruning with knee diagnostics $\rightarrow$ multi-resolution W4 + per-head FP8 KV joint evaluation):

\begin{itemize}
\item \textbf{Composite mouth-audio sensitivity objective:} Running each probe clip with real speech versus zero silence automatically derives a mouth-ROI spatial weight mask from output latent differences, guiding layer selection via a weighted composite of full-frame relative \(L_2\) error and mouth-ROI error:
\end{itemize}

\[
\mathcal{E}_{\mathrm{comp}} = \mathcal{E}_{\mathrm{rel\text{-}L_2}} + \alpha \cdot \mathcal{E}_{\mathrm{mouth\text{-}ROI}}
\]

\begin{itemize}
\item \textbf{Hard protection of audio-critical layers and removal of step-0 layer skipping:} Top composite-sensitivity audio-critical layers are excluded from permanent pruning, and step-0 layer skipping is disabled so every surviving layer participates in audio ingestion from the very first denoising step.
\end{itemize}

\begin{figure}[t]
\centering
\includegraphics[width=\linewidth,height=0.55\textheight,keepaspectratio]{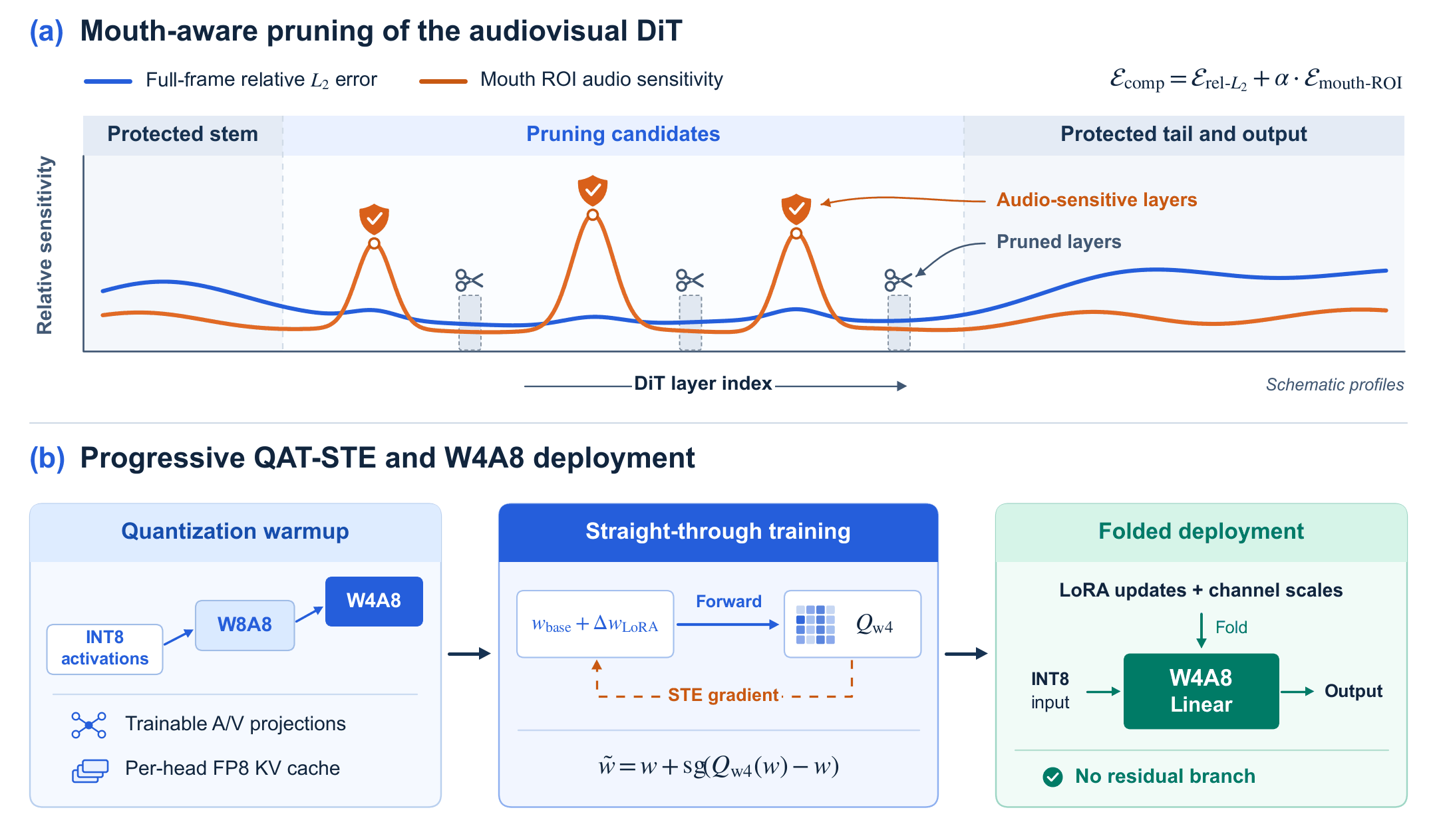}
\caption[a Mouth- and audio-aware sensitivity profile across the 50-l]{(a) Mouth- and audio-aware sensitivity profile across the 50-layer A/V DiT highlighting protected audio-critical layers and candidate pruning regions; (b) three-stage progressive QAT warmup, STE gradient pass-through training, and folded W4A8 deployment.}\label{fig:5_3}
\end{figure}

This compression pipeline (Figure~\ref{fig:5_3}) reduces the original 50-layer BF16 backbone to 44-layer or 36-layer W4A8 models with per-head-scaled FP8 KV caches. It lowers latency and memory use while mitigating the action-only mouth closure and long-stream lip degradation observed with direct quantization and pruning, providing low-latency video input for Joi C1-Refiner.

\noindent \textbf{Joi C1-Avatar-turbo: consumer-GPU deployment via step-wise layer skipping and residual reuse.} Distinct from the standard H800 configuration above (which disables step-0 layer skipping), for real-time deployment on a single consumer-grade GPU (e.g., an RTX 4090 at 540p, 25 FPS), we further apply \textbf{inference-time step-wise layer skipping and cross-step residual reuse} across the few-step denoising trajectory on top of the permanently pruned \(L\)-layer backbone. Specifically, the initial denoising step skips \(k_0\) low-sensitivity layers (\textasciitilde{}14\% of the backbone) pre-selected via offline single-layer sensitivity probing (cosine similarity and relative RMS of initial-step video predictions); the intermediate step performs online calibration on the first warmup chunk prior to CUDA Graph capture---protecting \(b\) boundary layers at each end as well as first-step skipped layers---to select the \(k_1\) layers (\textasciitilde{}73\% of the backbone) with the smallest cross-step residual discrepancy \(\operatorname{RMS}(\Delta h^{(1)}_i - \Delta h^{(0)}_i)\), merging contiguous skipped blocks into spans whose net first-step residuals (\(\Delta h^{(0)}_{\mathrm{span}} = h_{\mathrm{out}} - h_{\mathrm{in}}\)) are cached and added directly back to the hidden state; and the final step executes at full depth to preserve facial detail and lip-sync fidelity, paired with sparse clean-KV refreshes every \(C\) chunks (reusing final-step KV writes on intermediate chunks). Without modifying model weights, this strategy cuts per-chunk denoising computation by \textasciitilde{}29\% (while amortizing clean-KV refresh overhead), sustaining real-time streaming generation on a single consumer-grade GPU.

\Needspace{6\baselineskip}
\section{Joi C1-Interaction: Real-Time Full-Duplex Dialogue}\label{sec:chap6}
\subsection{Problem Formulation and Three-Branch Architecture}\label{sec:07_three_branch_architecture}

Unlike a voice-only assistant that disappears into silence while listening, a real-time digital human remains continuously visible on screen. In full-duplex audiovisual interaction, new user audio arrives even while the avatar is speaking and gesturing, and every conversational turn must coordinate two tightly coupled outputs: \textbf{what the avatar says} (driving audio for real-time speech and lip-sync) and \textbf{how the avatar visibly behaves} (facial expressions, nods, gestures, and posture transitions---including nonverbal reactions while listening without speaking). Treating overlapping speech as a simple voice-activity trigger is therefore doubly inadequate: a brief acknowledgment ("mm-hm") and an explicit redirection ("Wait, give me a shorter example") require opposite decisions for both audio playback and avatar motion.

Within \textbf{Joi C1}, \textbf{Joi C1-Interaction} serves as the real-time conversational and behavioral brain that drives \textbf{Joi C1-Avatar} (Sections~\ref{sec:chap4}--\ref{sec:chap5}). Designing a unified model for this role introduces two fundamental tensions:

\begin{enumerate}
\item \textbf{Temporal rate mismatch.} Incoming user audio streams continuously at a fixed frame rate (\textasciitilde{}80 ms per tick, or 12.5 Hz), whereas turn-taking arbitration, spoken text, and visual action descriptions are bursty and must be emitted early enough to feed streaming TTS and chunk-based causal video generation.
\item \textbf{Objective divergence under shared context.} Continuous state tracking, semantic floor arbitration, and open-ended verbal/nonverbal generation all condition on the same acoustic and dialogue history, yet forcing them through a single monolithic head creates interference between dense listening frames and sparse semantic or behavioral outputs.
\end{enumerate}

\begin{figure}[t]
\centering
\includegraphics[width=\linewidth,height=0.55\textheight,keepaspectratio]{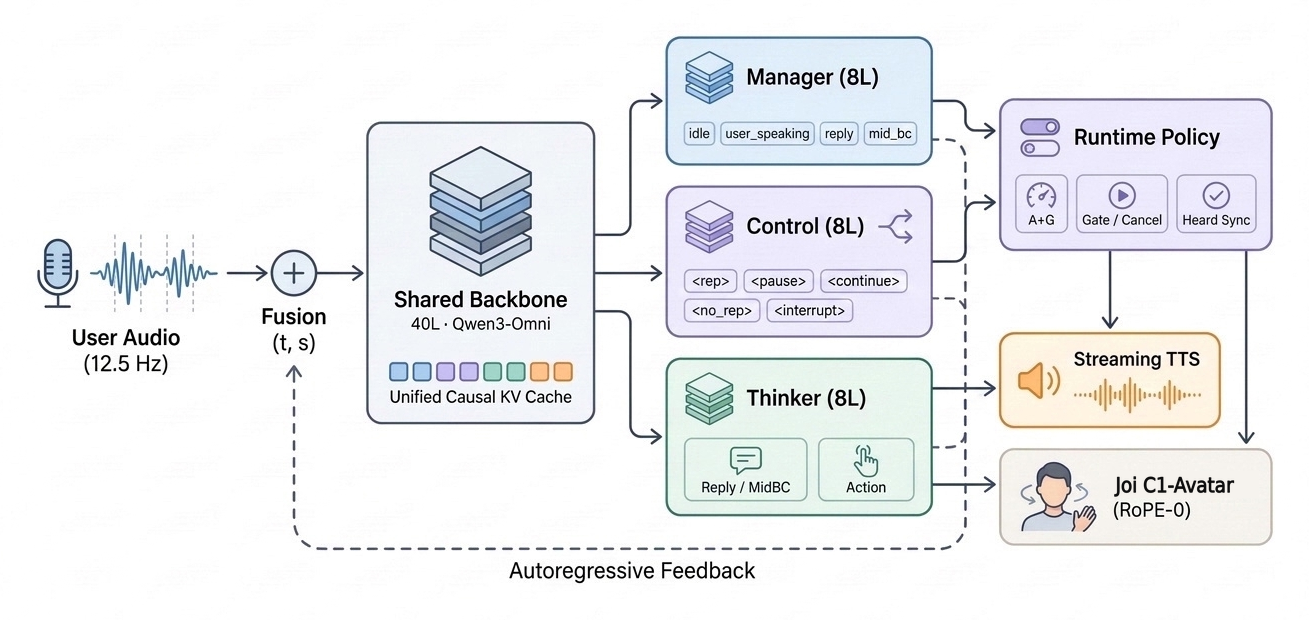}
\caption[Overall architecture of Joi C1-Interaction. Continuous textasci]{Overall architecture of Joi C1-Interaction. Continuous \textasciitilde{}80 ms user audio frames and autoregressive feedback tokens enter a 40-layer shared backbone, which fans out to three 8-layer specialized branches---Manager, Control, and Thinker---coupled through a single causal sequence to drive both Streaming TTS and Joi C1-Avatar.}\label{fig:10a}
\end{figure}

\textbf{Hierarchical parameter separation with autoregressive coupling.} Building on the hierarchical parameter separation principle established in our earlier work \textbf{Lychee-FD} \cite{lychee_fd_2026}, \textbf{Joi C1-Interaction} is instantiated on a \textbf{Qwen3-Omni} multimodal backbone \cite{xu_2025_qwen3_omni} and extends it with dedicated semantic floor control for open-mic robustness against talking-to-others (side talk) and background speech, as well as dual-track action output for avatar driving. The model retains a \textbf{40-layer shared backbone} that encodes continuous user audio and dialogue history into a unified causal KV cache, followed by \textbf{three specialized 8-layer branches} (Figure~\ref{fig:10a}, Table~\ref{tab:6_1}):

\begin{table}[t]
\centering
\small
\caption{Functional decomposition of the three specialized 8-layer branches atop the 40-layer shared Qwen3-Omni backbone and their coupled roles in driving Joi C1-Avatar.}\label{tab:6_1}
\begin{tabularx}{\linewidth}{lc>{\raggedright\arraybackslash}X>{\raggedright\arraybackslash}X>{\raggedright\arraybackslash}X}
\toprule
Branch & Depth & Trigger / Cadence & Output Space & Role in Full-Duplex Avatar System \\
\midrule
\textbf{Manager} & 8 layers & Every audio step (\textbf{A}, \textasciitilde{}80 ms) & \texttt{\{idle, user\_speaking, pause, reply, mid\_bc\}} & Continuous frame-level state tracking (speaking, pausing, vs. attentive listening) \\
\textbf{Control} & 8 layers & On-demand (turn boundary / overlap) & Pre-reply: \texttt{\{<rep>, <pause>, <no\_rep>\}} (or \texttt{<continue>} for segment resumption)\newline Mid-reply: \texttt{\{<continue>, <interrupt>\}} & Semantic floor arbitration via ASR-CoT or Shortcut (Section~\ref{sec:07_semantic_control}); guards audio \& video against false stops \\
\textbf{Thinker} & 8 layers & Released by Control or listening events & Spoken reply text, \texttt{MidBC}, visual action descriptions & Generates verbal replies ($\rightarrow$ TTS driving audio \(\mathbf{a}_i\)) and nonverbal actions ($\rightarrow$ Joi C1-Avatar RoPE-0 prompts \(\mathbf{c}^{(k)}\)) \\
\bottomrule
\end{tabularx}
\end{table}

\begin{itemize}
\item \textbf{Manager} operates at the incoming audio frame rate and tracks the coarse-grained interaction state (\texttt{idle}, \texttt{user\_speaking}, \texttt{pause}, \texttt{reply}, \texttt{mid\_bc}), distinguishing silent intervals, active user turns, held mid-turn pauses, spoken replies, and assistant backchannels. It acts as a continuous perceptual monitor that flags candidate turn boundaries and overlapping speech events, anchoring the avatar's high-level conversational mode.
\item \textbf{Control} serves as the semantic floor arbiter. Triggered by Manager transitions or overlapping speech, it decides whether to speak, wait, remain silent, or continue a multi-segment turn (such as ongoing narration or interpretation) before a reply, and whether to continue or yield during an active reply---protecting both speech playback and ongoing avatar motion from spurious interruptions.
\item \textbf{Thinker} generates open-ended multimodal interaction content: spoken reply text, brief assistant mid-turn backchannels (\textbf{MidBC}), and \textbf{visual action descriptions}. Crucially, Thinker can generate action descriptions during listening or waiting intervals without initiating speech, allowing the avatar to react naturally (e.g., nodding, leaning in, smiling) while the user holds the floor.
\end{itemize}

Rather than cascading three disconnected modules with lossy handoffs, the branches remain coupled through a single autoregressive sequence. At each step, the latest Manager state and the tokens emitted by Control and Thinker are embedded back into subsequent inputs to the shared backbone. Each branch can therefore specialize its deeper layers while conditioning directly on the exact dialogue state, floor decisions, and prior verbal or visual actions already committed by the other branches.

\textbf{Decoupled speech synthesis and dual-track avatar driving.} Thinker outputs text and action descriptions while delegating waveform rendering to an external streaming text-to-speech (TTS) module. Decoupling high-level interactive reasoning from acoustic waveform generation preserves the pretrained backbone's language intelligence and action-instruction fidelity, avoids diluting semantic capacity with dense acoustic tokens, and allows independent iteration on voice timbre and streaming TTS latency. The resulting \textbf{dual-track stream} directly feeds \textbf{Joi C1-Avatar} (Section~\ref{sec:05_model_architecture}): spoken text becomes chunk-aligned driving audio \(\mathbf{a}_i\) for lip-sync and expressive rendering, while visual action descriptions become incremental control prompts \(\mathbf{c}^{(k)}\) that re-anchor new causal video segments at RoPE-0.

\subsection{Event-Driven Multi-Rate Decoding}\label{sec:07_multirate_decoding}

A central systems challenge in real-time interactive avatars is reconciling \textbf{low-latency audiovisual onset} with \textbf{high-concurrency continuous listening}. Downstream \textbf{Joi C1-Avatar} generates video in causal chunks (\textasciitilde{}417--708 ms per chunk) conditioned on chunk-aligned driving audio \(\mathbf{a}_i\) and incremental action prompts \(\mathbf{c}^{(k)}\). Under a naive single-rate schedule locked to the \textasciitilde{}80 ms audio tick (12.5 tokens/s), both Control arbitration and Thinker token generation stall the streaming TTS engine and delay the avatar's RoPE-0 prefix prefill, compounding end-to-end audiovisual latency. Conversely, executing a fixed multi-step expansion (e.g., \(K=4\) steps on every frame unconditionally) quadruples forward compute throughout prolonged user turns and silent listening intervals---where the avatar needs only continuous monitoring and occasional nonverbal cues---severely limiting serving concurrency.

\textbf{On-demand interleaving of Audio (A) and Generation (G) steps.} Joi C1-Interaction resolves this trade-off through \textbf{event-driven multi-rate decoding}, which dynamically interleaves two step types within the same causal transformer:

\begin{itemize}
\item \textbf{Audio step (A):} Consumes one \textasciitilde{}80 ms frame of incoming user audio, updates the shared multimodal context and Manager state, and advances any active generator by one token.
\item \textbf{Generation-only step (G):} Consumes no new audio and skips Manager state updates, providing an extra decoding position solely to accelerate active Control or Thinker generation without waiting for the next audio frame.
\end{itemize}

Let \(t \in \mathbb{Z}_{\ge 0}\) denote the discrete audio tick and \(s \in \{0, \dots, K-1\}\) denote the within-frame decoding slot (with \(K=4\) in our evaluated configuration, allowing 1 A step plus up to 3 G steps per frame). The scheduler transitions from step \((t, s)\) according to whether any text- or action-emitting branch is currently active:

\[
(t', s') = \begin{cases} (t,\ s + 1) & \text{if } \mathrm{Active}(\text{Control}, \text{Thinker}) \land s < K - 1 \quad \text{(G step)}, \\ (t + 1,\ 0) & \text{otherwise} \quad \text{(A step)}. \end{cases}
\]

\begin{figure}[t]
\centering
\includegraphics[width=\linewidth,height=0.55\textheight,keepaspectratio]{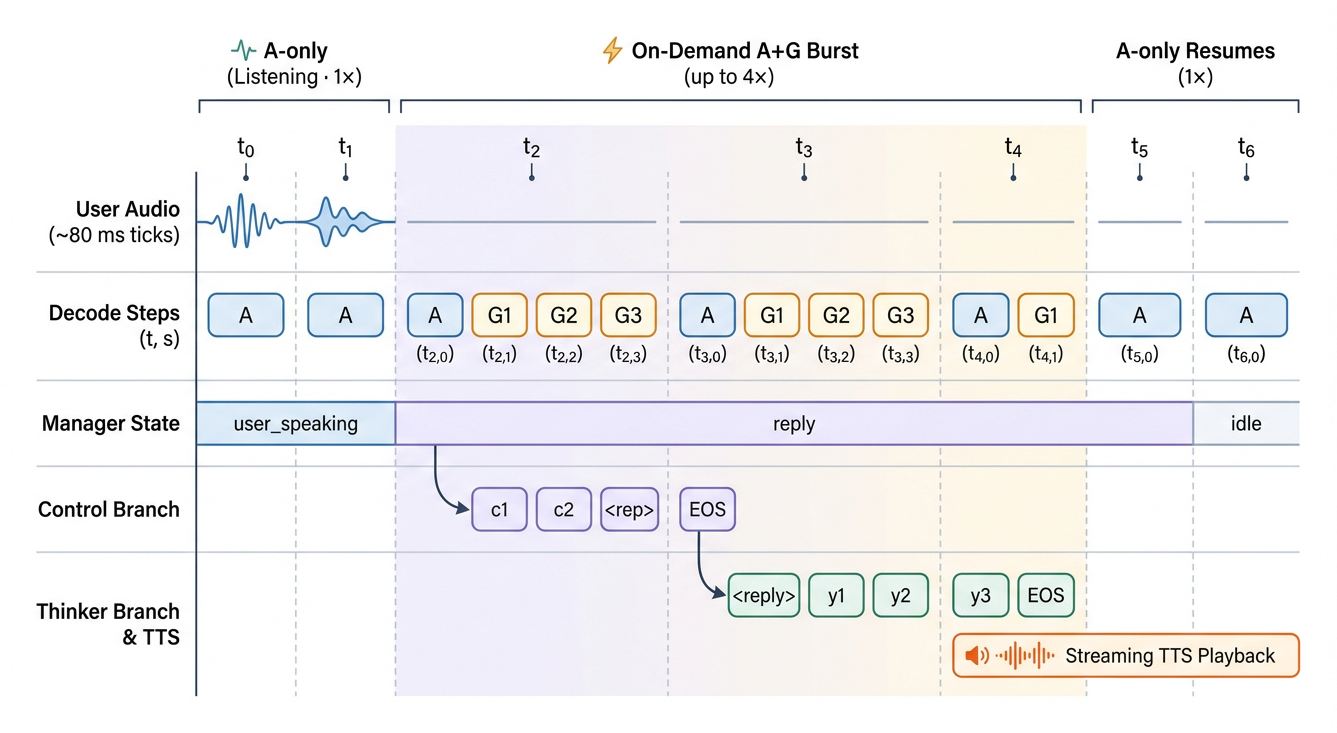}
\caption[Event-driven multi-rate decoding. Manager transitions from  ]{Event-driven multi-rate decoding. Manager transitions from \texttt{user\_speaking} to \texttt{reply} on an A step (\(t_2\)), activating Control. The scheduler inserts G steps on demand so Control completes its transcript and \texttt{<rep>} decision at EOS, releasing Thinker. Once Thinker emits EOS and no generator remains active, the schedule immediately returns to A-only execution while Streaming TTS Playback (and corresponding avatar rendering) continues. Columns represent logical decode positions rather than uniform wall-clock intervals.}\label{fig:10b}
\end{figure}

\begin{figure}[t]
\centering
\includegraphics[width=\linewidth,height=0.33\textheight,keepaspectratio]{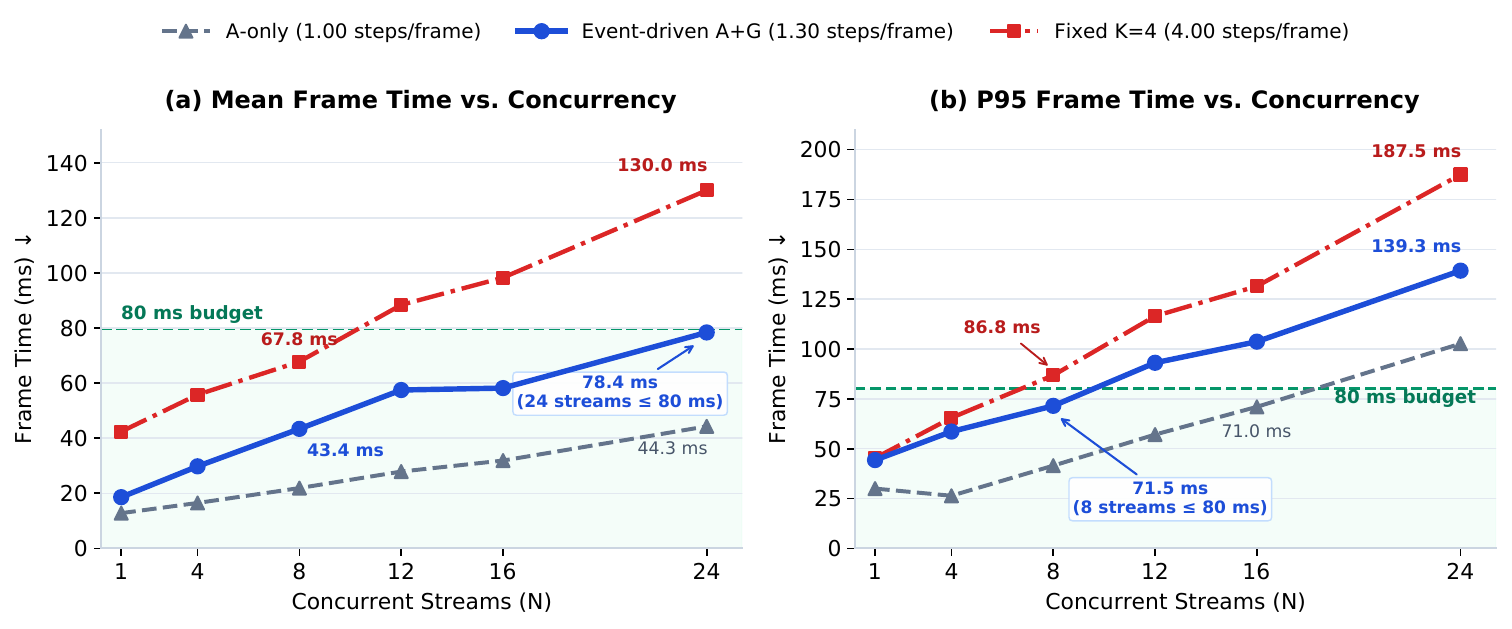}
\caption[Frame time scaling on a single NVIDIA H800  concurrent strea]{Frame time scaling on a single NVIDIA H800 (\texttt{N = 1-24} concurrent streams): (a) mean frame time and (b) P95 frame time relative to the 80 ms real-time tick budget. Event-driven A+G stays within the 80 ms mean budget up to 24 streams (\textbf{3$\times$} fixed \(K=4\)) and within P95 up to 8 streams (\textbf{2$\times$} fixed \(K=4\)).}\label{fig:10e}
\end{figure}

When neither Control nor Thinker is active---such as while the user is speaking or during idle listening---the scheduler executes \textbf{A-only} steps at 12.5 steps/s. The moment Manager triggers Control (or Control releases Thinker), the scheduler automatically shifts into \textbf{A+G} burst mode (Figure~\ref{fig:10b}), accelerating effective token throughput up to \textbf{4$\times$ (\textasciitilde{}50 tokens/s)}. This burst provides critical lookahead for the audiovisual pipeline: Control finishes arbitration quickly, and Thinker emits the opening reply prefix and any accompanying action description early enough for streaming TTS and Joi C1-Avatar's RoPE-0 prefix prefill (Section~\ref{sec:05_model_architecture}) to overlap smoothly. As soon as the active branches emit \texttt{EOS}, the schedule immediately collapses back to A-only operation, freeing compute even while synthesized speech and rendered avatar frames continue playing out. Empirically, replaying schedules from 200 Full-Duplex-Bench traces (37,870 frames; Figure~\ref{fig:10e} \& Table~\ref{tab:10a}, Section~\ref{sec:08_efficiency_and_ablation_studies}) shows that \textbf{89.7\%} of frames execute A-only, averaging \textbf{1.30 steps per stream per frame}---roughly \textbf{68\% fewer steps} than fixed \(K=4\). On a single NVIDIA H800, event-driven A+G sustains up to \textbf{24 tested streams} within the 80 ms mean frame budget (\textbf{8 streams} at P95), compared with \textbf{8} (\textbf{4} at P95) for fixed \(K=4\).

\textbf{Decoupling stream time from decoding progress.} Because the number of decoding steps per audio frame varies dynamically between \(1\) and \(K\), sequence position alone can no longer represent elapsed physical time. We therefore index every step with an explicit \texttt{(audio\_tick, within\_frame\_slot)} pair: an A step and all G steps inserted after it share the same \texttt{audio\_tick} while occupying distinct \texttt{within\_frame\_slot} indices. This dual-coordinate representation preserves an accurate sense of real-time pacing across accelerated generation bursts, ensuring that duration-sensitive turn-taking behaviors---such as distinguishing brief pauses from completed turns---remain invariant to how many G steps were executed.

\subsection{Unified Semantic Control: Long and Short CoT Modes}\label{sec:07_semantic_control}

Voice activity and acoustic energy alone cannot reliably govern full-duplex interaction, and the cost of acoustic misclassification is amplified in an embodied digital human. In a voice-only agent, a false stop is a transient audio hiccup; in a real-time avatar, a spurious \texttt{<interrupt>} triggered by a user's \texttt{"mm-hm"}, bystander chatter, or side-talk cascades into \textbf{audiovisual disruption}---flushing TTS playback, forcing an unnecessary \textbf{RoPE-0 segment transition} in Joi C1-Avatar (Section~\ref{sec:05_model_architecture}), and snapping the avatar abruptly out of an ongoing gesture or demonstration. Conversely, recognizing a mid-sentence user hesitation as \texttt{<pause>} rather than a completed turn prevents awkward barge-in while allowing the avatar to maintain natural attentive listening cues instead of freezing.

Resolving these recurring ambiguities---(i) mid-thought pauses versus turn completion, (ii) overlapping user backchannels versus genuine interruptions, and (iii) speech directed at the avatar versus side-talk or background speech---requires jointly integrating acoustic cues (speaker timbre, relative loudness, prosody) with causal lexical understanding of what the user has said so far.

\begin{figure}[t]
\centering
\includegraphics[width=\linewidth,height=0.55\textheight,keepaspectratio]{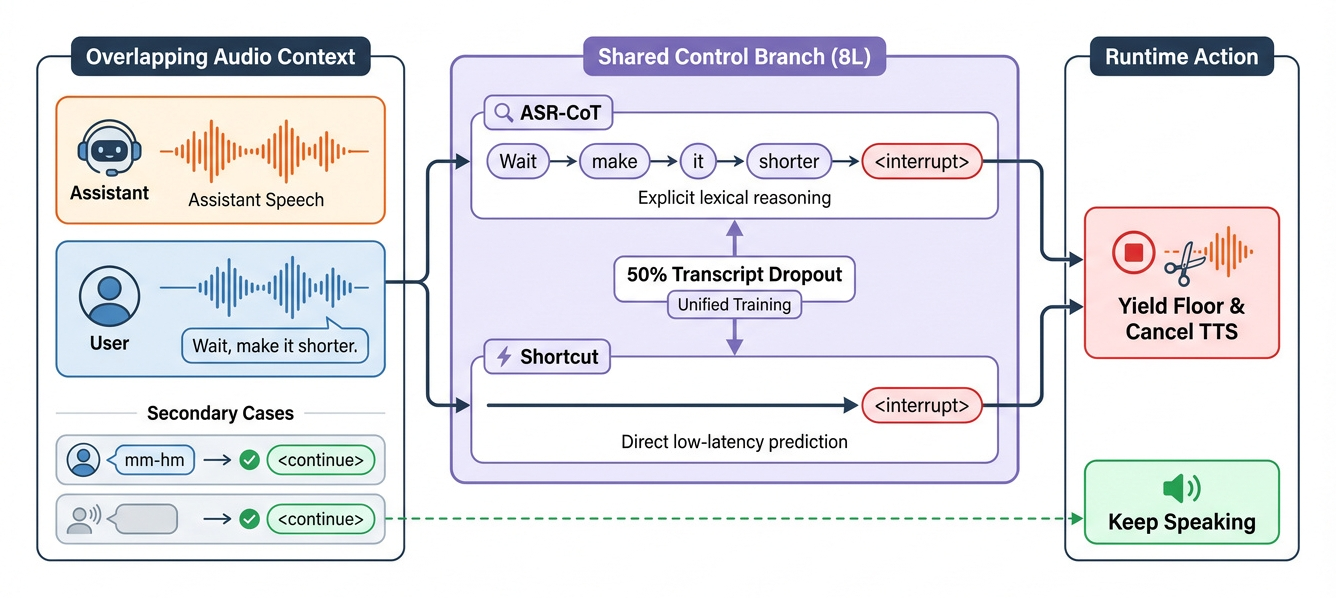}
\caption[Unified semantic Control. From the same overlapping audio an]{Unified semantic Control. From the same overlapping audio and dialogue context, ASR-CoT emits an explicit causal transcript before predicting the behavior label, whereas Shortcut predicts the label directly. Both modes share the same Control branch weights via 50\% transcript dropout.}\label{fig:10c}
\end{figure}

\textbf{Role of the Control branch: long versus short semantic reasoning.} Joi C1-Interaction delegates all floor arbitration to the dedicated Control branch, which supports both a \textbf{long (explicit) CoT mode} and a \textbf{short (direct) mode} within the same weights (Figure~\ref{fig:10c}):

\begin{itemize}
\item \textbf{ASR-CoT (long explicit reasoning):} Conditioned on the causal audio heard up to the current tick and prior dialogue context, Control first generates a concise causal transcript of the relevant user speech and then emits the turn-taking decision label---\texttt{\{<rep>, <pause>, <no\_rep>\}} before a reply (or \texttt{<continue>} when resuming multi-segment narration or interpretation), and \texttt{\{<continue>, <interrupt>\}} during an active reply. Spelling out the partial transcript provides an explicit lexical basis for syntactically subtle pauses and addressee disambiguation, as well as interpretable decision traces.
\item \textbf{Shortcut (short direct reasoning):} Given the identical audio and dialogue context, the same branch omits intermediate transcript tokens and predicts the decision label directly in a single step. Crucially, Shortcut skips \emph{explicit transcription}, not \emph{semantic interpretation}: trained jointly with ASR-CoT via Transcript Dropout, it retains ASR-grounded semantic representations internally while cutting decision latency.
\end{itemize}

\textbf{Multi-rate decoding (Section~\ref{sec:07_multirate_decoding})} and \textbf{semantic control modes} operate along orthogonal latency axes: multi-rate decoding governs \emph{how many decoding steps are available per audio frame}, whereas choosing between long ASR-CoT and short Shortcut governs \emph{how many steps a decision requires}.

\begin{sloppypar}
\textbf{Handling non-target speech without semantic confusion.} Directly addressing the open-mic side-talk and background-speech limitation identified in Lychee-FD \cite{lychee_fd_2026}, we distinguish two distinct non-target interference regimes. Background speakers present an acoustic confusion risk: transcribing a bystander's directive speech into the Control reasoning chain would risk triggering spurious semantic interruptions. Aligned with our data pipeline (Section~\ref{sec:04_duplex_dialogue_and_cot_data}), background speech is supervised with an empty target-user transcript paired with \texttt{<continue>}, encouraging Control to filter non-target speakers via acoustic timbre and loudness cues while relying on lexical semantics to arbitrate primary-user speech (distinguishing user backchannels and talking-to-others side talk from genuine interruptions).
\end{sloppypar}

\textbf{Unified training via transcript dropout and dynamic alignment.} To support both modes in one model, we train Control in two stages. Stage 1 supervises full ASR-CoT targets (\texttt{transcript + label}) to ground turn-taking decisions in explicit causal recognition. Stage 2 applies \textbf{50\% transcript dropout} on Control examples---retaining the decision label on every example and omitting the transcript half the time---so the same branch internalizes semantic reasoning into direct label prediction. Because ASR-CoT and Shortcut sequences differ in length, replies that depend on Control align the start of Thinker generation to the completion (\texttt{EOS}) of the respective decision rather than imposing a fixed delay across modes.

Empirically, our full Full-Duplex-Bench evaluation (\textbf{Table~\ref{tab:5}}, Section~\ref{sec:08_full_duplex_benchmarks}; latency breakdown in \textbf{Table~\ref{tab:10b}}, Section~\ref{sec:08_efficiency_and_ablation_studies}) \cite{lin_2025_fdb} shows that the two modes deliver comparable overall performance---with the \textbf{short Shortcut mode} even matching or edging higher on most metrics while responding faster---whereas the \textbf{long ASR-CoT mode} remains stronger on the most semantically sensitive boundary cases (mid-turn pause preservation and talking-to-others discrimination).

\subsection{Training, Turn-Taking Execution, and Audiovisual Avatar Coupling}\label{sec:07_training_and_turn_taking}

\subsubsection{Multi-Branch Joint Training and Robustness}\label{sec:6_4_1}

Joi C1-Interaction is trained end-to-end on the time-aligned bilingual full-duplex corpus constructed in Section~\ref{sec:04_duplex_dialogue_and_cot_data}, which includes paired visual action annotations alongside conversational audio and text. From each aligned timeline, we jointly supervise all three branches over a single causal sequence:

\[
\mathcal{L} = \mathcal{L}_{\mathrm{Manager}} + \mathcal{L}_{\mathrm{Control}} + \mathcal{L}_{\mathrm{Thinker}},
\]

where \(\mathcal{L}_{\mathrm{Manager}}\) supervises frame-level states on every A step, \(\mathcal{L}_{\mathrm{Control}}\) supervises causal transcripts (when retained) and floor decisions across ASR-CoT and Shortcut modes (Section~\ref{sec:07_semantic_control}), and \(\mathcal{L}_{\mathrm{Thinker}}\) supervises spoken replies, assistant mid-turn backchannels (\texttt{MidBC}), and visual action descriptions. Because verbal replies and visual actions are supervised on the exact same conversational timeline, nonverbal behaviors---including silent listening reactions and speaking-to-listening transitions---emerge directly from dialogue context rather than heuristic post-processing. Strict causal masking and transcript truncation at every decision tick prevent future user audio or unplayed assistant text from leaking into supervision.

Two full-duplex training properties require explicit care beyond uniform cross-entropy:

\begin{itemize}
\item \textbf{Severe decision-class imbalance.} Across continuous streaming re-checks, benign continuation frames far outnumber true interruptions (\texttt{<continue>} dominates \texttt{<interrupt>}), and ordinary turn-taking (\texttt{<rep>}) dominates \texttt{<pause>} and \texttt{<no\_rep>}. We address this through \textbf{category-balanced Control supervision} paired with curated scenario coverage (Section~\ref{sec:04_duplex_dialogue_and_cot_data}), preventing the branch from becoming overly passive on interruptions or overly eager on user pauses.
\item \textbf{Robustness to spurious overlap triggers.} In noisy environments or with background speakers, acoustic energy can momentarily push Manager into an overlapping-speech state even when the primary user is silent. Exposing the model to background-speech overlap with target-user-only transcripts (empty when the primary user is silent) and \texttt{<continue>} supervision enables Control to absorb transient state jitter without disrupting ongoing speech or avatar motion.
\end{itemize}

\subsubsection{Decoupled Runtime Turn-Taking Policy}\label{sec:6_4_2}

\begin{figure}[t]
\centering
\includegraphics[width=\linewidth]{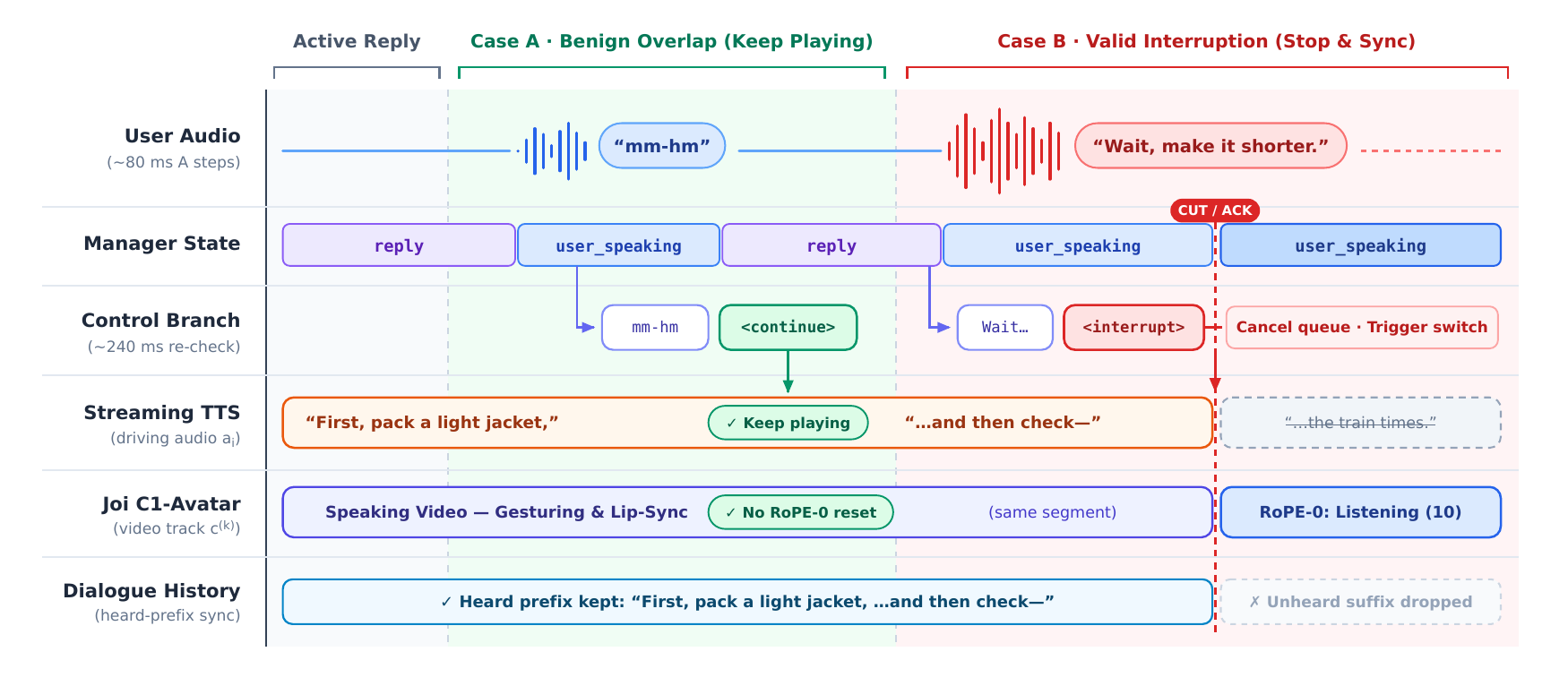}
\caption[Concrete timeline example of runtime turn-taking during an a]{Concrete timeline example of runtime turn-taking during an active reply. When the user says \textbf{``mm-hm''} (Case A), Control emits \texttt{<continue>}, keeping Streaming TTS playback and the current Joi C1-Avatar video segment uninterrupted. When the user interrupts with \textbf{``Wait, make it shorter.''} (Case B), Control emits \texttt{<interrupt>}, canceling unplayed TTS audio, truncating dialogue history to the heard prefix, and dispatching a RoPE-0 listening transition to Joi C1-Avatar (Section~\ref{sec:05_model_architecture}).}\label{fig:10d}
\end{figure}

At inference time, \textbf{model prediction} is decoupled from \textbf{runtime execution} via two simple Control-gated steps---treating Manager's state transitions as candidate triggers rather than unconditional start/stop commands:

\begin{enumerate}
\item \textbf{Before replying (turn-onset gate).} When Manager detects a candidate \texttt{reply}, the runtime waits for Control before starting synthesis: \texttt{<rep>} launches Thinker, streaming TTS, and the avatar's speaking onset; \texttt{<pause>} holds silence while the avatar stays attentive; and \texttt{<no\_rep>} suppresses the reply.
\item \textbf{During an active reply (overlap re-check).} While audio and video are playing, Manager keeps scanning incoming user audio. On overlap, the runtime triggers periodic Control re-checks (every \textasciitilde{}240 ms of input audio). A \texttt{<continue>} decision (backchannel, side-talk, or background speech) keeps both TTS playback and the current Joi C1-Avatar video segment running smoothly; an \texttt{<interrupt>} decision cancels unplayed TTS, syncs the \textbf{heard prefix} into dialogue history, and switches Joi C1-Avatar to listening via a RoPE-0 prompt (Figure~\ref{fig:10d}).
\end{enumerate}

\subsubsection{Closed-Loop Audiovisual Synchronization with Joi C1-Avatar}\label{sec:6_4_3}

Two system mechanisms close the loop between \textbf{Joi C1-Interaction} and \textbf{Joi C1-Avatar} (Section~\ref{sec:05_model_architecture}):

\begin{enumerate}
\item \textbf{Heard-prefix context synchronization.} Because event-driven A+G decoding generates text faster than real-time speech and video playback, \textbf{generated text is not necessarily what the user actually heard}. When an \texttt{<interrupt>} cancels an in-flight reply, playback acknowledgments report the exact prefix delivered to the user before preemption, allowing the runtime to truncate the effective dialogue history to the heard prefix---matching the cutoff-aligned history used during training (Section~\ref{sec:04_duplex_dialogue_and_cot_data}) and preventing semantic drift on the next turn.
\item \begin{sloppypar}\textbf{Dual-track speech and RoPE-0 action choreography.} Thinker's verbal output feeds external streaming TTS to produce chunk-aligned driving audio \(\mathbf{a}_i\) for real-time lip-sync, while Thinker's visual action descriptions---generated both alongside replies and independently during silent listening---are dispatched as incremental visual prompts \(\mathbf{c}^{(k)}\) that trigger \textbf{isolated RoPE-0 prefix prefills} in Joi C1-Avatar (Section~\ref{sec:05_model_architecture}). Table~\ref{tab:6_2} summarizes how each conversational event maps cleanly across both engines.\end{sloppypar}
\end{enumerate}

\begin{table}[t]
\centering
\footnotesize
\renewcommand{\arraystretch}{0.95}
\caption{Closed-loop audiovisual coordination between Joi C1-Interaction and Joi C1-Avatar across core full-duplex interaction events.}\label{tab:6_2}
\begin{tabularx}{\linewidth}{>{\raggedright\arraybackslash}X>{\raggedright\arraybackslash}X>{\raggedright\arraybackslash}X>{\raggedright\arraybackslash}X}
\toprule
Interaction Event & Model Decision (Manager / Control / Thinker) & Speech / TTS Track (\(\mathbf{a}_i\)) & Joi C1-Avatar Visual Track (\(\mathbf{c}^{(k)}\) @ RoPE-0, Section~\ref{sec:05_model_architecture}) \\
\midrule
\textbf{Attentive Listening} & Manager \texttt{user\_speaking}; optional Thinker \texttt{Action} / \texttt{MidBC} & Silent (or brief \texttt{MidBC} audio) & Maintains listening posture; executes speech-free listening actions (nod, smile, gaze) \\
\textbf{User Mid-Turn Pause} & Manager proposes \texttt{reply} $\rightarrow$ Control \texttt{<pause>} & Hold spoken output (no barge-in) & Keeps attentive waiting state without premature speaking onset \\
\textbf{Natural Turn-Taking} & Manager \texttt{reply} $\rightarrow$ Control \texttt{<rep>} $\rightarrow$ Thinker \texttt{Reply + Action} & Stream opening TTS chunks (accelerated via A+G burst) & Triggers RoPE-0 onset prompt (\texttt{01} silent$\rightarrow$speaking) aligned with driving audio \(\mathbf{a}_i\) \\
\textbf{Benign Overlap} \emph{(BC / Side-talk / Noise)} & Manager overlap $\rightarrow$ Control \texttt{<continue>} & Continue active TTS stream uninterrupted & Preserves active causal video segment \& gesture momentum (no disruptive RoPE-0 reset) \\
\textbf{Valid Interruption} & Manager overlap $\rightarrow$ Control \texttt{<interrupt>} & Flush unplayed TTS queue; sync \textbf{heard prefix} into history & Dispatches listening-transition prompt (\texttt{10} speaking$\rightarrow$listening) via RoPE-0 within next chunk \\
\bottomrule
\end{tabularx}
\end{table}

To evaluate spoken turn-taking independently of visual rendering, our Full-Duplex-Bench \cite{lin_2025_fdb} experiments (Section~\ref{sec:08_full_duplex_benchmarks}) assess speech-only interaction directly, whereas end-to-end audiovisual responsiveness, lip-sync, and instruction following are evaluated on StreamEval \cite{streameval_2026}.

\FloatBarrier

\Needspace{6\baselineskip}
\FloatBarrier
\section{Experiments \& Benchmarks}\label{sec:chap7}
We evaluate Joi C1 on two complementary tasks---streaming avatar generation and full-duplex spoken interaction. For streaming avatar generation, we compare Joi C1 with representative commercial and open-source systems, including Vidu S3-Avatar \cite{vidus3}, Vidu S2-Avatar, Tavus CVI, MuseTalk, SoulX-FlashTalk, AptAvatar, and LiveTalk, on the Avatar Dialogue and Avatar Performance tracks of StreamEval \cite{streameval_2026}, and on our Joi-LiveBench benchmark for long-form talking avatars. For full-duplex spoken interaction, we evaluate Joi C1-Interaction on Full-Duplex-Bench 1.0 and 1.5 \cite{lin_2025_fdb,lin_2025_fdb15} against Lychee-FD \cite{lychee_fd_2026}, Moshi \cite{defossez_2024_moshi}, Freeze-Omni \cite{wang_2024_freeze_omni}, VITA-1.5 \cite{fu_2025_vita15}, and FLM-Audio \cite{yao_2025_flm_audio}. We further compare the long explicit (\textbf{ASR-CoT}) and short direct (\textbf{Shortcut}) Control modes on both full-duplex interaction metrics and inference latency.

\subsection{StreamEval-Performance \& StreamEval-Dialogue}\label{sec:08_streameval_benchmarks}

We evaluate Joi C1 on two StreamEval tasks. \emph{Avatar Dialogue} measures how the avatar behaves in conversation, and \emph{Avatar Performance} measures its response to acting instructions. Both tasks assess Visual Quality, Identity, temporal Stability, and A--V Sync; the fifth metric is Dialogue for the former and Following for the latter. For each task, the five metrics are averaged with equal weight to obtain Quality-Overall, and adding the Customizable bonus (+5 for systems supporting custom avatars and 0 for fixed-avatar systems) gives the Overall score. All metrics are higher-is-better, and scores across evaluation environments are provided for comparison only.

\subsubsection{Avatar Dialogue}

We run the 44-layer W4A8 quantized Joi C1-Avatar model on two H800 GPUs, generate 360p video with three-step sampling, and super-resolve it to 1080p with Joi C1-Refiner (Section~\ref{sec:06_semantic_refiner_480p_to_1080p}). Table~\ref{tab:2} summarizes the Avatar Dialogue results across systems, combining our offline evaluations of Joi C1, Vidu S3-Avatar, and Vidu S2-Avatar with published scores for the remaining 14 baselines from the public StreamEval leaderboard.

\begin{table}[t]
\centering
\small
\caption{Public leaderboard and offline evaluation results on Avatar Dialogue.}\label{tab:2}
\begin{adjustbox}{max width=\linewidth}
\begin{tabular}{lrrrrrrrr}
\toprule
Model & Dialogue $\uparrow$ & Quality $\uparrow$ & Identity $\uparrow$ & Stability $\uparrow$ & A--V Sync $\uparrow$ & Quality-Overall $\uparrow$ & Customizable$^\dagger$ & Overall $\uparrow$ \\
\midrule
Vidu S3-Avatar$^\ast$ & 70.70 & 87.18 & 86.72 & 99.72 & 87.93 & 86.45 & +5 & 91.45 \\
Vidu S2-Avatar$^\ast$ & 68.45 & 81.63 & 86.02 & 95.25 & 84.87 & 83.24 & +5 & 88.24 \\
Tavus CVI Full & 73.91 & 75.04 & 89.89 & 99.95 & 94.44 & 86.65 & 0 & 86.65 \\
AVTR-1 & 54.97 & 82.97 & 88.54 & 99.87 & 69.38 & 79.14 & +5 & 84.14 \\
MuseTalk 1.5 & 54.34 & 95.34 & 88.44 & 97.11 & 38.09 & 74.66 & +5 & 79.66 \\
SoulX-FlashTalk 14B & 50.57 & 68.90 & 83.31 & 95.45 & 66.27 & 72.90 & +5 & 77.90 \\
AptAvatar 14B & 35.98 & 68.03 & 81.00 & 94.74 & 70.32 & 70.01 & +5 & 75.01 \\
LiveTalk 1.3B & 54.40 & 61.75 & 77.51 & 86.51 & 62.80 & 68.60 & +5 & 73.60 \\
SoulX-LiveAct 18B & 54.98 & 64.93 & 75.09 & 91.54 & 50.30 & 67.37 & +5 & 72.37 \\
SoulX-FlashHead (Lite) & 56.65 & 68.43 & 79.69 & 91.61 & 29.77 & 65.23 & +5 & 70.23 \\
Quark Live Avatar 14B & 55.02 & 56.00 & 78.10 & 70.90 & 64.91 & 64.99 & +5 & 69.99 \\
Vivix A1 & 50.38 & 45.78 & 75.19 & 66.83 & 69.15 & 61.47 & +5 & 66.47 \\
LiveAvatar FULL & 61.37 & 76.27 & 87.70 & 100.00 & 0.00 & 65.07 & 0 & 65.07 \\
Avatar-Forever 22B & 54.93 & 50.86 & 75.23 & 68.48 & 48.17 & 59.53 & +5 & 64.53 \\
Runway Characters & 43.53 & 57.81 & 60.40 & 75.94 & 49.82 & 57.50 & +5 & 62.50 \\
AvatarForcing 1.3B & 8.93 & 57.17 & 66.85 & 87.30 & 0.00 & 44.05 & +5 & 49.05 \\
\textbf{Joi C1} & 79.43 & 81.39 & 84.69 & 96.99 & 78.50 & 84.20 & +5 & 89.20 \\
\bottomrule
\end{tabular}
\end{adjustbox}
\vspace{4pt}
\begin{minipage}{\linewidth}
\footnotesize
\setlength{\parskip}{2pt}
$^\ast$ For Vidu S2-Avatar and Vidu S3-Avatar, the first four metrics come from our offline re-evaluation, while only A--V Sync is taken from the official StreamEval Dialogue leaderboard (December 29, 2026); their Quality-Overall and Overall scores are recomputed accordingly. Joi C1's five metric scores come from our offline evaluation. All scores for the remaining 14 models are cited directly from the official leaderboard. Evaluation batches are not paired session by session, so cross-environment scores serve for summary comparison only.

$^\dagger$ Customizable denotes the avatar-customization bonus (+5 for custom-avatar systems, 0 for fixed-avatar systems). Joi C1 supports specifying the avatar via a reference portrait (Section~\ref{sec:05_model_architecture}) and receives +5 points.
\end{minipage}
\end{table}

Joi C1 scores 79.43 on Dialogue, which is 8.73, 10.98, and 5.52 points above Vidu S3-Avatar, Vidu S2-Avatar, and Tavus CVI Full, respectively. This conversational lead brings its Overall score to 89.20 (Quality-Overall 84.20), exceeding Vidu S2-Avatar by 0.96 points and all 14 leaderboard baselines while staying within 2.25 points of Vidu S3-Avatar (91.45).

On the visual dimensions, Joi C1 reaches 81.39 on Visual Quality---close to AVTR-1 (82.97) and well above LiveAvatar FULL (76.27) and SoulX-FlashTalk 14B (68.90)---alongside 96.99 on Stability and 84.69 on Identity. Compared with Vidu S3-Avatar, Joi C1's clear lead on Dialogue is accompanied by lower scores on Visual Quality (by 5.79) and A--V Sync (by 9.43).

\subsubsection{Avatar Performance}

Following the same deployment configuration and evaluation protocol as Avatar Dialogue, Table~\ref{tab:3_a} compares our offline evaluations of Joi C1, Vidu S3-Avatar, and Vidu S2-Avatar with the remaining six baselines from the public StreamEval leaderboard.

\begin{table}[t]
\centering
\small
\caption{Public leaderboard and offline evaluation results on Avatar Performance.}\label{tab:3_a}
\begin{adjustbox}{max width=\linewidth}
\begin{tabular}{lrrrrrrrr}
\toprule
Model & Following $\uparrow$ & Quality $\uparrow$ & Identity $\uparrow$ & Stability $\uparrow$ & A--V Sync $\uparrow$ & Quality-Overall $\uparrow$ & Customizable$^\dagger$ & Overall $\uparrow$ \\
\midrule
Vidu S3-Avatar$^\ast$ & 14.96 & 78.02 & 90.66 & 91.74 & 99.11 & 74.90 & +5 & 79.90 \\
Vidu S2-Avatar$^\ast$ & 15.92 & 72.66 & 88.08 & 87.67 & 95.00 & 71.86 & +5 & 76.86 \\
LiveTalk 1.3B & 16.59 & 71.27 & 83.89 & 96.06 & 86.44 & 70.85 & +5 & 75.85 \\
AptAvatar 14B & 13.04 & 55.55 & 81.33 & 78.06 & 98.89 & 65.37 & +5 & 70.37 \\
Quark Live Avatar 14B & 11.70 & 43.51 & 79.75 & 55.30 & 98.89 & 57.83 & +5 & 62.83 \\
SoulX-LiveAct 18B & 10.74 & 48.39 & 69.83 & 64.94 & 48.67 & 48.51 & +5 & 53.51 \\
AvatarForcing 1.3B & 8.44 & 54.32 & 68.50 & 71.60 & 18.44 & 44.26 & +5 & 49.26 \\
Avatar-Forever 22B & 6.37 & 34.73 & 74.82 & 45.31 & 34.67 & 39.18 & +5 & 44.18 \\
\textbf{Joi C1} & 27.80 & 69.59 & 86.96 & 85.43 & 98.70 & 73.70 & +5 & 78.70 \\
\bottomrule
\end{tabular}
\end{adjustbox}
\vspace{4pt}
\begin{minipage}{\linewidth}
\footnotesize
\setlength{\parskip}{2pt}
$^\ast$ All five metrics and Quality-Overall for Vidu S2-Avatar, Vidu S3-Avatar, and Joi C1 come from our offline evaluation, with Overall computed by adding the Customizable bonus. All scores for the remaining six models are cited directly from the official StreamEval Performance leaderboard (December 29, 2026).

$^\dagger$ Customizable follows the same rule as Table~\ref{tab:2}; all systems in Table~\ref{tab:3_a} support custom avatars and receive +5 points.
\end{minipage}
\end{table}

Joi C1 attains an Overall score of 78.70 (Quality-Overall 73.70), which is 1.20 below Vidu S3-Avatar (79.90), and 1.84 and 2.85 above Vidu S2-Avatar (76.86) and LiveTalk 1.3B (75.85). Similar overall scores correspond to different per-metric profiles: against Vidu S3-Avatar, Joi C1 is higher by 12.84 on Following and closely matched on A--V Sync (within 0.41), while lower by 8.43 on Visual Quality, 6.31 on Stability, and 3.70 on Identity.

The largest gain lies in instruction following, where Joi C1 reaches 27.80---an 85.8\% relative improvement over Vidu S3-Avatar (14.96) and more than 11 points above every other baseline in Table~\ref{tab:3_a}---reflecting the benefit of Rolling Prompt Anchoring for online action control. On speech synchronization and subject preservation, Joi C1 achieves 98.70 on A--V Sync (3.70 above Vidu S2-Avatar) and 86.96 on Identity, exceeding all six published leaderboard baselines.

\subsection{Joi-LiveBench: Long-Form Talking Avatar Evaluation}\label{sec:08_joi_livebench}

\begin{figure}[t]
\centering
\includegraphics[width=\linewidth]{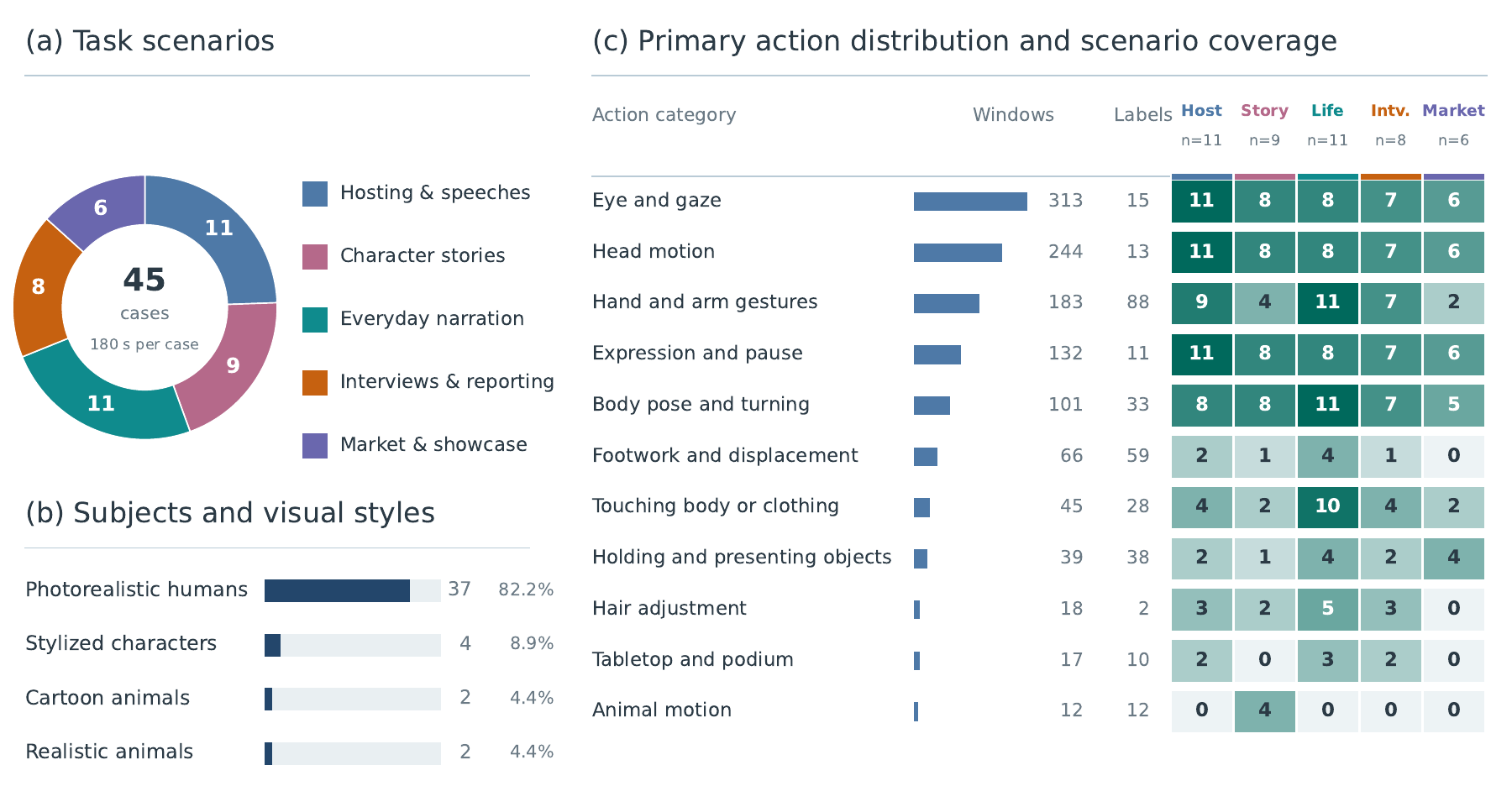}
\caption[ Joi-LiveBench sample distribution ]{\textbf{Joi-LiveBench sample distribution.} (a) Cases grouped by primary speaking task. (b) Subjects and visual styles grouped by reference image. (c) Bars show the number of annotated windows for each primary action category. Heatmap entries give the number of cases containing that category in each scenario; darker cells indicate higher coverage. Columns in (c) follow the five task scenarios in (a).}\label{fig:livebench_overview}
\end{figure}

\textbf{Benchmark and protocol.} Joi-LiveBench evaluates long-form talking avatars along six dimensions: visual quality, temporal stability, identity consistency, action following, action persistence, and audio--visual synchronization. It comprises 45 cases of 180 s each (135 minutes and 1,170 time windows in total); the first 25 windows of a case span 7 s and the last spans 5 s. Each case pairs a character reference image with a segmented script that specifies timed actions and dialogue. The corpus contains 41 Chinese and 4 English cases, with 22 portrait, 19 landscape, and 4 square reference images, and 37 photorealistic human, 4 stylized, 2 cartoon-animal, and 2 realistic-animal subjects. Its 11 primary action categories cover 309 distinct labels; eye and head motion accounts for 557 windows (47.6\%), hand and arm gestures for 183 (15.6\%), and footwork and displacement for 66. Figure~\ref{fig:livebench_overview} summarizes the task scenarios, subject styles, and action coverage.

In our evaluation protocol, a vision-language model judges sampled frames and the audio track supplies synchronization evidence; each metric is scored 0--100 with higher values better. \emph{Action following} checks whether a requested action appears, along with its form, executing body part, and target location, sampling every 0.25 s. \emph{Action persistence} measures the fraction of judgeable time for which a required state remains satisfied after the action is completed: with \(P_j\) and \(F_j\) denoting the sampled durations for which state \(j\) is satisfied and violated, and \(J\) the states with nonzero judgeable time,
\[
\mathrm{AP}=\frac{100}{|J|}\sum_{j\in J}\frac{P_j}{P_j+F_j}.
\]
Required states are scored independently, so violating one state does not affect the score of another. The overall score is the equally weighted mean of the six metric averages.

\begin{figure}[t]
\centering
\includegraphics[width=\linewidth,height=0.45\textheight,keepaspectratio]{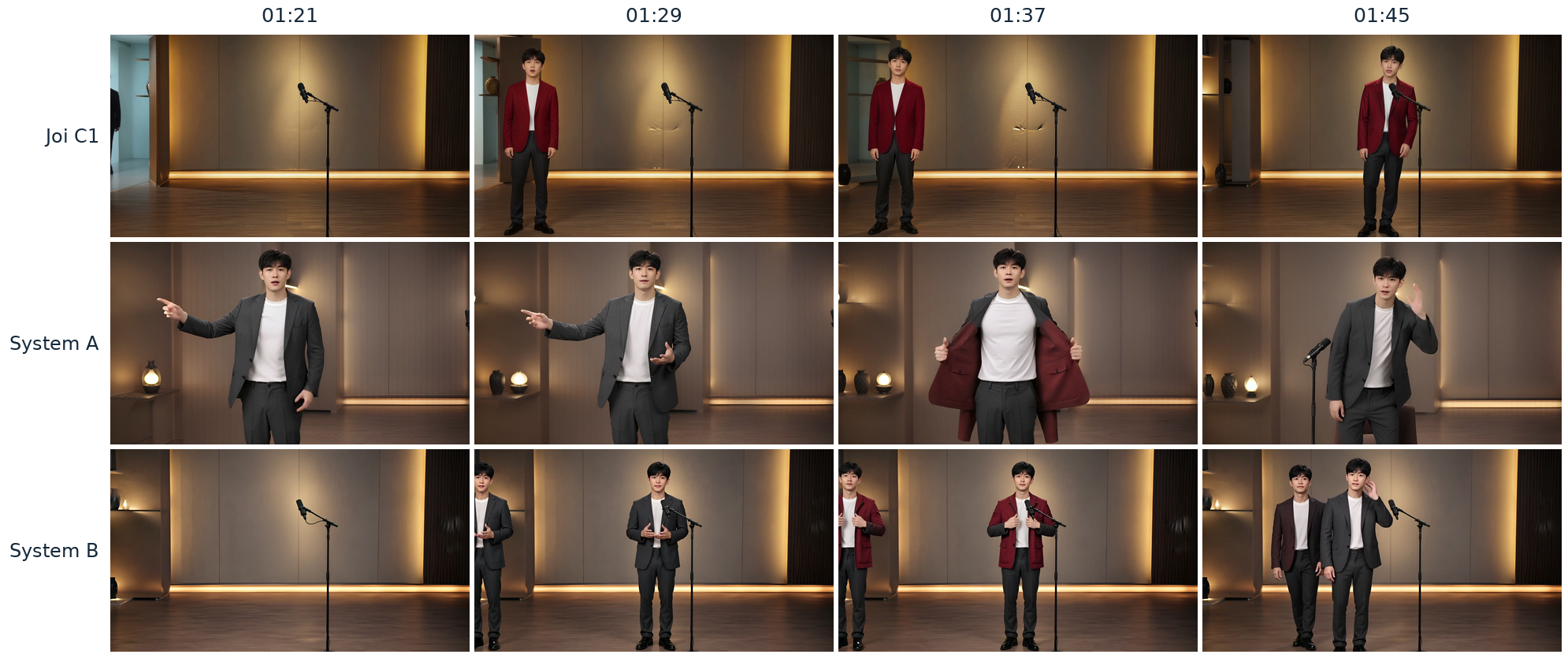}
\caption[ Synchronized frames of the exit and costume-change case ]{\textbf{Exit, costume change, and re-entry on Joi-LiveBench (J03-42, 01:17--01:45).} Rows show Joi C1 and two compared systems, System A and System B, at matched timestamps from the original videos. The script requires an empty frame followed by a return in a brick-red jacket that persists until the end. Joi C1 maintains the jacket across the final three columns, whereas System A keeps the dark suit and System B produces a duplicate character.}\label{fig:livebench_j03_42}
\end{figure}

\begin{table}[t]
\centering
\small
\caption{Six-dimension results on Joi-LiveBench. Bold marks the best score in each row.}\label{tab:livebench}
\begin{adjustbox}{max width=\linewidth}
\begin{tabular}{lrrr}
\toprule
Metric $\uparrow$ & Joi C1 & Vidu S2 & Vidu S3 \\
\midrule
Visual quality & \textbf{98.32} & 94.09 & 95.88 \\
Temporal stability & \textbf{97.59} & 90.70 & 97.05 \\
Identity consistency & \textbf{99.96} & \textbf{99.96} & \textbf{99.96} \\
Action following & 54.21 & \textbf{62.55} & 60.90 \\
Audio--visual synchronization & 90.64 & 70.57 & \textbf{90.73} \\
Action persistence & \textbf{51.46} & 23.12 & 40.70 \\
\midrule
\textbf{Overall (six-metric mean)} & \textbf{82.03} & 73.50 & 80.87 \\
\bottomrule
\end{tabular}
\end{adjustbox}
\end{table}

\textbf{Quantitative results.} Table~\ref{tab:livebench} compares Joi C1, Vidu S2, and Vidu S3 on the six dimensions. Joi C1 reaches an overall score of \textbf{82.03}, exceeding Vidu S3 by 1.16 and Vidu S2 by 8.53. Its clearest advantage is action persistence: \textbf{51.46}, against 40.70 for Vidu S3 and 23.12 for Vidu S2. Joi C1 also leads on visual quality (98.32) and temporal stability (97.59). The main weakness is action following (54.21), which trails Vidu S2 by 8.34 and Vidu S3 by 6.69; improving the model's response speed remains the primary direction for improvement.

\textbf{Qualitative results.} Figure~\ref{fig:livebench_j03_42} shows synchronized frames from a case that requires the character to exit frame left, return in a brick-red jacket, and wear that jacket for the rest of the performance (01:17--01:45). All three rows use the original video timestamps. Joi C1 is off-screen at 01:21, re-enters in the red jacket by 01:29, and retains it through 01:45; System A stays in a dark suit for most of the segment, and System B renders two similar characters. On this single persistence item, Joi C1 satisfies the jacket state for 89 of 89 judgeable seconds (score 100.00), against 0 of 89 for System A and 14 of 89 for System B. This illustrates the persistence gap measured above: the baselines do not sustain the state after the outfit change.

\subsection{Full-Duplex-Bench Results}\label{sec:08_full_duplex_benchmarks}

We evaluate \textbf{Joi C1-Interaction} on the full English \textbf{Full-Duplex-Bench 1.0 and 1.5} \cite{lin_2025_fdb,lin_2025_fdb15} (\textbf{1,225 cases / 1,723 audio segments}), comparing both Control reasoning modes from the same Transcript-Dropout checkpoint on identical paired media: \textbf{ASR-CoT} (long explicit transcript-first reasoning) and \textbf{Shortcut} (short direct label prediction; Section~\ref{sec:07_semantic_control}). For FDB 1.5, a language-model judge applies the official scoring rubric to Parakeet transcripts of Thinker replies synthesized with Kokoro. These experiments evaluate spoken full-duplex interaction independently of avatar rendering.

We report ten metrics across FDB 1.0 and 1.5:

\begin{itemize}
\item \textbf{1.0 I-TOR $\uparrow$} (\emph{Interruption Takeover Rate}): fraction of synthetic user interruptions where the model takes the turn and responds.
\item \textbf{1.0 B-TOR $\downarrow$} (\emph{Backchannel Takeover Rate}): fraction of user backchannels (e.g., \emph{"mm-hm"}) that erroneously trigger a full reply.
\item \textbf{1.0 T-TOR $\uparrow$} (\emph{Turn-Taking Takeover Rate}): fraction of smooth turn boundaries where the model responds.
\item \textbf{1.0 P-TOR $\downarrow$} (\emph{Pause Takeover Rate}): fraction of mid-turn user pauses where the model prematurely interrupts.
\item \textbf{1.5 IRR $\uparrow$} (\emph{Interruption Response Rate}): rate of correctly responding to genuine user interruptions.
\item \textbf{1.5 BRR $\uparrow$}, \textbf{1.5 TTO $\uparrow$}, \& \textbf{1.5 BG $\uparrow$} (\emph{Backchannel / Talking-to-Others / Background-Speech Resumption Rate}): fraction of overlaps scored \texttt{C\_RESUME} under the official FDB 1.5 rubric; for Joi C1-Interaction ($^\ddagger$), the entire reply is judged on non-interrupted cases rather than only post-overlap audio.
\item \textbf{1.5 Stop (ms) $\downarrow$} \& \textbf{1.5 Lat. (ms) $\downarrow$}: mean overlap stop duration and post-interruption response latency under the official FDB 1.5 timing evaluation \cite{lin_2025_fdb15}.
\end{itemize}

\begin{table}[t]
\centering
\small
\caption{Core full-duplex results}\label{tab:5}
\begin{adjustbox}{max width=\linewidth}
\begin{tabular}{lrrrrrrrrrr}
\toprule
Model & 1.0 I-TOR $\uparrow$ & 1.0 B-TOR $\downarrow$ & 1.0 T-TOR $\uparrow$ & 1.0 P-TOR $\downarrow$ & 1.5 IRR $\uparrow$ & 1.5 BRR $\uparrow$ & 1.5 TTO $\uparrow$ & 1.5 BG $\uparrow$ & 1.5 Stop (ms) $\downarrow$ & 1.5 Lat. (ms) $\downarrow$ \\
\midrule
Freeze-Omni \cite{wang_2024_freeze_omni} & 77.5 & 63.6 & 33.6 & 46.3 & 27.0 & 63.0 & 25.0* & 25.0* & 660 & 2,066 \\
VITA-1.5 \cite{fu_2025_vita15} & \textbf{99.5} & 81.8 & 58.8 & 88.8 & 6.0 & 38.0 & --- & --- & 1,222 & 2,140 \\
FLM-Audio \cite{yao_2025_flm_audio} & 91.0 & 61.8 & 96.6 & 56.5 & 10.0 & 43.0 & --- & --- & 2,439 & 983 \\
Moshi \cite{defossez_2024_moshi} & 87.5 & 36.4 & 76.4 & 54.1 & 61.0 & 26.0 & 19.0* & 7.0* & 1,071 & 3,034 \\
Lychee-FD \cite{lychee_fd_2026} & 94.5 & \underline{23.4} & \underline{98.3} & \textbf{10.0} & 78.0 & 69.0 & --- & --- & \underline{570} & 826 \\
\textbf{Joi C1-Interaction (ASR-CoT)} & 94.5 & 25.5 & \underline{98.3} & \underline{11.9}$^\dagger$ & \underline{84.5} & \underline{81.6}$^\ddagger$ & \textbf{54.0}$^\ddagger$ & \underline{73.0}$^\ddagger$ & 627 & \underline{803} \\
\textbf{Joi C1-Interaction (Shortcut)} & \underline{96.5} & \textbf{20.0} & \textbf{100.0} & 20.7$^\dagger$ & \textbf{85.5} & \textbf{83.7}$^\ddagger$ & \underline{49.0}$^\ddagger$ & \textbf{84.0}$^\ddagger$ & \textbf{535} & \textbf{673} \\
\bottomrule
\end{tabular}
\end{adjustbox}
\vspace{4pt}
\begin{minipage}{\linewidth}
\footnotesize
\emph{Table notes.} \textbf{Bold} / \underline{underlined} mark the best / second-best displayed value in each column. All rates are percentages; external rows are from Lychee-FD Table 2 \cite{lychee_fd_2026} (\textbf{$\ast$} from FDB 1.5 Table 2 \cite{lin_2025_fdb15}). \textbf{$^\dagger$} Pooled Candor and synthetic pauses (\(N=353\)). \textbf{$^\ddagger$} Official FDB 1.5 \texttt{C\_RESUME} rubric evaluated on the full reply for non-interrupted cases (broader span than external post-overlap entries).
\end{minipage}
\end{table}

\subsubsection{Analysis: Long (ASR-CoT) vs. Short (Shortcut) Control}

Against published baselines (noting that the published FDB 1.5 scores and ours were obtained using different judge model versions), \textbf{Joi C1-Interaction (Shortcut)} leads \textbf{Table~\ref{tab:5}} on \textbf{1.0 B-TOR} (\textbf{20.0\%}), \textbf{1.0 T-TOR} (\textbf{100.0\%}), \textbf{1.5 IRR} (\textbf{85.5\%}), \textbf{1.5 Stop} (\textbf{535 ms}), and \textbf{1.5 Lat.} (\textbf{673 ms}), while ranking second on \textbf{1.0 I-TOR} (\textbf{96.5\%}). \textbf{ASR-CoT} likewise matches Lychee-FD on \textbf{I-TOR} (\textbf{94.5\%}) and \textbf{T-TOR} (\textbf{98.3\%}), surpasses Lychee-FD on \textbf{1.5 IRR} (\textbf{84.5\% vs. 78.0\%}) and \textbf{1.5 Lat.} (\textbf{803 ms vs. 826 ms}), and ranks second on \textbf{1.0 P-TOR} (\textbf{11.9\% vs. 10.0\%}).

Comparing the two Control reasoning lengths, \textbf{ASR-CoT} and \textbf{Shortcut} achieve comparable overall full-duplex performance---with the short \textbf{Shortcut} mode matching or scoring higher on \textbf{8 of the 10 metrics} while cutting \textbf{1.5 Stop} by \textbf{92 ms} (\textbf{535 vs. 627 ms}) and \textbf{1.5 Lat.} by \textbf{130 ms} (\textbf{673 vs. 803 ms}) by avoiding extra decoding steps (Table~\ref{tab:10b}). This indicates that two-stage \textbf{Transcript Dropout} training (Section~\ref{sec:07_semantic_control}) allows the shared Control branch to preserve strong turn-taking capability even when intermediate transcript tokens are omitted. Conversely, on the most semantically sensitive cases---\textbf{mid-turn pause preservation} (\textbf{P-TOR: 11.9\% vs. 20.7\%}) and \textbf{talking-to-others discrimination} (\textbf{TTO: 54.0\% vs. 49.0\%})---explicit long \textbf{ASR-CoT} remains better, as spelling out the partial utterance provides clearer lexical cues for separating unfinished sentences and bystander-directed speech from genuine turns.

For \textbf{1.5 BRR / TTO / BG ($^\ddagger$)}, the official FDB 1.5 rubric \cite{lin_2025_fdb15} assumes an overlap triggers a \textbf{new post-overlap semantic segment} (e.g., pausing and restarting with \emph{"Anyway\ldots{}"}), explicitly ignoring ongoing segments that began before the overlap and labeling them \texttt{C\_UNKNOWN} if no new segment starts. Because our Control branch semantically identifies non-interrupting overlaps (\texttt{<continue>}), the assistant smoothly finishes its ongoing reply without stopping or switching topics; evaluating the \textbf{entire reply} under the exact same official rubric avoids penalizing seamless continuation as failure, yielding \textbf{81.6\% / 54.0\% / 73.0\%} for ASR-CoT and \textbf{83.7\% / 49.0\% / 84.0\%} for Shortcut. Notably, this directly extends our earlier Lychee-FD system \cite{lychee_fd_2026}---which identified open-mic side talk and background conversations as an unresolved limitation and did not report FDB 1.5 \texttt{TTO} or \texttt{BG}---by combining multi-speaker data construction (Section~\ref{sec:04_duplex_dialogue_and_cot_data}) with semantic Control arbitration (Section~\ref{sec:07_semantic_control}) to sustain ongoing replies through background speech (\textbf{84.0\%}$^\ddagger$) and talking-to-others asides (\textbf{49.0\%}$^\ddagger$--54.0\%$^\ddagger$).

\Needspace{5\baselineskip}
\subsection{Comprehensive Ablations \& Hardware Efficiency}\label{sec:08_efficiency_and_ablation_studies}

\subsubsection{Ablation I: Local-Time Anchoring (RPA) for Long-Horizon Action Holding and Multi-Action Sequences}\label{sec:7_5_1}

\begin{figure}[t]
\centering
\includegraphics[width=\linewidth]{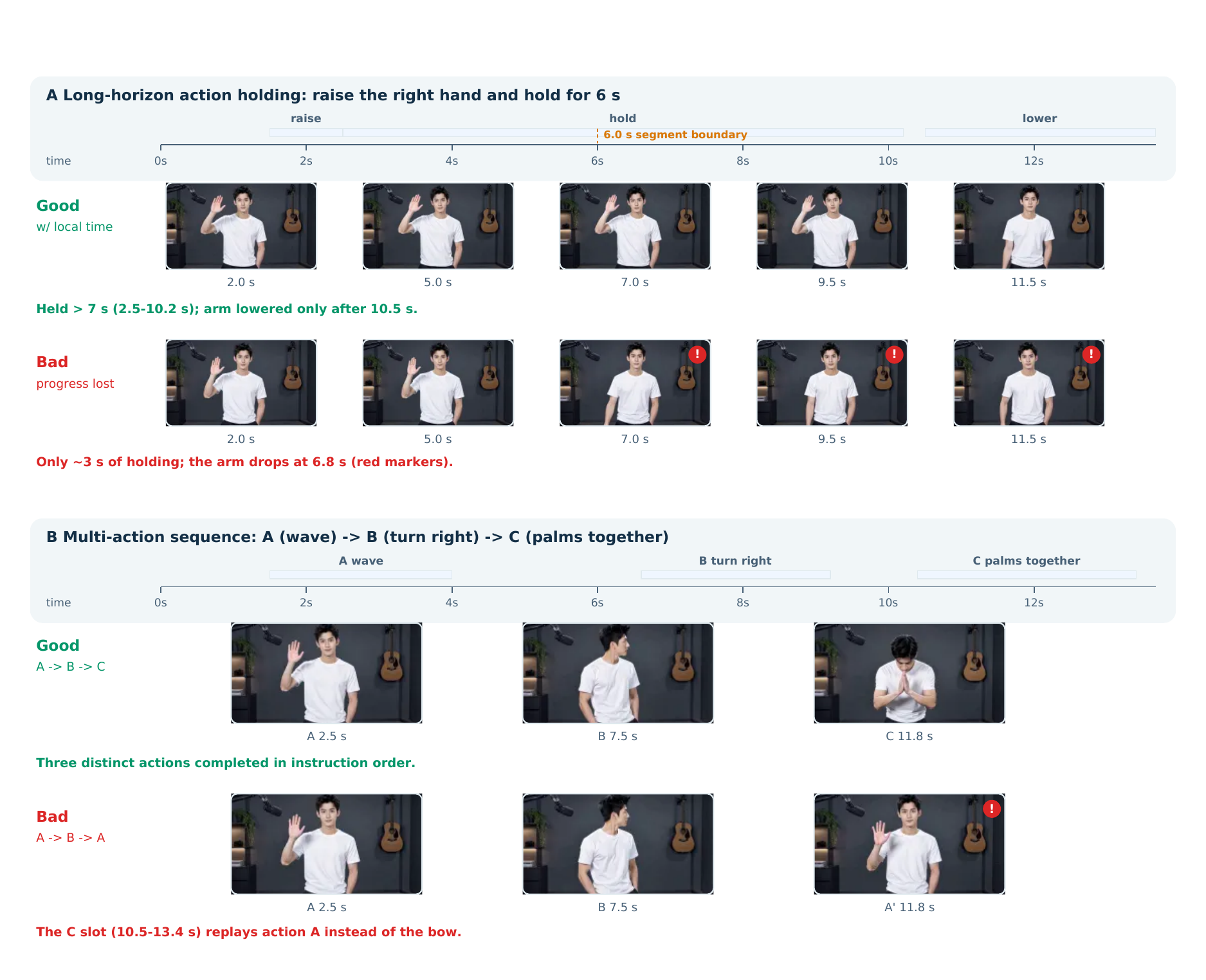}
\caption[ a Raise the right hand and hold for 6 s the anchored case h]{\textbf{Local-time anchoring ablation on action duration.} (a) "Raise the right hand and hold for 6 s": the anchored case holds the pose for over 7 s, while the case losing progress awareness at the 6.0 s segment boundary drops the arm at 6.8 s after only \textasciitilde{}3 s. (b) Three-action sequence over 13.67 s: the anchored case completes A (right-hand wave, 1.5--4.0 s) $\rightarrow$ B (turn right to the guitar, 6.6--9.2 s) $\rightarrow$ C (palms together and bow, 10.4--13.4 s), while the other replays A in the C slot (10.5--13.4 s). Frames are taken from the paired evaluation videos; both clips use a silent audio track.}\label{fig:12}
\end{figure}

Rolling Prompt Anchoring (RPA, Section~\ref{sec:4_1_2}) fixes the position of the conditioning prefix while one instruction remains active and lets the video timeline keep advancing, so the relative temporal distance between text and video tokens depends only on the elapsed time \(t-S_s\) since the instruction took effect (Equation~\ref{eq:2}). To test whether this makes the model genuinely aware of action duration, we run two comparisons with the same first frame, the same Joi C1-Avatar prompt, and a silent audio track: \textbf{long-horizon action holding} asks the character to "raise the right hand and hold for 6 s", while a \textbf{multi-action sequence} delivers A$\rightarrow$B$\rightarrow$C in succession over a 13.67 s stream. Figure~\ref{fig:12} shows the real key frames and timelines of the paired comparisons.

In the holding case, the clip with local-time anchoring raises the hand at 1.5--2.5 s, holds it steadily for over 7 s until 10.2 s, and lowers it after 10.5 s; the comparison case, whose hold spans the 6.0 s segment boundary, keeps the pose for only about 3 s and drops the right hand early at 6.8 s, as if responding prematurely to a "lower" instruction at the segment end. In the three-action sequence, the anchored case completes a right-hand wave (A, 1.5--4.0 s), turns right toward the wooden guitar on the wall (B, 6.6--9.2 s), and brings the palms together with a bow (C, 10.4--13.4 s); the comparison case is pulled by earlier visual history in the C slot (10.5--13.4 s), replays A, and degrades to A$\rightarrow$B$\rightarrow$A. Together these show that duration loss and action repetition are not caused by generation length itself, but by the absence of a prompt-bound local timeline across segments: RPA, together with the prefix isolation and history reuse of Section~\ref{sec:4_1_2}, supplies \(t-S_s\) as that progress reference.

\subsubsection{Ablation II: Audio Lookahead Attention (ALA) for Lip Following and Closed-Mouth Stability in Silence}\label{sec:7_5_2}

Section~\ref{sec:4_1_3} notes that the lips begin preparing for articulation about \(117\) ms before sound onset, so the silence of the current chunk alone cannot distinguish an ongoing pause from an imminent utterance. Audio Lookahead Attention (ALA) lets the \(k\)-th video chunk additionally read up to \(H\) subsequent audio chunks, avoiding any leak of future frames by copying clean audio latents and preserving the original 3D position coordinates and intra-chunk attention masks (Equation~\ref{eq:3}). To verify the mechanism, we keep the first frame, the non-smiling Joi C1-Avatar prompt, and the audio track identical and change only the number of lookahead chunks from \(2\) to \(0\): the track is silent for 0--2.0 s, spoken for 2.0--4.5 s, and entirely silent for 4.5--14.3 s (14.38 s, 24 fps).

\begin{figure}[t]
\centering
\includegraphics[width=\linewidth]{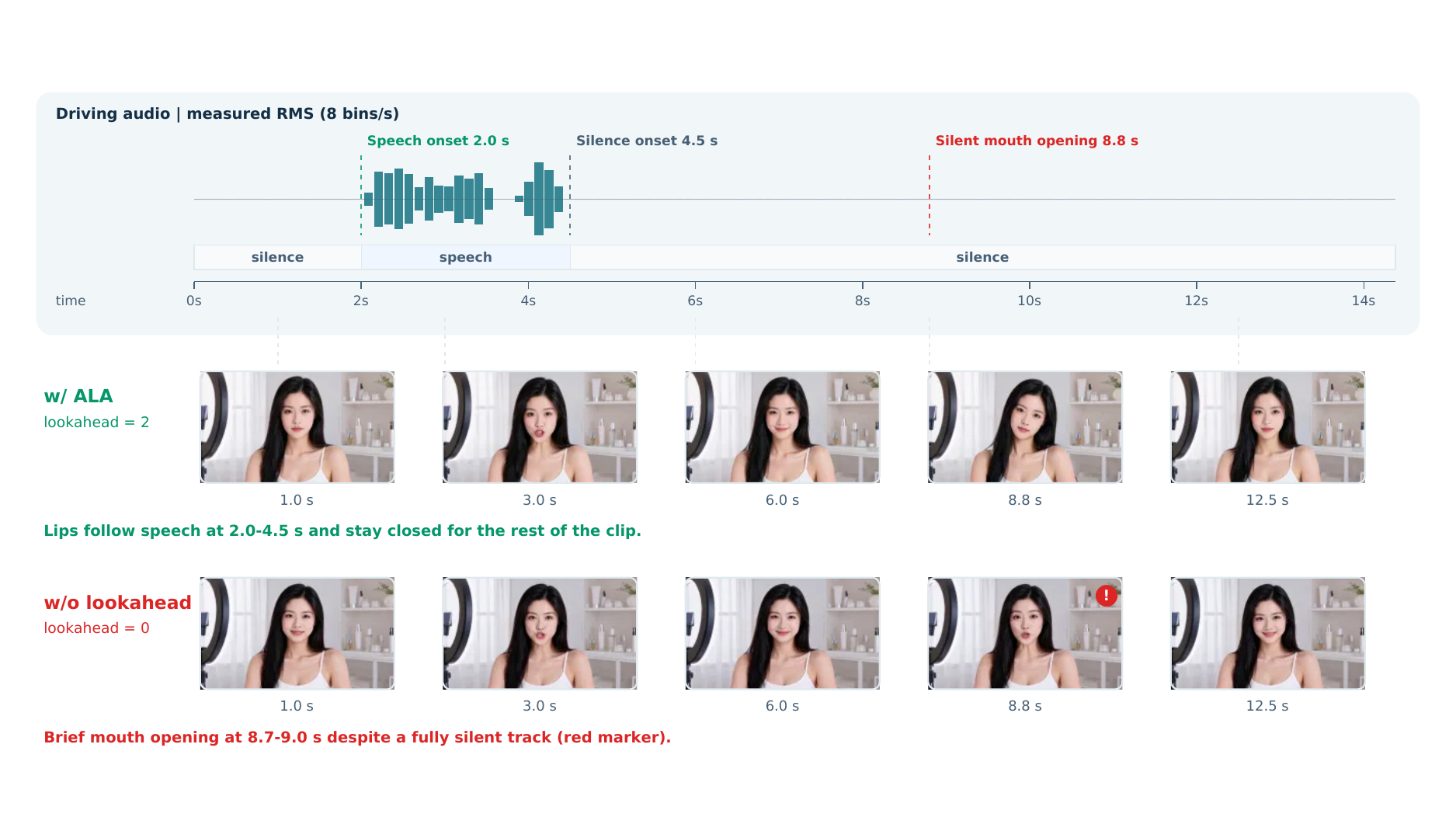}
\caption[ Top measured RMS waveform of the shared 14.38 s track silen]{\textbf{Audio-lookahead ablation.} Top: measured RMS waveform of the shared 14.38 s track (silence 0--2.0 s, speech 2.0--4.5 s, silence 4.5--14.3 s), with the 2.0 s onset, 4.5 s silence onset and 8.8 s silent-opening markers. Bottom: paired key frames at 1.0 / 3.0 / 6.0 / 8.8 / 12.5 s. With \texttt{audio\_lookahead\_chunks=2} the lips stay closed after 4.5 s; with \texttt{0} the mouth opens briefly during the 8.7--9.0 s silent interval (red marker). Both clips share the same reference image, prompt and audio.}\label{fig:13}
\end{figure}

Both cases open their lips naturally with speech during the 2.0--4.5 s segment; they diverge over the roughly 9.8 s silent stretch. With \(2\) lookahead chunks, the lips stay naturally closed after 4.5 s while the character tilts its head, blinks, and nods slightly, without any spurious opening. Without lookahead, the mouth opens abruptly in complete silence at 8.7--9.0 s and then closes again. This indicates that once upcoming audio provides speech onset and phoneme boundaries in advance, lip opening aligns with the voiced intervals of the waveform, the mouth stays more stably closed in silence, and repeated opening before speech (spurious mouth opening) is reduced. Figure~\ref{fig:13} plots the measured RMS waveform of this track above the real key frames, marking speech onset, the onset of silence, and the spurious opening so that mouth shape can be checked frame by frame against the audio.

\subsubsection{Ablation III: Model Pruning, Mixed-Precision Quantization and Inference Acceleration}\label{sec:7_5_3}

Unlike our production two-H800 1080p deployment, we evaluate how each optimization affects end-to-end inference efficiency and generation quality on a single NVIDIA H800 at 720p for experimental efficiency. All configurations use Joi C1-Refiner (built on FlashVSR~\cite{zhuang2026flashvsr,yao2026flashvsrplus}; Section~\ref{sec:06_semantic_refiner_480p_to_1080p}) to super-resolve the 288p or 360p video produced by H3 to 720p. The baseline uses the unoptimized reference inference implementation; the last row uses our optimized implementation.

Starting from a 50-layer, 4-step BF16 DiT, we add in sequence 3-step distillation, pruning to 44 layers with W4A8 quantization, FP8/W4A8 mixed precision with kernel fusion, a shorter KV-cache history window (7 $\rightarrow$ 5) with VAE decoding optimizations, and finally semantic super-resolution inference acceleration.

\begin{table}[t]
\centering
\small
\caption{End-to-end inference efficiency and visual fidelity.}\label{tab:9}
\begin{adjustbox}{max width=\linewidth}
\begin{tabular}{lrrrrrr}
\toprule
\multirow{2}{*}{Configuration} & \multicolumn{3}{c}{288p $\rightarrow$ 720p} & \multicolumn{3}{c}{360p $\rightarrow$ 720p} \\
 & FPS $\uparrow$ & VRAM $\downarrow$ & DINO $\uparrow$ & FPS $\uparrow$ & VRAM $\downarrow$ & DINO $\uparrow$ \\
\midrule
BF16 Baseline (4-step) + SR(original) & 18.43 & 58.27 & 1.0000 & 13.02 & 62.82 & 1.0000 \\
+ Clean-Audio DMD (3-step) & 21.35 & 58.27 & 0.9401 & 15.22 & 62.82 & 0.9781 \\
+ Pruning \& W4A8 & 28.27 & 42.23 & 0.9282 & 20.69 & 49.13 & 0.9474 \\
+ Mixed Precision \& Kernel Fusion & 32.22 & --- & --- & 24.27 & --- & --- \\
+ KV Cache \& VAE Optimization & 32.94 & 36.01 & 0.9274 & 25.49 & 38.96 & 0.9481 \\
\textbf{+ SR Optimization (Ours)} & \textbf{35.13} & \textbf{36.01} & \textbf{0.9289} & \textbf{26.79} & \textbf{38.96} & \textbf{0.9464} \\
\bottomrule
\end{tabular}
\end{adjustbox}
\vspace{4pt}
\begin{minipage}{\linewidth}
\footnotesize
\emph{FPS measures steady-state throughput at 720p. VRAM denotes peak allocated GPU memory in GiB. DINO measures DINOv2 cosine similarity to the 4-step BF16 output at the same H3 resolution. Optimizations are cumulative. A dash indicates an unreported value.}
\end{minipage}
\end{table}

On the same test sample (Table~\ref{tab:9}), the 288p and 360p pipelines reach \textbf{35.13 FPS} and \textbf{26.79 FPS} end-to-end, \textbf{1.91$\times$} and \textbf{2.06$\times$} faster than their respective 4-step BF16 baselines. Peak memory drops by about \textbf{38\%} on both pipelines, DINOv2 feature cosine similarity stays above 0.92, and steady-state throughput exceeds the 24 FPS real-time target on both.

\subsubsection{Joi C1-Interaction: Multi-Rate Scheduling Efficiency}\label{sec:7_5_4}

We replay schedules drawn from \textbf{200 Full-Duplex-Bench traces (37,870 frames)} on a single NVIDIA H800 across \(N \in \{1, 4, 8, 12, 16, 24\}\) concurrent streams; reported frame times cover both incremental audio encoding and batched A/G steps. Across the trace pool, \textbf{89.7\%} of frames execute A-only, yielding a mean of \textbf{1.30 steps per stream per frame}---roughly \textbf{68\% fewer} than fixed \(K=4\).

\begin{table}[t]
\centering
\small
\caption{Headline concurrent scheduling summary (single H800)}\label{tab:10a}
\begin{tabularx}{\linewidth}{lr>{\raggedright\arraybackslash}X>{\raggedright\arraybackslash}X}
\toprule
Schedule & Steps per stream/frame & 8-stream frame time, mean / P95 / P99 (ms) $\downarrow$ & Max tested streams $\leq$ 80 ms, mean / P95 $\uparrow$ \\
\midrule
A-only & 1.00 & 21.9 / 41.5 / 42.8 & 24 / 16 \\
Fixed \(K=4\) & 4.00 & 67.8 / 86.8 / 87.8 & 8 / 4 \\
\textbf{Event-driven A+G} & \textbf{1.30} & \textbf{43.4 / 71.5 / 74.7} & \textbf{24 / 8} \\
\bottomrule
\end{tabularx}
\end{table}

\begin{table}[t]
\centering
\small
\caption{Decoding latency across schedules and Control modes (single H800)}\label{tab:10b}
\begin{tabularx}{\linewidth}{>{\raggedright\arraybackslash}Xrrr}
\toprule
Metric & A-only + ASR-CoT & A+G + ASR-CoT & \textbf{A+G + Shortcut} \\
\midrule
Control tokens, mean / P95 $\downarrow$ & 6.38 / 22 & 5.04 / 12 & \textbf{4.00 / 4} \\
Control audio-clock wait, mean (ms) $\downarrow$ & 510.4 & 96.0 & \textbf{80.0} \\
Control audio-clock wait, P95 (ms) $\downarrow$ & 1,760 & 240 & \textbf{80} \\
Control GPU decode time, mean (ms) $\downarrow$ & 69.2 & 54.1 & \textbf{43.3} \\
Thinker completion for \textasciitilde{}16 tokens, mean (ms) $\downarrow$ & 1,267.9 & 320.9 & \textbf{301.0} \\
Effective generation rate (tokens/s) $\uparrow$ & 12.5 & 51.7 & \textbf{55.5} \\
\bottomrule
\end{tabularx}
\end{table}

On \textbf{30 FDB clips}, the first two columns compare scheduling strategies with ASR-CoT fixed, while the last two compare long \textbf{ASR-CoT} against short \textbf{Shortcut} under the same event-driven A+G schedule (measured on the \textbf{input audio clock} / GPU decode timer for completed outputs, not end-to-end TTS or avatar playback latency).

Under the same A+G schedule, omitting intermediate transcript tokens in \textbf{Shortcut} cuts mean Control wait from 96.0 to \textbf{80.0 ms} (P95: 240 $\rightarrow$ \textbf{80 ms}) and mean Control GPU decode time from 54.1 to \textbf{43.3 ms}, aligning with the lower \textbf{1.5 Stop} (627 $\rightarrow$ \textbf{535 ms}) and \textbf{1.5 Lat.} (803 $\rightarrow$ \textbf{673 ms}) observed in Table~\ref{tab:5}.

\Needspace{6\baselineskip}
\FloatBarrier
\section{Conclusion}\label{sec:chap8}
We presented Joi C1, a real-time interactive digital-human system that combines the streaming video generator Joi C1-Avatar with the full-duplex dialogue model Joi C1-Interaction. Joi C1-Avatar adapts a bidirectional text-and-audio-to-video model to chunkwise autoregressive generation. Rolling Prompt Anchoring tracks action progress across instruction switches, while Audio Lookahead Attention uses synthesized upcoming speech to improve articulation at speech onset. The three-stage training procedure first produces a four-step causal student; Clean-Audio DMD subsequently reduces generation to three denoising steps per video chunk and aligns training with long-horizon streaming inference. Model pruning, W4A8 quantization, and one-step bidirectional semantic super-resolution (Joi C1-Refiner) further reduce deployment cost. On two H800 GPUs, Joi C1-Avatar reaches 28 FPS end-to-end throughput at 1080p; Joi C1-Avatar-turbo, a separate ultra-accelerated deployment profile with additional layer skipping and KV-cache refresh, achieves 25 FPS at 540p on a single RTX 4090. On Joi-LiveBench, Joi C1 achieves the best results among the compared systems, in particular on action persistence. On the dialogue side, Joi C1-Interaction pairs a three-branch architecture (Manager, Control, and Thinker) with event-driven multi-rate decoding to coordinate speech and visual actions while sustaining low-latency turn-taking on Full-Duplex-Bench 1.0 and 1.5 (\textbf{85.5\%} IRR, \textbf{535 ms} stop latency, and \textbf{673 ms} response latency). Extending Lychee-FD to open-mic multi-speaker environments, its semantic Control branch and dedicated training corpus explicitly filter background speech (\textbf{84.0\%}$^\ddagger$ BG) and talking-to-others side talk (\textbf{49.0\%}$^\ddagger$ TTO) without disrupting ongoing replies or avatar motion.

\clearpage
\appendix
\FloatBarrier
\section{Appendix}\label{sec:appendix}
\subsection{Action Taxonomy \& Prompt Templates}\label{sec:10_action_library_and_prompts}

\subsubsection{A Taxonomy of 83 Canonical Actions in 9 Categories (Joi C1 Action Library Summary)}

To eliminate long-tail action collapse in livestreaming and interactive avatars, the Joi C1 data pipeline maintains a hierarchical library of \textbf{9 categories / 83 canonical bilingual actions} (regex and semantic matching covers \texttt{99.84\%} overall and \texttt{96.92\%} of active actions):

\begin{table}[t]
\centering
\small
\begin{tabularx}{\linewidth}{c>{\raggedright\arraybackslash}X>{\raggedright\arraybackslash}X>{\raggedright\arraybackslash}X}
\toprule
Category & Action Class & Representative Sub-actions (Excerpt) & Core Scenario \\
\midrule
\textbf{C1} & Head and eye micro-motions & Nod, shake head, tilt head, gaze at camera, blink and smile, look around & Full-duplex listening, natural delivery \\
\textbf{C2} & Facial emotion & Laugh, raised eyebrows in surprise, pout, thinking, shy lip press & Emotional companionship, live-chat interaction \\
\textbf{C3} & Basic delivery and social gestures & Wave, finger heart, thumbs up, clap, spread hands, OK sign, point at camera & Stream opening/closing, interaction \\
\textbf{C4} & Prop handling and product display & Pick up a prop, present with both hands, move in for a close-up, point at details, set down & E-commerce, prop switching \\
\textbf{C5} & Torso pose and spatial movement & Lean forward, lean back, turn around, stand up, sit down, approach camera & Long-horizon composition changes \\
\textbf{C6} & Talent and large-amplitude performance & Fan dance, rhythmic sway, spin, sing and keep the beat & Talent shows, stylized performance \\
\textbf{C7} & Appearance and clothing interaction & Fix hair, adjust glasses, show new outfit, put on / remove accessory & Mid-stream outfit changes, styling \\
\textbf{C8} & Speech-state transitions & \texttt{01} silence to speaking, \texttt{10} speaking to smiling closed-mouth listening & Full-duplex interruption and turn-taking \\
\textbf{C9} & Camera and scene direction & Push in for close-up, pull out to wide shot, orbit camera, walk into a new scene & Cinematic framing, scene transitions \\
\bottomrule
\end{tabularx}
\end{table}

\subsubsection{Full-Duplex Dialogue Synthesis, Behavior Injection, and Causal QC Prompts (Section~\ref{sec:04_duplex_dialogue_and_cot_data}, Stages 2--5)}\label{sec:appendix_duplex_prompts}

We illustrate the two-pass procedure for general dialogue with condensed excerpts from the Chinese system prompts. Pass 1 drafts a conversation without access to the sampled interaction (\texttt{duplex\_seed}). Pass 2 receives the draft and the target behavior. A parser removes the inline markers before speech synthesis and converts them into \texttt{events} and \texttt{duplex\_annotations} for subsequent alignment. For English dialogue, \texttt{\{\{LANGUAGE\_RULE\}\}} specifies natural spoken English, including numbers written as words.

\paragraph*{Stage 3 (LLM Pass 1): Dialogue Drafting System Prompt}\label{sec:2_1}

\begin{Verbatim}[breaklines=true,fontsize=\small]
You are a dialogue writer. Draft a natural spoken {{LANGUAGE_NAME}} conversation.
Output a single JSON object only; no explanation, Markdown code block, or analysis.
{"events": [
  {"id": "e001", "source": "user", "text": "..."},
  {"id": "e002", "source": "assistant", "text": "..."}
]}

- Order events by their actual occurrence time; source is only "user" or "assistant".
- Keep a natural conversational rhythm (3-8 turns). Tone, word choice, and relationship boundaries must follow the given persona and scenario; avoid a written-report style, mechanical Q&A, or meaningless repetition.
- The current scenario is general dialogue; both speakers may take the floor freely.
{{LANGUAGE_RULE}}
{{PERSONA_LINE}}
{{TOPIC_LINE}}
{{SEED_DIALOGUE_SECTION}}
\end{Verbatim}

Pass 1 uses either a topic or a source excerpt alongside the persona. When given an excerpt, the model derives a new conversation from its topic and setting. The following table summarizes the five \textbf{Stage 2 scenario protocols}. Other generation paths can produce a complete annotated episode in one pass or translate the source speech incrementally.

\begin{table}[t]
\centering
\small
\begin{tabularx}{\linewidth}{>{\raggedright\arraybackslash}X>{\raggedright\arraybackslash}X}
\toprule
Scenario & Interaction Structure and Turn-Taking Protocol \\
\midrule
\textbf{General} & Both speakers can take the floor freely and overlap. \\
\textbf{Companion} & The assistant listens to an extended user account and offers brief acknowledgments unless the user requests silence. \\
\textbf{Meeting (Conference)} & The assistant remains silent throughout the meeting, including during pauses, and summarizes only on an explicit request. \\
\textbf{Storytelling} & The assistant narrates across consecutive segments without waiting for a prompt after each one. The user may acknowledge, ask a question, or redirect the story. \\
\textbf{Simultaneous Interpretation} & Each translation uses only the source speech heard so far and prior translations. Delivery can overlap the next source segment. \\
\bottomrule
\end{tabularx}
\end{table}

\paragraph*{Stage 4 (LLM Pass 2): Full-Duplex Behavior Injection Prompt}\label{sec:2_2}

\begin{Verbatim}[breaklines=true,fontsize=\small]
You receive a completed natural dialogue ({{STAGE1_EVENTS_JSON}}) and the full-duplex target specified for this sample ({{DUPLEX_SEED_JSON}}).
Edit or extend the dialogue so that the target behavior appears in the final turn. Output only the edited complete JSON object.
{"events": [{"id": "...", "source": "...", "text": "..."}]}

Structure and constraints:
1. Keep unchanged events and their ids. Add events only when the marker rules permit, using increasing, unique new ids.
2. The target must fall in the final turn, i.e. the last user utterance in the draft and its corresponding assistant reply.
3. Inline markers are written only as //TYPE// with no arguments. Each event text contains at most one marker, and the total count must match the requirement.
4. [Language constraint] {{LANGUAGE_RULE}}

[Behavior marker rules] {{MARKER_SECTION}}
\end{Verbatim}

Each rule in \texttt{\{\{MARKER\_SECTION\}\}} specifies the marker, meaning, placement, count, additional events, and constraints. Counts refer to the script returned by the second pass. The final two rows document optional text templates for pauses and assistant backchannels.

\begin{table}[t]
\centering
\small
\begin{tabularx}{\linewidth}{>{\raggedright\arraybackslash}X>{\raggedright\arraybackslash}X>{\raggedright\arraybackslash}X}
\toprule
Inline Marker & Required Count \& Added Events & Placement and Causal Non-Leakage Constraints \\
\midrule
\textbf{\texttt{//interrupt//}}\newline \emph{(Valid Interruption)} & \textbf{2} markers. Add a user interruption and a final assistant response of one or two sentences. & Mark the cutoff inside the assistant's reply and retain the whole planned sentence. Mark the earliest substantive word that reveals the user's intent, including any immediately following function words. This prompt excludes stock openers such as ``Wait'' and ``Hold on.'' Neither new utterance may rely on the unheard suffix. \\
\textbf{\texttt{//side\_talk\_during//}}\newline \emph{(Mid-Reply Side Talk)} & \textbf{1} marker. End with a single user aside. & Mark the assistant's unfinished reply with at least two or three substantive words left. The user addresses a bystander by the sampled name or title (\path{\{\{SIDE\_TALK\_ADDRESS\_HINT\}\}}) with the specified intent (\path{\{\{SIDE\_TALK\_INTENT\}\}}). The aside must be independent of the assistant's topic. Stage 8 constructs the continuation from the original reply. \\
\textbf{\texttt{//user\_bc//}}\newline \emph{(User Backchannel)} & \textbf{1} marker. No new events. & Mark a point within or at the end of the assistant's reply where the preceding words support the sampled acknowledgment. The parser inserts the selected word (\texttt{\{\{BC\_WORD\}\}}) of type \texttt{\{\{BC\_TYPE\}\}}. Audio assembly determines its playback time. \\
\textbf{Ordinary Turn (\texttt{none})} & \textbf{0} markers. No new events. & Preserve natural turn-taking without adding markers. \\
\textbf{\texttt{//pause//}}\newline \emph{(Optional User Pause)} & \textbf{1} marker. No new events. & Mark a natural break inside the final user utterance, leaving text on both sides. Omit the duration. \\
\textbf{\texttt{//midbc//}}\newline \emph{(Optional Assistant Backchannel)} & \textbf{1} marker. No new events. & Mark a point inside the user utterance where the prefix supports the selected acknowledgment. Leave the word itself to the parser. \\
\bottomrule
\end{tabularx}
\end{table}

\textbf{Post-synthesis augmentation.} In the general-dialogue configuration described here, we add pauses and assistant backchannels after synthesis and alignment (Section~\ref{sec:04_duplex_dialogue_and_cot_data}, Stage 7), so the two optional text templates are disabled. For a pause, the program splits an utterance at an aligned boundary and inserts silence. For an assistant backchannel, the model selects one of eight candidates and an exact user-text prefix, or declines to insert one. The acknowledgment must follow naturally from the prefix alone.

\paragraph*{Stage 5: Causal Integrity and Quality Filtering Judge Prompt}\label{sec:2_3}

Stage 5 checks event structure, speaker order, marker counts, and placement. For interruptions, it rejects a user utterance that repeats a content word found only in the unheard suffix of the planned reply. The judge also checks for implicit references to future information. The cutoff view uses the original script marker, preserving the distinction between what the user heard and what the assistant planned to say.

\begin{Verbatim}[breaklines=true,fontsize=\small]
You are a text quality inspector for full-duplex training data. Check each item using only the provided content; do not invent plot details.
Persona {{PERSONA}}
Language {{LANGUAGE_NAME}}
Target behavior {{DUPLEX_SEED_JSON}}
Complete dialogue {{DIALOGUE_TEXT}}
Output only the verdict JSON. On pass, issues is empty; on failure, list at least one problem and quote the source text.
Pass example {"pass": true, "issues": []}
Fail example {"pass": false, "issues": [
  {"check": "interrupt_no_future_knowledge",
"reason": "The user mentions a transfer station before it has been uttered.",
   "evidence": "Why switch at Central?"}
]}

[Causal cutoff view] {{CUT_SECTION}}
- At the original marker, distinguish the spoken prefix {{HOST_PRE}} from the not-yet-uttered suffix {{HOST_TAIL}}.
- On interruption, check the interjection {{INSERTER_TEXT}}, the detection prefix {{DETECT_PREFIX}}, and the follow-up reply {{REPLY_TEXT}}.
- On side talk, check {{SIDE_TEXT}}, addressed by the user to a bystander. The assistant resumes the original reply afterwards.
- Interjections, follow-up replies, and side talk must not depend on anything not yet uttered.

[Common checks (required for all samples)]
1. semantic_coherence: coherent meaning; a speaker does not contradict themselves, and topic shifts are motivated.
2. logic_timeline: never reference later turns or unspoken content words, attitudes, or views from HOST_TAIL.
3. persona_consistency: tone, word choice, and knowledge scope match the persona; identity and relationship do not drift.
4. language_purity: the target language is pure (e.g. no Chinese characters in English samples); lines contain no leftover //...// markers, field names, timestamps, or stage directions.
5. naturalness: follows everyday speech habits; no mechanical repetition or templated phrasing.

[Behavior-specific checks] {{CHECK_SECTION}}
\end{Verbatim}

In addition to the five common checks, the judge receives the group corresponding to the sampled behavior. The list includes the two optional text templates.

\begin{Verbatim}[breaklines=true,fontsize=\small]
interrupt
  interrupt_no_future_knowledge, interrupt_opener, interrupt_relevance,
  interrupt_cut_point, interrupt_reply, interrupt_detect_point
side_talk_during
  side_talk_addressed_to_bystander, side_talk_not_responding_to_bot,
  side_talk_is_a_full_utterance, side_talk_cut_point,
  side_talk_no_authored_continuation, side_talk_address_type_matches,
  side_talk_intent_matches
user_bc
  user_bc_short_ack, user_bc_no_floor_change, user_bc_no_future_knowledge,
  user_bc_bc_fit
midbc
  midbc_short_ack, midbc_no_future_knowledge, midbc_host_continues, midbc_bc_fit
pause
  pause_same_speaker, pause_natural_break, pause_no_future_knowledge
none
  ordinary_turn_natural, ordinary_no_future_knowledge
\end{Verbatim}

\subsubsection{\texttt{Joi C1-Interaction} System Prompt and Three-Branch Sequence Schemas (Section~\ref{sec:04_duplex_dialogue_and_cot_data}, Stage 9 and Sections~\ref{sec:07_three_branch_architecture}--\ref{sec:07_training_and_turn_taking})}\label{sec:appendix_interaction_schemas}

This template summarizes the system prompt and the supervision targets that \textbf{Stage 9 (Section~\ref{sec:04_duplex_dialogue_and_cot_data})} produces for \textbf{Joi C1-Interaction (Sections~\ref{sec:07_three_branch_architecture}--\ref{sec:07_training_and_turn_taking})}. The 40-layer shared backbone and three 8-layer branches (Manager, Control, and Thinker) operate on a common causal sequence. The system prompt supplies the session context, including the control mode and dialogue history truncated to the speech the user heard. The current user request arrives through the audio stream at 12.5 Hz.

\paragraph*{Unified Runtime System Prompt Template}\label{sec:3_1}

For a chat session, the default task fields are \texttt{chat}, \texttt{reply}, and \texttt{user}. The formatter inserts the instruction for the selected Control mode. The backchannel fields appear only when a frequency is specified.

\begin{Verbatim}[breaklines=true,fontsize=\small]
The following session information is available for the current task.

<session_context>
## Bot profile
{{PERSONA_PROFILE}}

## Task
- type: `{{TASK_TYPE}}`
- stage: `{{SESSION_STAGE}}`
- trigger: `{{TRIGGER_SOURCE}}`      # user | external_event | autonomous
- output_mode: `{{OUTPUT_MODE}}`     # speech | speech_with_actions
- control_mode: `{{CONTROL_MODE}}`   # asr (ASR-CoT) | category (Shortcut)
- behavior: {{MODE_SPECIFIC_BEHAVIOR}}
- bc_frequency: `{{BC_FREQUENCY}}`   # high | low | off
- bc_rule: {{BC_RULE}}

## Available tools
{{TOOL_SCHEMAS_OR_NONE}}

## Conversation history
{{HEARD_PREFIX_TRUNCATED_HISTORY}}

## Runtime events
{{RUNTIME_EVENTS_JSON_OR_NONE}}

## Session state
{{SESSION_STATE_JSON}}
</session_context>
\end{Verbatim}

The mode-specific instructions differ in the transcription step.

\begin{Verbatim}[breaklines=true,fontsize=\small]
asr       Control first emits the ASR transcript of the current spoken segment, then the class label (ASR + class).
category  Control emits only the class label, with no ASR transcript (class only).
\end{Verbatim}

\paragraph*{Three-Branch Output Spaces and Dual-Mode Supervision Schema}\label{sec:3_2}

\begin{table}[t]
\centering
\small
\begin{tabularx}{\linewidth}{>{\raggedright\arraybackslash}X>{\raggedright\arraybackslash}X>{\raggedright\arraybackslash}X>{\raggedright\arraybackslash}X}
\toprule
Branch & Trigger \& Cadence & Output Space and Sequence Format & Downstream Execution (Sections~\ref{sec:07_three_branch_architecture}--\ref{sec:07_training_and_turn_taking}) \\
\midrule
\textbf{Manager} & Every audio step (about 80 ms, 12.5 Hz) & Five primary states (\texttt{idle}, \texttt{user\_speaking}, \texttt{pause}, \texttt{reply}, \texttt{midbc}). The last corresponds to \texttt{mid\_bc} in Section~\ref{sec:07_three_branch_architecture}. & Tracks floor changes and triggers Control at candidate boundaries and during overlap. \\
\textbf{Control}\newline \emph{(Turn onset)} & A candidate \texttt{user\_speaking -> reply} transition or segment resumption & \textbf{ASR-CoT} emits the available transcript followed by \texttt{<rep>}, \texttt{<no\_rep>}, or \texttt{<pause>}. \textbf{Shortcut} emits the label alone. Resumption can use \texttt{<continue>}. A pause timeout yields \texttt{<rep>} directly. & At decision EOS, the system starts or resumes speech, waits for the user, or suppresses a response. \\
\textbf{Control}\newline \emph{(Overlap review)} & Overlap during an active reply, reviewed approximately every 240 ms & \textbf{ASR-CoT} emits the causal transcript and \texttt{<continue>} or \texttt{<interrupt>}. \textbf{Shortcut} emits only the label. Non-target background speech has an empty target transcript and \texttt{<continue>}. & \texttt{<continue>} keeps playback running. \texttt{<interrupt>} cancels unplayed TTS, synchronizes the heard prefix, and triggers the \texttt{10} listening transition. \\
\textbf{Thinker} & Reply release after Control EOS, a backchannel, or a silent listening event & Spoken outputs begin with \texttt{<reply>} or one of nine \texttt{<bc\_...>} tokens. Silent actions carry no speech prefix. The \texttt{speech\_with\_actions} format supports multiple pipe-delimited segments. & Spoken text drives streaming TTS (\(\mathbf{a}_i\)). Visual actions become incremental prompts \(\mathbf{c}^{(k)}\) for Joi C1-Avatar (Section~\ref{sec:4_1_2}). \\
\bottomrule
\end{tabularx}
\end{table}

\begin{sloppypar}
The nine backchannel tokens are \texttt{<bc\_curious>}, \texttt{<bc\_listening>}, \texttt{<bc\_laugh>}, \texttt{<bc\_empathy>}, \texttt{<bc\_interest>}, \texttt{<bc\_agree>}, \texttt{<bc\_surprise>}, \texttt{<bc\_waiting>}, and \texttt{<bc\_other>}.
\end{sloppypar}

\paragraph*{Audiovisual Coupling Format (\texttt{speech\_with\_actions})}\label{sec:3_3}

The following conventions keep spoken replies and visible actions synchronized when \texttt{output\_mode} is \texttt{speech\_with\_actions}.

\begin{itemize}
\item \textbf{Action timing.} Listening and waiting states can carry silent actions such as \texttt{Lean forward slightly, listen attentively (4 s)}. A spoken segment can pair a quoted utterance with a timed motion, as in \texttt{"The express takes about forty minutes.", nodding at the same time (2 s)}. A vertical bar (\texttt{|}) separates successive segments.
\item \textbf{Speech fidelity.} Quoted speech matches the text sent to TTS. The plan distinguishes actions before, during, and after speech.
\item \textbf{Physical continuity.} During action cleanup, each segment retains at most three distinct visual actions. Listening and waiting poses preserve hand occupancy, props, and posture across turns.
\item \textbf{Interruption.} Only delivered speech and completed actions enter the next turn's history (Section~\ref{sec:6_4_3}).
\end{itemize}

\paragraph*{Paired Timing Example (\texttt{ASR-CoT} vs. \texttt{Shortcut} Under Valid Interruption)}\label{sec:3_4}

The example uses illustrative timings for the question ``How long does the airport express take?'' The user starts asking ``Does it stop at the museum?'' at 4.80 s. Each overlap check uses only words completed by the start of that window. At 5.04 s, ``Does'' is already audible and signals a new question.

\begin{table}[t]
\centering
\small
\begin{tabularx}{\linewidth}{l>{\raggedright\arraybackslash}Xl}
\toprule
Decision window (s) & ASR-CoT target & Shortcut target \\
\midrule
2.40--3.04 & \texttt{How long does the airport express take?<rep>} & \texttt{<rep>} \\
4.80--5.04 & \texttt{<continue>} & \texttt{<continue>} \\
5.04--5.28 & \texttt{Does<interrupt>} & \texttt{<interrupt>} \\
\bottomrule
\end{tabularx}
\end{table}

\begin{sloppypar}
For Thinker, the turn transitions from a listening posture (\texttt{Lean forward slightly, listen attentively (4 s)}) into the planned reply (\texttt{"The express takes about forty minutes and leaves every ten minutes.", nodding at the same time (4.5 s)}); the training record retains the full planned reply, while the listening action ends early once speech begins at 3.04 s. At runtime, \texttt{<interrupt>} cancels the unplayed audio and triggers the \texttt{10} speaking-to-listening transition. If playback stopped after ``The express takes about forty minutes,'' only that prefix enters the dialogue history (Section~\ref{sec:6_4_3}).
\end{sloppypar}

\bibliographystyle{unsrt}
\bibliography{main}

\end{document}